\documentclass{article} 
\usepackage{iclr2027_conference,times}

\usepackage{amsmath,amsfonts,bm}

\def\eqref#1{equation~\ref{#1}}

\def\1{\bm{1}}

\DeclareMathAlphabet{\mathsfit}{\encodingdefault}{\sfdefault}{m}{sl}
\SetMathAlphabet{\mathsfit}{bold}{\encodingdefault}{\sfdefault}{bx}{n}

\def\gD{{\mathcal{D}}}

\def\gL{{\mathcal{L}}}
\def\gM{{\mathcal{M}}}

\def\gU{{\mathcal{U}}}
\def\gV{{\mathcal{V}}}

\def\gY{{\mathcal{Y}}}
\def\gZ{{\mathcal{Z}}}

\def\sP{{\mathbb{P}}}
\def\sQ{{\mathbb{Q}}}

\newcommand{\E}{\mathbb{E}}

\newcommand{\KL}{D_{\mathrm{KL}}}

\usepackage{hyperref}
\usepackage{url}
\usepackage{booktabs}
\usepackage{mathtools}
\usepackage{amsfonts}       
\usepackage{amsthm}         
\newtheorem{theorem}{Theorem}[section]

\newtheorem{proposition}[theorem]{Proposition}
\newtheorem{lemma}[theorem]{Lemma}
\newtheorem{remark}[theorem]{Remark}
\usepackage{nicefrac}       
\usepackage{microtype}      
\usepackage{xcolor}         
\definecolor{note}{RGB}{180,60,20}
\definecolor{algcomment}{RGB}{115,115,115}

\newcommand{\algcomment}[1]{\hfill{\color{algcomment}\scriptsize$\triangleright$~\textit{#1}}}
\usepackage{wrapfig}
\usepackage{graphicx}
\usepackage{natbib}
\usepackage{subcaption}
\usepackage{enumitem}
\usepackage{algorithm}
\usepackage{algorithmic}

\title{Simulation-Free Variational Inference for \\Latent Continuous-Time Markov Chains}

\author{Giosue Migliorini  \\
Department of Statistics\\
University of California, Irvine \\
\texttt{gmiglior@uci.edu}
\And
Padhraic Smyth \\
Department of Computer Science \\
University of California, Irvine\\
\texttt{smyth@ics.uci.edu}}

\iclrfinalcopy 

\begin{document}
 
\maketitle
\lhead{Preprint}
 
\begin{abstract}
Latent continuous-time Markov chains (CTMCs) are a widely-used model class in systems biology, epidemiology, and spatial statistics, but learning them from noisy observations requires inference over unobserved continuous-time dynamics and can become prohibitively expensive in large state spaces. We introduce CTMC Matching, a simulation-free variational inference method for latent CTMCs that directly parameterizes the posterior's time marginals. Given a marginal curve, the KL-optimal path measure realizing those marginals has an explicit structure: its transition rates are an exponential tilt of the prior rates by a potential that solves a concave dual problem. We prove that this projection is exact: at the exact smoothing marginals it recovers the smoothing posterior. We develop efficient algorithms that couple this inner optimization with end-to-end learning of both the variational posterior, amortized with a neural network, and the model parameters. For structured CTMCs such as interacting particle systems and chemical reaction networks, we exploit model structure to obtain scalable implementations without enumerating the full joint state space. Across a range of systems, CTMC Matching achieves competitive inference and parameter-learning performance while avoiding latent-trajectory simulation during optimization.
\end{abstract}
 
\section{Introduction}
 
The evolution of many systems in science and engineering can be described as discrete events occurring at continuous, irregular times. Continuous-time Markov chains (CTMCs) are a natural model choice for such systems: discrete states encode possible configurations, and their evolution in continuous time is described by transition rates. This has made CTMCs a longstanding tool for statistical inference in stochastic chemical kinetics and systems biology \citep{gillespie1977exact,boys2008bayesian,wilkinson2018stochastic}. This model class also includes interacting CTMCs, which model spatiotemporal propagation phenomena such as epidemics and wildfires \citep{lanchier2024stochastic}. In many real-world systems, however, only limited noisy observations are available, and the underlying state must be inferred. For example, a patient's disease state may be observed only through irregular noisy measurements \citep{liu2015efficient}. Latent CTMCs, also known as continuous-time hidden Markov models (CT-HMMs), provide a natural model for this setting.
 
Inferring the latent states and the transition rates of a latent CTMC becomes harder for larger state spaces and long time horizons: exact forward--backward smoothing requires integrating a system of coupled ODEs whose dimension equals the size of the enumerated state space over the entire time horizon \citep{liu2015efficient,wildner2019moment,eichentropic}. This can become extremely impractical for large datasets and long horizons, and downright impossible when the state space is so large that it cannot be enumerated. This is often the case in interacting CTMCs, where the state space grows exponentially with the number of interacting components \citep{lanchier2017stochastic, lanchier2024stochastic}. Sampling-based alternatives avoid explicit state enumeration, but must simulate latent event histories sequentially over time and build particle estimates of the posterior distribution over latent paths \citep{boys2008bayesian,rao2013fast,migliorini2026efficient}. Variational methods replace posterior sampling with optimization, but existing approaches must still integrate the master equation, propagate moments, or sample paths at every gradient step \citep{opper2007variational,cohn2010mean,wildner2019moment,seifner2023neural}. Consequently, their optimization cost remains coupled to the time horizon and to the complexity of representing the latent process.
 
Latent stochastic differential equations face an analogous problem in continuous state spaces, where conventional training similarly relies on numerical simulation and adjoint sensitivities \citep{li2020scalable}. %
Recent work has shown that variational
inference for latent SDEs can be made \emph{simulation-free} \citep{course2023amortized,bartosh2025sde,smith2026closing}: rather than parameterizing a variational drift and simulating the resulting process, these methods directly parameterize its one-time marginal distributions. The training objective can then be estimated at randomly sampled times using states drawn directly from the corresponding marginals, removing sequential numerical simulation from the optimization loop. Marginals alone, however, do not determine a unique path law. In particular, Helmholtz-SDEs optimize over the variational posterior processes compatible with a prescribed marginal curve, selecting the one %
best suited to the variational objective \citep{smith2026closing}.
 
In this work, we develop a discrete-state counterpart of this idea. We introduce \textbf{CTMC Matching}, a simulation-free variational inference method for latent CTMCs. We let an amortized inference network directly represent the posterior marginal curve $q_t^\phi(\cdot\mid\gY)$. The network can be queried at any given time, and we then choose posterior transition rates that satisfy the master equation for $q_t^\phi$ while minimizing the instantaneous contribution to the path-space Kullback--Leibler divergence from the prior CTMC.
The resulting rates are an exponential tilt of the prior generator by a state potential obtained from a concave dual problem, a structure known from the large-deviation theory of Markov chains \citep{mielke2014relation,renger2018flux,patterson2019large}. We prove that this projection is exact, in that it returns the smoothing posterior at the exact smoothing marginals, and we show that a stop-gradient at the inner solution removes the need to backpropagate through the inner solve.
This enables a practical recipe for joint learning of the inference network and the latent CTMC, in a completely simulation-free manner.
 
Our main contributions are:
\begin{itemize}[leftmargin=*,nosep]
    \item We formulate the recovery of posterior CTMC dynamics from prescribed time marginals as a KL projection onto the generators compatible with the master equation, and we prove that the resulting family contains the smoothing posterior when the marginals are exact (Theorem~\ref{thm:exact}).
    \item We derive a simulation-free stochastic variational objective whose gradients do not require differentiating through the inner optimization  problem,
    enabling joint amortized inference and parameter learning.
    \item We develop structured implementations for large state spaces, including interacting particle systems and chemical reaction networks, and evaluate the resulting method across kinetic and spatiotemporal models.
\end{itemize}
 
\begin{figure}
    \centering
    \includegraphics[width=\textwidth]{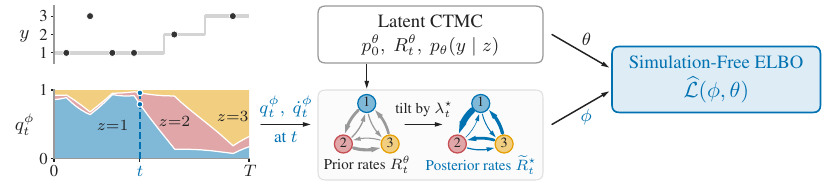}
    \caption{Overview of \textbf{CTMC Matching}. \textit{Left:} a latent CTMC (gray) is observed through noisy observations $y$ at irregular times. An amortized inference network represents the variational posterior marginals $q_t^\phi$, and it can be queried at any time $t$ without simulation. \textit{Middle:} the prior rates $R^\theta_t$ of the latent CTMC are tilted by a potential $\lambda_t^\star$, obtained from a concave dual problem, into the posterior rates $\widetilde R^\star_t$ that satisfy the master equation for $q^\phi_t$ while minimizing the path-space KL divergence from the prior; edge widths denote the transition rates. \textit{Right:} the latent CTMC's parameters ($\theta$) and the posterior marginals and rates ($\phi$) enter a simulation-free estimate of the ELBO.}
    \label{fig:placeholder}
\end{figure}
 
The remainder of the paper is organized as follows. Section~\ref{sec:background} introduces latent CTMCs, their variational objective, and the simulation-free perspective developed for latent SDEs. Section~\ref{sec:ctmc-matching} derives CTMC Matching, its dual formulation and exactness, the simulation-free estimator, and extensions beyond explicit state enumeration. Section~\ref{sec:experiments} evaluates posterior inference and parameter learning for a variety of systems: a discrete flashing ratchet, chemical reaction networks, and spatial wildfire dynamics. The appendix includes a primer on CTMCs, proofs, numerical details, and additional experimental details.
 
\section{Background}\label{sec:background}
\subsection{Latent Continuous-Time Markov Chains}\label{sec:ctmc}
Consider a sequence of noisy observations $\gY=\{(t_k,y_k)\}_{k=1}^K$, recorded at potentially irregular observation times. We model the trajectory as being generated from an unobserved process $Z_{[0,T]}=\{Z_t\}_{t\in[0,T]}$ on a discrete state space $\gZ$. Specifically, we consider the latent CTMC model
\begin{equation}
    Z_{[0,T]}\sim \mathrm{CTMC}(R_t^\theta,p_0^\theta),
    \qquad
    Y_{t_k}\mid Z_{t_k}=z\sim p_\theta(\cdot\mid z),
    \quad k=1,\dots,K,
\end{equation}
where $\theta$ collectively denotes the generative-model parameters. The latent path is initialized according to $p_0^\theta$ and evolves according to a time-dependent rate matrix $R_t^\theta$. For $z'\neq z$, its off-diagonal entries are defined by
\begin{equation}
    R_t^\theta(z,z')
    =
    \lim_{\Delta t\downarrow0}
    \frac{\Pr_\theta(Z_{t+\Delta t}=z'\mid Z_t=z)}{\Delta t}.
\end{equation}
By convention, $R_t^\theta(z,z)=-\sum_{z'\ne z}R_t^\theta(z,z')$. The initial distribution and rate matrix define a prior path law $\sP_\theta$, while $p_\theta(y\mid z)$ denotes the emission distribution for the observations, that are conditionally independent given the latent path. For a primer on CTMCs %
see Appendix~\ref{app:ctmc-primer}.
 
Our goals are to infer the latent trajectory through the \textit{smoothing distribution} $\sP_\theta(Z_{[0,T]}\mid\gY)$ and to estimate the parameters $\theta$. Exact forward--backward smoothing is viable only for small state spaces because it requires solving the \textit{master equation}, a system of coupled ordinary differential equations with dimension $|\gZ|$. This limitation has motivated a variety of approximate-inference methods for latent CTMCs, including variational inference \citep{opper2007variational,cohn2010mean,zhang2017collapsed,wildner2019moment,seifner2023neural}, Markov chain Monte Carlo \citep{boys2008bayesian,hobolth2009simulation,rao2013fast}, sequential Monte Carlo \citep{migliorini2026efficient}, expectation propagation \citep{eichentropic}, and foundation models \citep{berghaus2024neurips}.
 
\paragraph{Variational inference.} Let $\phi$ denote the parameters of an approximate posterior CTMC with path law $\sQ_\phi$, initial distribution $q_0^\phi$, time marginals $q_t^\phi$, and transition rates $\widetilde R_t$. For notational simplicity, we suppress their dependence on $\gY$ when it is unambiguous. Variational inference fits $\sQ_\phi$ by minimizing its reverse Kullback--Leibler divergence from the smoothing posterior. Under standard absolute-continuity and integrability conditions, this is equivalent to minimizing the negative evidence lower bound (nELBO)
\begin{equation}\label{eq:nelbo}
\begin{aligned}
\gL(\phi,\theta)
={}&-\sum_{k=1}^K \E_{q_{t_k}^\phi}
\big[\log p_\theta(y_k\mid Z_{t_k})\big]
+D_\mathrm{KL}(q_0^\phi\,||\,p_0^\theta)\\
&+\int_0^T \E_{q_t^\phi}\left[
\sum_{z'\ne Z}\Phi\big(
\widetilde R_t(Z,z');R_t^\theta(Z,z')
\big)\right]\mathrm{d}t,
\end{aligned}
\end{equation}
where $\Phi(f;a)=f\log(f/a)-f+a$. For a derivation   see Appendix~\ref{app:ctmc-elbo}; see also \cite{opper2007variational,seifner2023neural}. We denote the final integral in \eqref{eq:nelbo}, measuring the discrepancy between the posterior and prior transition rates, by $\gL_\mathrm{path}(\phi,\theta)$.  Existing variational methods obtain the quantities in \eqref{eq:nelbo} in different ways: mean-field methods propagate coupled forward--backward equations \citep{opper2007variational,cohn2010mean}, moment-based methods propagate selected expectations \citep{wildner2019moment}, and NeuralMJP learns the posterior rates and integrates the master equation to obtain the marginals \citep{seifner2023neural}.
 
\subsection{Simulation-Free Variational Inference}
Latent SDEs \citep{archambeau2007gaussian, li2020scalable} are continuous-time models with latent paths represented by a process living in a continuous state space, and propagated forward by a deterministic drift component and a random Brownian motion one, modulated by a diffusion matrix \citep{oksendal2013stochastic}. Inference and parameter-learning methods for latent SDEs     faced many of the same computational bottlenecks as methods for latent CTMCs, until \cite{course2023state} spearheaded a novel type of simulation-free algorithm for latent SDEs: they proposed to parameterize directly a continuous-time sequence of variational time-marginal distributions $\{q_t^\phi\}_{t\in[0,T]}$, and only then build an SDE whose drift and diffusion are guaranteed to solve the Fokker--Planck equation with respect to the parameterized marginals. The approach has been further extended to amortized families in \cite{course2023amortized}, and generalized to non-Gaussian marginals and state-dependent diffusions in \cite{bartosh2025sde}.
 
A curve of marginals, however, does not uniquely determine a posterior path law: many drifts may satisfy the same Fokker--Planck equation. Existing simulation-free parameterizations implicitly select only one subset of these compatible dynamics, which can restrict the variational family. \citet{smith2026closing} address this limitation with the Helmholtz-SDE, which optimizes the variational objective over path laws compatible with the prescribed marginals. This use of the freedom left unspecified by the marginals is the continuous-state analog of the construction we develop for CTMCs.
 
\section{CTMC Matching}\label{sec:ctmc-matching}
 
Below we introduce our method, which enables simulation-free learning of latent CTMCs. We focus on amortized inference: we aim at fitting an observation-conditioned \textit{inference network} $\ell_\phi(t,\gY)$, parameterizing time marginals $q_t^\phi$ which can be queried at any time $t\in[0,T]$. In the univariate case, we let $q_t^\phi = \mathrm{softmax}(\ell_\phi(t,\gY))$. However, as we have seen in \eqref{eq:nelbo}, learning also requires a choice of posterior rates $\widetilde R_t$. Any rate matrix satisfying the \textit{master equation} is a valid candidate:
\begin{equation}\label{eq:master}
\dot q_t^\phi(z)
    =\sum_{z'\neq z}\left[
    \widetilde R_t(z',z)q_t^\phi(z')
    -\widetilde R_t(z,z')q_t^\phi(z)
    \right],\qquad z\in\gZ.
\end{equation}
But this problem does not admit a unique solution: the master equation fixes only the net probability flux into each state, but it does not determine how that flux is distributed among individual transitions. Let $E$ be the fixed set of off-diagonal transitions supported by the prior, and let $\mathcal G_E$ contain rate matrices with nonnegative off-diagonal entries and zeros outside $E$. Throughout this section, we work on a finite state space, take $E$ to be strongly connected, and assume $R_t^\theta>0$ on $E$ and $q_t^\phi>0$ on $\gZ$. Appendix~\ref{sec:assumption} states the %
assumptions used throughout this work; proofs are in %
Appendix~\ref{sec:proofs}.
 
\begin{remark}[Freedom at fixed marginals]
\label{remark:freedom}
Let $R_t^0\in\mathcal G_E$ satisfy \eqref{eq:master}. Another generator $\widetilde R_t\in\mathcal G_E$ satisfies the same equation if and only if
$  (\widetilde R_t-R_t^0)^\top q_t^\phi=0. $
\end{remark}
For a proof, see Appendix~\ref{app:matching}.
We use this freedom to choose posterior transition rates that minimize the nELBO for fixed $(\phi,\theta)$. This is the discrete-state analog of the freedom exploited by the Helmholtz-SDE framework \citep{smith2026closing}.
 
At a time $t$ and fixed marginals, the only term in the objective depending on the posterior rates is $\gL_\mathrm{path}(\phi,\theta)$. Therefore, we choose the posterior rates solving the following optimization problem:
\begin{equation}
\gM_\theta(q_t^\phi,\dot q_t^\phi)=
\min_{\widetilde R\in\mathcal G_E:\,\widetilde R^\top q_t^\phi=\dot q_t^\phi}
\sum_{(z,z')\in E}q_t^\phi(z)
\Phi\big(\widetilde R(z,z');R_t^\theta(z,z')\big).
\label{eq:matching}
\end{equation}
The constraint is linear in the rates and, when $q_t^\phi$ is positive, the objective is strictly convex. Problems like \eqref{eq:matching} have been extensively studied in the literature on large deviations \citep{mielke2014relation,renger2018flux,patterson2019large}. In this work, we demonstrate that the same machinery can be applied to build a practical simulation-free VI method.
 
The following proposition shows that the optimal rates are obtained by exponentially tilting the prior rates using pairwise differences of a state potential, a form related to posterior-rate parameterizations used by \citet{cohn2010mean} and \citet{migliorini2026efficient}.
\begin{proposition}[KL-optimal transition rates; \citealp{mielke2014relation,renger2018flux,patterson2019large}]
\label{prop:matching}
Under the assumptions of Appendix~\ref{sec:assumption}, \eqref{eq:matching} has a unique optimizer on its allowed off-diagonal entries:
\begin{equation}
\widetilde R^\star(z,z')
=R_t^\theta(z,z')
\exp\big(\lambda_t^\star(z')-\lambda_t^\star(z)\big),
\label{eq:tilt}
\end{equation}
where $\lambda_t^\star$ maximizes the concave function
\begin{equation}
\gD(\lambda;q_t^\phi,\dot q_t^\phi,R_t^\theta)
=\sum_z\lambda(z)\dot q_t^\phi(z)
-\sum_{(z,z')\in E}q_t^\phi(z)R_t^\theta(z,z')
\left[e^{\lambda(z')-\lambda(z)}-1\right].
\label{eq:dual}
\end{equation}
The maximum equals $\gM_\theta(q_t^\phi,\dot q_t^\phi)$, and the maximizing potential is unique up to a constant.
\end{proposition}
 
In practice, we remove this additive degree of freedom by choosing an arbitrary reference state $z_{\mathrm{ref}}$ and imposing $\lambda_t(z_{\mathrm{ref}})=0$ in the dual solve.
 
Computing the ELBO-optimal rates at each queried time requires solving the dual problem. Differentiating through  solver iterations is costly, but the following proposition shows  it is unnecessary:
 
\begin{proposition}\label{prop:matching-gradients}
Under the regularity conditions in Appendix~\ref{sec:assumption}, the $\phi$- and $\theta$-gradients of $\gM_\theta(q_t^\phi,\dot q_t^\phi)$ equal those of $\gD(\texttt{stopgrad}(\lambda_t^\star);q_t^\phi,\dot q_t^\phi,R_t^\theta)$.
\end{proposition}
 
In the following theorem, we show that CTMC Matching adds no approximation beyond the marginal family: exact
marginals recover the full posterior path law and make the variational bound tight. Moreover, under exact marginals the dual potential is precisely the log backward message from forward--backward smoothing. Let $p^\star_t(z)=\sP_\theta(Z_t=z\mid\gY)$ be the exact smoothing marginals
and $\beta_t(z)=p_\theta(\gY_{>t}\mid Z_t=z)$ the likelihood of future
observations.
 
\begin{theorem}[Exactness of CTMC Matching]
\label{thm:exact}
Under the assumptions of Appendix~\ref{sec:assumption}, for almost every $t$
the optimizer of \eqref{eq:matching} at $(p^\star_t,\dot p^\star_t)$ is the
generator of the exact smoothing posterior,
\begin{equation}
\label{eq:posterior-rates}
\widetilde R_t^\star(z,z')
=R_t^\theta(z,z')\frac{\beta_t(z')}{\beta_t(z)},
\qquad (z,z')\in E,
\end{equation}
with dual potential $\lambda_t^\star=\log\beta_t$ up to a constant.
Consequently, if $q_t^\phi=p^\star_t$ for all $t$, then
$\sQ_\phi=\sP_\theta(\cdot\mid\gY)$ and
$\gL(\phi,\theta)=-\log p_\theta(\gY)$.
\end{theorem}
 
In the next theorem, we analyze the objective when the marginals are not
exact. We show that its only optimum is the true smoothing posterior, and
that the variational posterior converges to the smoothing posterior whenever
its marginals and their time derivatives converge to the exact ones. We
measure the error of the variational marginals and of their time derivatives
by
\begin{equation}
  \delta_\phi^2 = \int_0^T \Big(\big\|\dot q_t^\phi - \dot p_t^\star\big\|_1^2
    + \big\|q_t^\phi - p_t^\star\big\|_1^2\Big)\, \mathrm{d}t .
  \label{eq:delta}
\end{equation}
 
\begin{theorem}[Convergence]\label{thm:geometry}
Under the assumptions of Appendix~\ref{sec:assumption}, the objective
$\gL(\phi,\theta)$ is a convex function of the marginal curve
$\{q_t^\phi\}_{t\in[0,T]}$, and it is minimized if and only if
$q^\phi_t = p^\star_t$ for all $t$. Moreover, suppose that the initial
distribution $p_0^\theta$ and the likelihoods $p_\theta(y_k\mid z)$ are
positive, and let $(\phi_n)_{n\ge 1}$ be a sequence of variational
parameters. If $\delta_{\phi_n}\to 0$, then
\begin{equation}
  D_{\mathrm{KL}}\big(\sQ_{\phi_n} \,\|\, \sP_\theta(\cdot\mid\gY)\big)
  \;\le\; K\,\delta_{\phi_n}^2 \;\longrightarrow\; 0
  \label{eq:quadratic}
\end{equation}
for all $n$ large enough, where the constant $K$ depends only on the
smoothing posterior and is given in Appendix~\ref{app:geometry}. Conversely,
if
$D_{\mathrm{KL}}(\sQ_{\phi_n}\,\|\,\sP_\theta(\cdot\mid\gY))\to 0$, then
$\sup_{t\in[0,T]}\|q_t^{\phi_n} - p_t^\star\|_1 \to 0$.
\end{theorem}
 
In other words, with the rates of CTMC Matching, the KL divergence to the
smoothing posterior goes to zero at least quadratically as the variational
marginals and their time derivatives approach the exact ones, and it can go
to zero only if the marginals do. A bound on the KL to the smoothing posterior that holds for every
$\phi$ is given in Proposition~\ref{prop:general-bound} of
Appendix~\ref{app:geometry}, which also discusses the case
where the optimization stops before reaching its optimum
(Remark~\ref{rem:opt-error}).
 
\subsection{Estimating the Simulation-Free ELBO}
\label{sec:estimation}
 
Once compatible rates are available at queried times, the nELBO in \eqref{eq:nelbo} contains only expectations under known one-time marginals. Following simulation-free methods for latent SDEs \citep{course2023amortized,bartosh2025sde,smith2026closing}, sampling an observation index $k\sim\gU(\{1,\dots,K\})$ and a time $t\sim\gU([0,T])$ gives the unbiased single-sequence estimator
\begin{equation}
\widehat\gL(\phi,\theta)=
\KL(q_0^\phi\Vert p_0^\theta)
- K \,{\E}_{q_{t_k}^\phi}\log p_\theta(y_k\mid Z)
+T \,\gD(\texttt{stopgrad}(\lambda_t^\star);q_t^\phi,\dot q_t^\phi,R_t^\theta).
\label{eq:sampled-loss}
\end{equation}
When the state space can be enumerated, the initial KL and reconstruction expectation are evaluated exactly. Otherwise, they may be estimated using discrete state samples, in which case their gradients with respect to $\phi$ generally require score-function estimators \citep{williams1992simple} or relaxed reparameterizations \citep{jang2017categorical}, unless additional structure makes the expectations analytically tractable. Multiple samples or numerical quadrature may also replace the single-sample estimates when lower variance is worth the additional computation.
 
To amortize inference over a dataset $\mathcal D=\{\gY^{(n)}\}_{n=1}^N$, we share the inference-network parameters $\phi$ across all observation sequences and condition the marginals on each sequence through $q_t^\phi(\cdot\mid\gY^{(n)})$. We optimize the empirical objective
$    \mathcal J(\phi,\theta)
    =\frac{1}{N}\sum_{n=1}^N
    \gL(\phi,\theta;\gY^{(n)})
$ using minibatches and average the corresponding per-sequence estimates from \eqref{eq:sampled-loss}. Algorithm~\ref{algo:ctmc_matching} summarizes the resulting \textbf{CTMC Matching} procedure for an enumerable state space. In this setting, the inference network outputs one logit per state, the marginals are obtained by a softmax, and all state-space expectations are evaluated exactly, so no discrete-gradient estimator is needed. The next section develops variants that bypass this enumeration requirement for specific structured state spaces.
 
\begin{algorithm}[t]
\caption{CTMC Matching for enumerable state spaces}
\label{algo:ctmc_matching}
\small
\begin{algorithmic}[1]
\REQUIRE Dataset $\mathcal D=\{\gY^{(n)}\}_{n=1}^N$; inference network $\ell_\phi$; generative model $(p_0^\theta,R_t^\theta,p_\theta)$
\ENSURE Learned inference and generative-model parameters $(\phi,\theta)$
\WHILE{not converged}
    \STATE Sample a minibatch $\mathcal B\subset\mathcal D$
    \STATE $\widehat{\mathcal J}\gets 0$
    \FOR{each $\gY^{(n)}=\{(t_k^{(n)},y_k^{(n)})\}_{k=1}^{K_n}$ in $\mathcal B$}
        \STATE Sample $k_n\sim\gU(\{1,\dots,K_n\})$ and $t_n\sim\gU([0,T_n])$
        \STATE $q_s^{\phi,n}\gets\mathrm{softmax}(\ell_\phi(s,\gY^{(n)}))$, for $s\in\{0,t_n,t_{k_n}^{(n)}\}$ \algcomment{query marginals directly}
        \STATE $\dot q_{t_n}^{\phi,n}\gets\operatorname{JVP}_t[q_t^{\phi,n}](t_n;1)$ \algcomment{differentiate in time}
        \STATE $\displaystyle \lambda_n^\star\gets
        \operatorname*{arg\,max}_{\lambda:\,\lambda(z_{\mathrm{ref}})=0}
        \gD(\lambda;q_{t_n}^{\phi,n},\dot q_{t_n}^{\phi,n},R_{t_n}^\theta)$ \algcomment{concave inner solve}
        \STATE $\displaystyle \widehat\gL_n\gets
        \KL(q_0^{\phi,n}\Vert p_0^\theta)
        -K_n\E_{q_{t_{k_n}^{(n)}}^{\phi,n}}\!\left[\log p_\theta(y_{k_n}^{(n)}\mid Z)\right]
        +T_n\gD(\texttt{stopgrad}(\lambda_n^\star);q_{t_n}^{\phi,n},\dot q_{t_n}^{\phi,n},R_{t_n}^\theta)$
        \STATE $\widehat{\mathcal J}\gets\widehat{\mathcal J}+\widehat\gL_n/|\mathcal B|$ \algcomment{simulation-free nELBO}
    \ENDFOR
    \STATE $(\phi,\theta)\gets\operatorname{OptimizerStep}\!\left((\phi,\theta),\nabla_{\phi,\theta}\widehat{\mathcal J}\right)$
\ENDWHILE
\RETURN $(\phi,\theta)$
\end{algorithmic}
\end{algorithm}
 
\subsection{Beyond State Enumeration}\label{sec:beyond-enumeration}
\paragraph{Interacting particle systems.} We consider CTMCs where the state space has the form $\gZ = \gV^d$ for a \textit{vocabulary} $\gV = \{1,\dots,V\}$, and state transitions affect only a single coordinate at a time (i.e., interacting particle systems (IPSs), see \citet{liggett1985interacting, lanchier2017stochastic, lanchier2024stochastic, migliorini2026efficient}).
Let $z=(z_1,\dots,z_d)\in\gV^d$, and write $z^{i\to v'}$ for the configuration obtained by replacing $z_i$ by $v'$. A transition at site $i$ from $z_i=v$ to $v'$ has prior local rate $r_{i,t}^\theta(v,v'\mid z_{N(i)})$, where $N(i)\subseteq\{1,\dots,d\}\setminus\{i\}$ is a spatial neighborhood of site $i$. Thus, for $z\ne z'$, the global rate matrix decomposes as
\begin{equation}
    R_t^\theta(z, z')
    =\sum_{i=1}^d
    r_{i,t}^\theta(z_i, z'_i\mid z_{N(i)})
    \prod_{j\ne i}\mathbf 1\{ z'_j=z_j\},
    \label{eq:global-local-generator}
\end{equation}
with diagonal entries fixed by the row-sum convention. %
 
\paragraph{Local CTMC Matching.} While CTMC Matching has overcome the need to simulate a posterior trajectory, the dual in \eqref{eq:dual} as stated still requires \textit{enumerating} the entire state space. This can be intractable for large state spaces, e.g. IPSs. To overcome this limitation, we leverage posterior marginals with a product form, as in mean-field VI \citep{opper2007variational,cohn2010mean}: $q_t^\phi(z)=\prod_{i=1}^d \pi_{i,t}^\phi(z_i)$. The time derivative of $q_t^\phi(z)$
splits into one \textit{contribution} per coordinate:
\begin{equation}
    \dot q_t^\phi(z)
    =
    \sum_{i=1}^d
    q_t^{\phi,-i}(z^{-i})\,\dot\pi_{i,t}^\phi(z_i),
    \qquad
    q_t^{\phi,-i}(z^{-i})
    =
    \prod_{j\neq i}\pi_{j,t}^\phi(z_j).
    \label{eq:product-derivative}
\end{equation}
Here, $q_t^{\phi,-i}$ denotes the marginal over all coordinates except $i$. For each site $i$ and neighborhood state $c\in\gV^{N(i)}$, we solve \eqref{eq:matching} over the $V$ local states:
\begin{equation}
\gM_{i,\theta}(\pi_{i,t},\dot\pi_{i,t};c)
=\min_{\substack{\widetilde r_{i,t}(c)\in\mathcal G_{i,c}\\
\widetilde r_{i,t}(c)^\top\pi_{i,t}=\dot\pi_{i,t}}}
\sum_{v\ne v'}\pi_{i,t}(v)
\Phi\big(\widetilde r_{i,t}(v,v'\mid c);r_{i,t}^\theta(v,v'\mid c)\big),
\label{eq:local-matching}
\end{equation}
where $\mathcal G_{i,c}$ is the space of local rates preserving the local prior's allowed transitions.
 
\begin{proposition}
\label{prop:local-global}
If every local rate satisfies $\widetilde r_{i,t}(c)^\top\pi^\phi_{i,t}=\dot\pi^\phi_{i,t}$, the global rates satisfy $\widetilde R_t^\top q^\phi_t=\dot q^\phi_t$. If the local rates minimize \eqref{eq:local-matching},
\begin{equation}
\gL_\mathrm{path}(\phi,\theta)
=\int_0^T\sum_i\E_{c\sim q_{N(i),t}^\phi}
\big[\gM_{i,\theta}(\pi_{i,t}^\phi,\dot\pi_{i,t}^\phi;c)\big] \mathrm{d} t,\quad \text{where}\quad q_{N(i),t}^\phi(c) = \prod_{j\in N(i)}\pi_{j,t}^\phi(c_j).
\label{eq:local-cost}
\end{equation}
\end{proposition}
Appendix~\ref{app:local} proves the proposition, and Appendix~\ref{app:local-details} gives the Monte Carlo gradient estimator and a training algorithm for the case where discrete neighborhood contexts require score-function gradients.
 
Let
$\sQ^{\mathrm{loc}}_\phi$ be the CTMC with the rates of Local CTMC Matching,
and $\sQ_\phi$ the CTMC with the rates that solve \eqref{eq:matching} at the
same marginals.
In the next proposition, we show that the KL divergence of Local CTMC
Matching to the smoothing posterior is the sum of two terms: the KL divergence of $\sQ_\phi$, that is the
smallest attainable by any CTMC with marginals $q_t^\phi$, and the cost of solving the local problems in \eqref{eq:local-matching} instead.
 
\begin{proposition}[Local versus global rates]
\label{prop:local-gap}
Under the assumptions of Proposition~\ref{prop:local-global},
\begin{equation}
  D_{\mathrm{KL}}\big(\sQ^{\mathrm{loc}}_\phi \,\|\, \sP_\theta(\cdot\mid\gY)\big)
  = D_{\mathrm{KL}}\big(\sQ_\phi \,\|\, \sP_\theta(\cdot\mid\gY)\big)
  + D_{\mathrm{KL}}\big(\sQ^{\mathrm{loc}}_\phi \,\|\, \sQ_\phi\big) .
  \label{eq:local-gap}
\end{equation}
\end{proposition}
In other words, the rates of Local CTMC Matching do not minimize the KL
divergence among all the rates that are compatible with the product
marginals, and the last term of \eqref{eq:local-gap} quantifies exactly what is
lost. Note that the term is zero when the sites do not interact, see Appendix~\ref{app:local-gap} for the exact conditions.
 
\begin{wrapfigure}{r}{2.25in}
  \centering
    \vspace{-10pt}
  \includegraphics[width=2.05in]{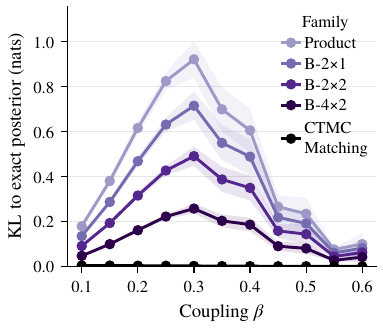}
  \caption{Stochastic Ising model on a $4\times4$ periodic lattice. KL
divergence to the exact smoothing posterior against the coupling strength
$\beta$, for Local CTMC Matching with product marginals and blocks of
$2\times1$, $2\times2$ and $4\times2$ sites, and CTMC Matching.  Means over 20 sequences, $\pm1$ SE.}
  \label{fig:ising-kl}
  \vspace{-10pt}
\end{wrapfigure}
\paragraph{Interpolating between Local CTMC Matching and CTMC Matching.}
While Local CTMC Matching avoids enumerating the state space, the restriction
to product-form marginals can be limiting in strongly interacting systems. We
now present a simple way to interpolate between Local CTMC Matching and CTMC
Matching, trading computational cost for flexibility. We follow \cite{saul1995exploiting,xing2002generalized} and let the marginals
factorize over non-overlapping blocks of sites rather than single sites: let
$B_1,\dots,B_K$ be a partition of the sites, and let
$q_t^\phi(z) = \prod_{k=1}^K \pi^\phi_{k,t}(z_{B_k})$, where $\pi^\phi_{k,t}$
is a distribution over the joint states of the sites in $B_k$. For each block $k$, and each state $c$ of the sites outside the block that
are neighbors of a site in the block, we solve \eqref{eq:local-matching} with
the site $i$ replaced by the block $B_k$. The
only change to the algorithm is that each local problem has $V^{|B_k|}$
states instead of $V$.
 
\begin{proposition}[Block marginals]
\label{prop:blocks}
Propositions~\ref{prop:local-global} and~\ref{prop:local-gap} hold with sites
replaced by blocks. Moreover, for fixed marginals, merging two blocks into
one does not increase the KL divergence to the smoothing posterior.
\end{proposition}
 
With a single block, Local CTMC Matching is CTMC Matching, so the block size
interpolates between the two. On a stochastic Ising model
(Figure~\ref{fig:ising-kl}), larger blocks bring the variational posterior
closer to the exact one at every coupling strength between neighboring
spins, and CTMC Matching recovers the exact posterior. The gap peaks at intermediate coupling: the posterior is close to a
product both for weak coupling, where the sites are nearly independent, and
for strong coupling, where it concentrates on a single configuration
(Appendix~\ref{app:ising}).
 
\section{Experiments}\label{sec:experiments}
 
\begin{figure}[t]
\centering
\begin{minipage}[t]{0.485\textwidth}
    \vspace{0mm}
    \captionof{table}{DFR parameter estimates (mean $\pm$ standard deviation over five seeds). $\circ$ denotes NeuralMJP values reported in Table~8 of \citet{seifner2023neural}; $\dagger$ denotes published FIM estimates \citep{berghaus2024neurips}.}
    \label{tab:dfr}
    \vspace{0mm}
    \centering
    \scriptsize
    \setlength{\tabcolsep}{2.0pt}
    \renewcommand{\arraystretch}{1.2}
    \begin{tabular}{@{}lcccc@{}}
    \toprule
    Method & $V$ & $r$ & $b$ & RPE (\%) \\
    \midrule
    Truth & $1.00$ & $1.00$ & $1.00$ & --- \\
    NeuralMJP$^\circ$ & $\textbf{0.98} \pm 0.05$ & $1.11 \pm 0.06$ & $1.13 \pm 0.04$ & $8.33$ \\
    FIM$^\dagger$ & $1.11$ & $\textbf{0.99}$ & $\textbf{0.98}$ & $\textbf{4.67}$ \\
    Ours & $0.95 \pm 0.02$ & $0.97 \pm 0.02$ & $0.93 \pm 0.01$ & $5.33$ \\
    \bottomrule
    \end{tabular}
\end{minipage}\hfill
\begin{minipage}[t]{0.42\textwidth}%
    \vspace{-15pt}
    \centering
    \includegraphics[width=0.88\linewidth]{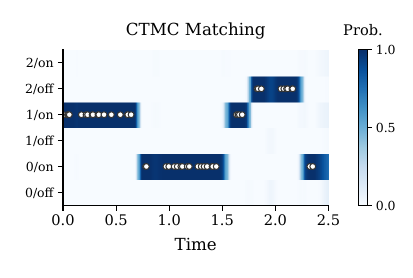}
    \par\vspace{-2mm}
    \captionof{figure}{DFR posterior inferred by CTMC Matching for a held-out trajectory. White markers are irregular observations; blue is the inferred posterior probability of each state.}
    \label{fig:dfr}
\end{minipage}
\end{figure}
 
We first validate CTMC Matching on the enumerable discrete flashing ratchet,
showing competitive performance and agreement with exact smoothing. We then consider chemical reaction networks, on truncated
benchmarks and on live-cell data, and spatial wildfires with thousands of
components. Where enumeration is infeasible, our method matches or exceeds
the baselines.
\subsection{Discrete Flashing Ratchet}
 
We first consider the discrete flashing ratchet (DFR), a six-state CTMC used as a benchmark by \citet{seifner2023neural} and \citet{berghaus2024neurips}. The model describes a particle hopping among three sites on a periodic lattice while an asymmetric potential switches on and off. Its joint state is $Z_t=(I_t,S_t)\in\{0,1,2\}\times\{\mathrm{ON},\mathrm{OFF}\}$, where $I_t$ is the particle position and $S_t$ is the potential configuration. When the potential is active, the site energies are $U_i=Vi$, and jumps toward lower-energy sites are favored. When it is inactive, spatial jumps are symmetric with rate $b$; the potential switches at rate $r$. At unit temperature, the nonzero off-diagonal rates are
\begin{equation}\label{eq:dfr-rates}
\begin{aligned}
R^\theta\big((i,\mathrm{ON}),(j,\mathrm{ON})\big)
    &= \exp\!\left[-\tfrac{V}{2}(j-i)\right], \qquad i\neq j,\\
R^\theta\big((i,\mathrm{OFF}),(j,\mathrm{OFF})\big)
    &= b, \qquad i\neq j,\\
R^\theta\big((i,s),(i,\bar{s})\big) &= r,
\end{aligned}
\end{equation}
where $\bar{s}$ denotes the opposite potential configuration and $\theta=(V,r,b)$ are the parameters to be learned. We use the irregular-grid setting of \citet{seifner2023neural}, with both coordinates  observed on a grid sampled independently for each trajectory. The intervening jump times and visited states are latent; we jointly learn $\theta$ and infer the posterior dynamics between observations. Table~\ref{tab:dfr} shows competitive parameter recovery relative to the simulation-based NeuralMJP baseline \citep{seifner2023neural} and the FIM baseline \citep{berghaus2024neurips}. In a controlled comparison with the same encoder and
initialization, CTMC Matching reaches an RPE below
$10\%$ after about $0.25$ hours of training, against about $6$ hours for
NeuralMJP, and each training step is six to seven times faster
(Appendix~\ref{app:cost}). Figure~\ref{fig:dfr} shows the inferred posterior on a held-out trajectory, and Appendix~\ref{app:exp-details-dfr} compares it with exact forward--backward smoothing.
 
\subsection{Chemical Reaction Networks}\label{sec:crns}
\begin{table}[!b]
\centering
\footnotesize
\setlength{\tabcolsep}{2.5pt}
\caption{Latent trajectory inference and parameter learning for the benchmark datasets from \cite{eichentropic}. Posterior MSE is mean $\pm$ SE over the 100 benchmark trajectories, using our reproductions against an exact smoother. EP RPE uses the published estimates in \citet[][Table~8]{eichentropic}.}
\begin{tabular*}{\linewidth}{@{\extracolsep{\fill}}lrrrrrr@{}}
\toprule
 & \multicolumn{2}{c}{Gene} & \multicolumn{2}{c}{Enzyme} & \multicolumn{2}{c}{LV} \\
\cmidrule(lr){2-3}\cmidrule(lr){4-5}\cmidrule(lr){6-7}
Method & MSE $\downarrow$ & RPE (\%) $\downarrow$ & MSE $\downarrow$ & RPE (\%) $\downarrow$ & MSE $\downarrow$ & RPE (\%) $\downarrow$ \\
\midrule
\textit{Exact (reference)} & --- & $0.100$ & --- & $0.314$ & --- & $1.407$ \\
\midrule
CTMC Matching & $\textbf{0.105} \pm 0.008$ & $\textbf{0.029}$ & $\textbf{0.001} \pm 0.001$ & $\textbf{0.330}$ & $\textbf{0.618} \pm 0.523$ & $\textbf{3.645}$ \\
EP & $0.184 \pm 0.014$ & $0.370$ & $0.270 \pm 0.032$ & $4.000$ & $0.679 \pm 0.118$ & $34.000$ \\
FFBS-ent & $2.932 \pm 0.286$ & --- & $1.326 \pm 0.136$ & --- & $2.473 \pm 0.208$ & --- \\
G ADS & $606.621 \pm 92.174$ & --- & $14.802 \pm 6.333$ & --- & $1.924 \pm 0.178$ & --- \\
MBVI & $2.297 \pm 0.138$ & --- & $0.434 \pm 0.040$ & --- & $1.674 \pm 0.094$ & --- \\
\bottomrule
\end{tabular*}
\label{tab:synthetic-crns}
\end{table}
 
\begin{figure}[!t]
    \centering
    \begin{minipage}[b]{0.29\textwidth}
        \centering
        \includegraphics[width=\linewidth]{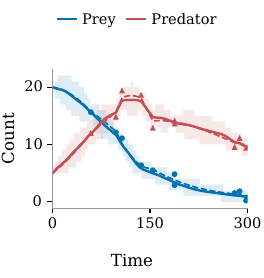}
    \end{minipage}\hspace{0.03\textwidth}
    \begin{minipage}[b]{0.585\textwidth}
        \centering
        \includegraphics[width=\linewidth]{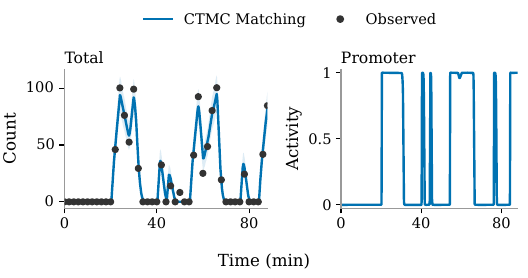}
    \end{minipage}
    \caption{CTMC Matching posteriors for two CRNs. Markers denote noisy count observations, and shading denotes the central $90\%$ credible intervals. \emph{Left:} Lotka--Volterra; solid lines show means, dashed lines the exact truncated smoother. \emph{Right:}
    reconstructed total transcript count and promoter-on probability for a held-out trajectory from \citet{rullan2018optogenetic}.
}
 
    \label{fig:lfns-reconstruction}
\end{figure}
 
Stochastic chemical reaction networks (CRNs) are CTMCs whose states record the molecule counts of interacting species \citep{gillespie1977exact,wilkinson2018stochastic}. A reaction $\rho$ changes the count vector $z\in\mathbb N_0^d$ by a stoichiometric increment $\nu_\rho\in\mathbb Z^d$ and occurs with propensity $a_\rho^\theta(z)$. The rates are
\begin{equation}\label{eq:crn-generator}
    R^\theta(z,z')
    =\sum_{\rho:\,z+\nu_\rho=z'}a_\rho^\theta(z),
    \qquad z'\neq z.
\end{equation}
We use the gene-expression, enzyme-kinetics, and Lotka--Volterra benchmarks of \citet{eichentropic}, generating 100 trajectories per model with their released code.
Each trajectory has ten Gaussian-corrupted observations at irregular times. We compare against the expectation propagation (EP) method of \citet{eichentropic}, its simplified variant FFBS-ent, a Gaussian assumed density smoother (ADS) \citep{cseke2016expectation}, and moment-based VI \citep{wildner2019moment}. For details on each kinetic model, see Appendix \ref{app:exp-details-crns}.
Following \cite{eichentropic}, we evaluate \textit{latent trajectory inference}, via the mean squared error (MSE) of posterior means against an exact smoother with rates fixed to their true values, and \textit{parameter learning}, via the relative parameter error (RPE) over selected parameters. Our method attains the lowest error among approximate
methods (Table~\ref{tab:synthetic-crns}).
\paragraph{Real transcription data.}
We next consider the live-cell transcription measurements of \citet{rullan2018optogenetic} under low- and high-illumination conditions. We fit the promoter/stage CTMC of \citet{mikelson2020likelihood}, learning all four kinetic rates with a product of one Bernoulli promoter marginal and eight Poisson count marginals, without truncating the count space. Figure~\ref{fig:lfns-reconstruction} shows representative held-out reconstructions. Appendix~\ref{app:transcription-model} gives the model, protocol, and complete results.
 
\begin{figure}[!b]
\centering
\begin{minipage}[t]{0.50\textwidth}
    \vspace{0pt}
    \centering
    \captionof{table}{One-day-ahead forecasting on all 3{,}337 test windows from 2021.}
    \label{tab:fire-daily}
    \footnotesize
    \setlength{\tabcolsep}{2pt}
    \begin{tabular}{lccc}
    \toprule
    Metric & \textit{Persistence} & UTAE & Ours \\
    \midrule
    AP $\uparrow$        & $0.231$ & $\mathbf{0.596}$ & $0.571$ \\
    F1 $\uparrow$        & $0.445$ & $0.502$ & $\mathbf{0.543}$ \\
    Precision $\uparrow$ & $0.704$ & $0.365$ & $\mathbf{0.708}$ \\
    Recall $\uparrow$    & $0.326$ & $\mathbf{0.800}$ & $0.440$ \\
    IoU $\uparrow$       & $0.286$ & $0.335$ & $\mathbf{0.373}$ \\
    BCE $\downarrow$     & $0.042$ & $0.015$ & $\mathbf{0.012}$ \\
    \bottomrule
    \end{tabular}
\end{minipage}\hfill
\begin{minipage}[t]{0.44\textwidth}
    \vspace{0pt}
    \centering
    \includegraphics[width=0.92\linewidth]{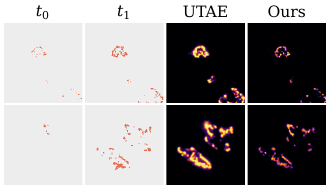}
    \par\vspace{-2mm}
    \captionof{figure}{One-day-ahead forecasts on two held-out fires. }
    \label{fig:fire-daily-panels}
\end{minipage}
\end{figure}
 
\subsection{Wildfires as Interacting Particle Systems}\label{sec:wildfires}
Wildfire spread is commonly modeled with stochastic cellular automata whose local transition probabilities depend on neighboring cells and spatial covariates \citep{clarke1994cellular,hargrove2000simulating,grieshop2024data}.
Latent interacting CTMCs provide a continuous-time alternative, and enable incorporating noisy satellite observations separated by several hours. Existing inference methods use sequential Monte Carlo, requiring multiple simulated trajectories during training \citep{migliorini2026efficient}.
 
\begin{figure}%
\centering
\begin{minipage}[t]{0.47\textwidth}
    \vspace{0pt}
    \centering
    \includegraphics[width=0.94\linewidth]{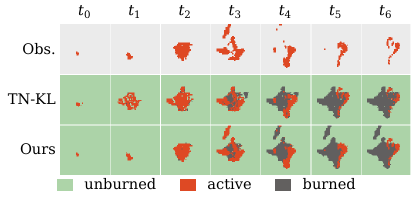}
    \par\vspace{2mm}
    \captionof{figure}{Weekly wildfire smoothing example. While TwistNet--KL misses some details, CTMC Matching  perfectly reconstructs the active states over the entire week.}
    \label{fig:fire-weekly-smoothing}
\end{minipage}\hfill
\begin{minipage}[t]{0.50\textwidth}
    \vspace{0pt}
    \captionof{table}{Weekly wildfire results: %
    mean per-pixel binary cross-entropy $\pm2$ SE %
    over 26 held-out sequences. Baselines   from \citet{migliorini2026efficient}; italicized rows are observation-free predictors. Training time and peak memory are described in Appendix~\ref{app:cost}.}
    \label{tab:fire-weekly}
    \vspace{1mm}
    \centering
    \scriptsize
    \setlength{\tabcolsep}{1.5pt}
    \resizebox{\linewidth}{!}{%
    \begin{tabular}{lcccc}
    \toprule
    Method & Reconstruction $\downarrow$ & Prediction $\downarrow$ & Time (h) $\downarrow$ & Mem.\ (GiB) $\downarrow$ \\
    \midrule
    \textit{Persistence} & -- & $2.23 \pm 0.61$ & -- & -- \\
    \textit{All unburned} & -- & $1.79 \pm 0.53$ & -- & -- \\
    \midrule
    TwistNet -- KL & $1.05 \pm 0.39$ & $1.42 \pm 0.50$ & $10.6$ & $7.2$ \\
    TwistNet -- DRE & $1.70 \pm 0.53$ & $1.65 \pm 0.53$ & $12.0$ & $7.8$ \\
    NAS-X & $1.79 \pm 0.53$ & $1.58 \pm 0.52$ & $10.2$ & $8.7$ \\
    NASMC & $3.35 \pm 0.90$ & $1.99 \pm 0.56$ & $8.6$ & $8.7$ \\
    \midrule
    Ours & $\mathbf{<0.01}\pm 0.00$ & $\mathbf{1.22} \pm 0.24$ & $\mathbf{1.6}$ & $\mathbf{2.7}$ \\
    \bottomrule
    \end{tabular}
    }
\end{minipage}
\end{figure}
 
Following \citet{migliorini2026efficient}, we use WildFireSpreadTS \citep{gerard2023wildfirespreadts} and assign each pixel a latent state in $\{\mathsf U,\mathsf A,\mathsf B\}$, denoting unburned, actively burning, and burned out. Binary satellite detections are linked to these states through a Bernoulli emission. The $64\times64$ and $128\times128$ settings have $3^{4096}$ and $3^{16{,}384}$ global configurations, respectively, so we use local CTMC Matching with factorized variational marginals and neighbor-dependent ignition rates. Appendix~\ref{app:exp-details-wildfires} gives further details. We evaluate weekly smoothing and free-running forecasting in the setup of \citet{migliorini2026efficient} and, leveraging the scalability of our approach, one-day-ahead forecasting at the larger scale of \citet{gerard2023wildfirespreadts}.
 
\subsubsection{Daily forecasting}\label{sec:fire-daily}
 
For the daily task, we train on fires from 2018--2020 and evaluate one-day-ahead predictions on 3{,}337 windows from 2021. Given five observed days, we roll the learned prior forward from the filtered state and compare against persistence and a UTAE model \citep{garnot2021panoptic}, the strongest model benchmarked in \cite{gerard2023wildfirespreadts}, trained via binary cross-entropy. Table~\ref{tab:fire-daily} shows that CTMC Matching improves F1, precision, IoU, and binary cross-entropy, while UTAE attains higher average precision and recall. Figure~\ref{fig:fire-daily-panels} illustrates the qualitatively sharper, connected forecasts produced by the CTMC prior. Appendix~\ref{app:fire-daily} gives further results.
 
\subsubsection{Weekly forecasting}\label{sec:fire-weekly}
 
The weekly benchmark of \citet{migliorini2026efficient} contains seven daily $64\times64$ detection masks per sequence. Reconstruction conditions on the full week, whereas prediction rolls the learned prior forward for six days from the initial detections without further observations. Table~\ref{tab:fire-weekly} shows that Local CTMC Matching achieves the lowest binary cross-entropy in both settings, including near-zero reconstruction error against the observed masks (Figure~\ref{fig:fire-weekly-smoothing}). Our method reaches its reported checkpoint in $1.6$
hours, against $8.6$ to $12$ hours for the baselines, with about a third
of the memory. In Appendix~\ref{app:fire-heldout} we explore an additional task of masked reconstruction: we hide days 1, 3 and 5 from every method and
score them against the held-out detections. Our method attains a binary
cross-entropy of $0.99$, against $1.82$ or more for the baselines.
 
\section{Conclusion}
 
We have presented, to our knowledge, the first simulation-free variational inference method for latent CTMCs. CTMC Matching replaces sequential latent-trajectory simulation with a direct parameterization of the time marginals, constructs posterior rates from the exponential tilt of a concave dual problem, and is exact at the exact marginals.
The resulting ELBO can be optimized end to end without differentiating through the inner solve. Across problems ranging from enumerable state spaces to chemical reaction networks and wildfire systems with thousands of interacting components, our method matches or surpasses existing baselines. We believe this makes latent CTMCs practical in regimes where existing inference methods are prohibitively costly or simply inapplicable.
 
Several limitations remain. Each objective evaluation requires an inner dual optimization, which may become costly when the dual is poorly conditioned; amortizing or simplifying this solve is an important direction for future work. Moreover, our treatment of non-enumerable state spaces uses product-form and block-form marginal distributions, which may fail to capture posterior dependencies induced by strong interactions. Extending local CTMC Matching to richer marginal families, such as autoregressive models, could address this limitation.
 
\subsection*{AI use statement}
 
In this work, we used generative AI tools for
formulating mathematical claims,
assisting in the writing of proofs design,
and
implementing methods.
We have not used generative AI tools for
helping develop theoretical models or conceptual frameworks,
providing critical ingredients for proving mathematical claims,
interpreting results,
generating synthetic data sets,
proposing or refining hypotheses,
assisting with translation,
cleaning and reformatting datasets, or
supporting qualitative and thematic data analysis.
 
Additionally, we used generative AI tools for
creating or modifying scientific figures or images,
creating or editing software code,
drafting parts of our research paper,
summarizing or analyzing existing literature,
discovering research topics or identify gaps,
sourcing/searching for information,
editing our research paper to improve readability, and
identifying relevant literature.
We have reviewed all AI-assisted work by verifying LLM-generated code, verifying information, and by checking for potential plagiarism for research ideas through manual literature survey.
We take responsibility for the final content of this work, including text, claims or artifacts produced with the aid of generative AI.

\subsubsection*{Acknowledgments}
GM is supported by a fellowship from the Hasso Plattner Institute (HPI) Research Center in Machine Learning and Data Science at UCI.
This work was supported by US National Science Foundation under award 2425932 and by the National Institutes of Health under award 1R01CA297869.

 
 
\bibliography{iclr2027_conference}
\bibliographystyle{iclr2027_conference}
\appendix
 
\clearpage
\section{A Primer on Continuous-Time Markov Chains}\label{app:ctmc-primer}
\subsection{Assumptions}\label{sec:assumption}
Let $Z_{[0,T]}$ be a CTMC on a finite state space $\gZ$, with path law $\sP$, marginal probabilities
$p_t(z)=\sP(Z_t=z)$, and time-dependent rate matrix $R_t$. Thus, $R_t(z,z')\geq0$ for $z'\ne z$ and
\begin{equation}
R_t(z,z)=-\sum_{z'\ne z}R_t(z,z').
\label{eq:rate-diagonal}
\end{equation}
 
\paragraph{Basic regularity.}
All rate functions are measurable and bounded on $[0,T]$, which ensures
nonexplosion in the finite-state setting. When using the
$O(\Delta t^2)$ short-time expansion below, we additionally assume that
$t\mapsto R_t$ is locally Lipschitz. We write $p_0$ for the initial
distribution.
 
\paragraph{Standing assumptions for CTMC Matching.}
The prior has a fixed off-diagonal support $E$: for every time and parameter
value under consideration, $R_t^\theta(z,z')>0$ on $E$ and vanishes outside
$E$. The directed graph $(\gZ,E)$ is strongly connected. The prescribed
marginal curve $t\mapsto q_t^\phi$ is positive and piecewise continuously
differentiable; all statements involving $\dot q_t^\phi$ are understood at
times where the derivative exists. These conditions guarantee that the
master-equation constraint in \eqref{eq:matching} is feasible and that the
KL-optimal rates and gauge-fixed dual potential are unique. In implementations,
positivity and connectivity may be enforced with a small rate floor.
 
\paragraph{Path-space KL and exactness.}
Whenever a path-space KL divergence is used, we assume
$q_0^\phi\ll p_0^\theta$ and restrict the variational rates to the prior
support, so that $\sQ_\phi\ll\sP_\theta$; the displayed expectations are also
assumed finite. The exactness result in Theorem~\ref{thm:exact} additionally
assumes $p_\theta(y_k\mid z)>0$ for every observation and state. Its conclusions
hold almost everywhere in time, so derivatives need not exist at observation
times. Proposition~\ref{prop:matching-gradients} further requires differentiable
dependence of $q_t^\phi$, $\dot q_t^\phi$, and $R_t^\theta$ on their parameters,
with the support $E$ held fixed.
 
\subsection{Master Equation}
In this section, we show that the master equation can be intuitively derived from the definition of CTMC given in Section \ref{sec:ctmc}, under the assumptions in Section \ref{sec:assumption}. For a more detailed treatment, see \cite{norris, liggett1985interacting}.
As $\Delta t\downarrow0$, the short-time transition kernel satisfies
\begin{equation}
\sP(Z_{t+\Delta t}=z'\mid Z_t=z)
=\delta_{z,z'}+\Delta t\,R_t(z,z')+O(\Delta t^2).
\label{eq:short-time-kernel}
\end{equation}
In particular, the probability of a jump from $z$ to $z'\ne z$ is $\Delta t\,R_t(z,z')+O(\Delta t^2)$, whereas the probability of remaining in $z$ is
\begin{equation} \label{eq:pr_of_staying}
    1+\Delta t\,R_t(z,z)+O(\Delta t^2) =1-\Delta t\sum_{y\ne z}R_t(z,y)+O(\Delta t^2).
\end{equation}
 
Using the law of total probability and separating paths that remain in $z$ from those that arrive from another state gives
\begin{align*}
p_{t+\Delta t}(z)
={}&p_t(z)\left[1-\Delta t\sum_{y\ne z}R_t(z,y)\right]
+\Delta t\sum_{y\ne z}p_t(y)R_t(y,z)+O(\Delta t^2).
\end{align*}
Subtracting $p_t(z)$, dividing by $\Delta t$, and taking $\Delta t\downarrow0$ yields the master equation
\begin{align}
\dot p_t(z)
&=\sum_{y\ne z}p_t(y)R_t(y,z)
-p_t(z)\sum_{y\ne z}R_t(z,y)
=\sum_y p_t(y)R_t(y,z).
\label{eq:master-equation-appendix}
\end{align}
Because every row of a rate matrix sums to zero,
\begin{equation}
\sum_z\dot p_t(z)
=\sum_y p_t(y)\sum_z R_t(y,z)
=0,
\end{equation}
so the master equation preserves total probability mass.
 
\subsection{From Path Density to an ELBO}\label{app:ctmc-elbo}
Next, we show that the path density of a CTMC, a crucial quantity for the nELBO objective in \eqref{eq:nelbo}, can also be intuitively derived from first principles.
 
\paragraph{Survival probability.} Conditionally on being in a state $z$ at time $s$, let $H_z(s,t)$ denote the probability of remaining in $z$ throughout $[s,t]$, i.e. the survival probability of the holding time in state $z$. If we want to expand the terminal time to $t+\Delta t$, by the Markov property and the probability of no state transitions being given by equation~\eqref{eq:pr_of_staying}, we get
\[
H_z(s,t+\Delta t)=H_z(s,t)[1+R_t(z,z)\Delta t+o(\Delta t)].
\]
Rearranging and taking a limit gives
\[
\partial_tH_z(s,t)=R_t(z,z)H_z(s,t),\qquad H_z(s,s)=1.
\]
Solving this scalar equation gives
\begin{equation}
H_z(s,t)=\exp\left[\int_s^t R_u(z,z)\,\mathrm{d}u\right].
\label{eq:survival}
\end{equation}
 
\paragraph{Density of a jump trajectory.} We can now use this survival probability to construct the density of a jump trajectory. Let a trajectory $\omega$ have ordered jump times
\begin{equation}
0 < s_1 < \cdots < s_N < T,
\label{eq:ordered-jump-times}
\end{equation}
and corresponding states $(z_0,\ldots,z_N)$, where $z_{j-1}\neq z_j$. We set $s_0=0$ and $s_{N+1}=T$, so that the process is in state $z_j$ on $[s_j,s_{j+1})$. Suppose the process is in state $z_{j-1}$ at time $s_{j-1}$. The probability that it remains in $z_{j-1}$ until time $s_j$ and then jumps to $z_j$ during an infinitesimal interval of length $\mathrm{d}s_j$ is
\begin{equation}
H_{z_{j-1}}(s_{j-1},s_j)
R_{s_j}(z_{j-1},z_j)\,\mathrm{d}s_j.
\label{eq:holding-jump-element-new}
\end{equation}
Thus, by the Markov property, the probability associated with a trajectory having the specified state sequence and jump times in infinitesimal neighborhoods of $(s_1,\ldots,s_N)$ is
\begin{equation}
\begin{aligned}
\sP\left(Z_{[0,T]}\in\mathrm{d}\omega\right)
={}&
p_0(z_0)
\prod_{j=1}^N
\left[
H_{z_{j-1}}(s_{j-1},s_j)
R_{s_j}(z_{j-1},z_j)\,
\mathrm{d}s_j
\right]
H_{z_N}(s_N,T).
\end{aligned}
\label{eq:path-element-new}
\end{equation}
 
To turn this expression into a path density, we introduce a reference measure $\mu$ as follows. For each $N$ and each admissible state sequence $(z_0,\ldots,z_N)$, we use Lebesgue measure $\mathrm{d}s_1\cdots\mathrm{d}s_N
$
on the space of $N$ jump times $\left\{
(s_1,\ldots,s_N):
0<s_1<\cdots<s_N<T
\right\}$,
and use counting measure over $N$ and over the discrete state sequences.
 
With respect to this reference measure, \eqref{eq:path-element-new} gives the path density
\begin{equation}
\begin{aligned}
\frac{\mathrm{d}\sP}{\mathrm{d}\mu}(\omega)
={}&
p_0(z_0)
\prod_{j=0}^N
H_{z_j}(s_j,s_{j+1})
\prod_{j=1}^N
R_{s_j}(z_{j-1},z_j).
\end{aligned}
\label{eq:path-density-product-new}
\end{equation}
 
Substituting the survival probability from \eqref{eq:survival}, we obtain
\begin{equation}
\begin{aligned}
\frac{\mathrm{d}\sP}{\mathrm{d}\mu}(\omega)
={}&
p_0(z_0)
\prod_{j=0}^N
\exp\left[
\int_{s_j}^{s_{j+1}}
R_t(z_j,z_j)\,\mathrm{d}t
\right]
\prod_{j=1}^N
R_{s_j}(z_{j-1},z_j)
\\
={}&
p_0(z_0)
\exp\left[
\int_0^T R_t(Z_t,Z_t)\,\mathrm{d}t
\right]
\prod_{j=1}^N
R_{s_j}(z_{j-1},z_j).
\end{aligned}
\label{eq:path-density-expanded-new}
\end{equation}
 
\paragraph{Kullback--Leibler divergence between CTMCs.} Consider a second CTMC law $\sQ$ with initial distribution $q_0$, marginals $q_t$, and rates $\widetilde R_t$. Using the same reference measure, its log-density ratio with respect to $\sP$ is
\begin{align}
\log\frac{\mathrm d\sQ}{\mathrm d\sP}(\omega)
=\log\frac{q_0(z_0)}{p_0(z_0)}
+\sum_{j=1}^N\log\frac{\widetilde R_{s_j}(z_{j-1},z_j)}{R_{s_j}(z_{j-1},z_j)}
+\int_0^T\left[\widetilde R_t(Z_t,Z_t)-R_t(Z_t,Z_t)\right]\,\mathrm{d}t.
\label{eq:path-ratio}
\end{align}
If $q_0\ll p_0$ and $\widetilde R_t(z,z')=0$ whenever $R_t(z,z')=0$, then $\sQ\ll\sP$, and the KL divergence is well defined:
\begin{equation}
    D_\mathrm{KL}(\sQ\,||\,\sP) \coloneq \E_\sQ\left[\log\frac{\mathrm d\sQ}{\mathrm d\sP}(\omega) \right]
\end{equation}
 
We now turn each path-space expectation into an expectation with respect to the marginals of $\sQ$. The initial-state contribution is
\begin{equation}
\E_{\sQ}\left[\log\frac{q_0(Z_0)}{p_0(Z_0)}\right]
=\sum_z q_0(z)\log\frac{q_0(z)}{p_0(z)}
=D_\mathrm{KL}(q_0\,||\,p_0).
\end{equation}
For the staying contribution, Fubini's theorem and the diagonal convention give
\begin{align}
\E_{\sQ}\left[\int_0^T
\big(\widetilde R_t(Z_t,Z_t)-R_t(Z_t,Z_t)\big)\,\mathrm{d}t\right]
&=\int_0^T\E_{q_t}\left[
\widetilde R_t(Z,Z)-R_t(Z,Z)
\right]\,\mathrm{d}t\notag\\
&=\int_0^T\E_{q_t}\left[
\sum_{z'\ne Z}\big(-\widetilde R_t(Z,z')+R_t(Z,z')\big)
\right]\,\mathrm{d}t.
\end{align}
Finally, Campbell's theorem \citep{kingman1992poisson} converts the sum over random jump times into a time integral:
\begin{equation}
\E_{\sQ}\left[\sum_{j=1}^N
\log\frac{\widetilde R_{s_j}(z_{j-1},z_j)}{R_{s_j}(z_{j-1},z_j)} \right]
=\int_0^T \E_{q_t}\left[
\sum_{z' \neq Z} \widetilde R_t(Z,z')
\log\frac{\widetilde R_t(Z,z')}{R_t(Z,z')} \right] \,\mathrm{d}t.
\end{equation}
 
Combining these three contributions yields
\begin{equation}
D_\mathrm{KL}(\sQ\,||\,\sP)
=D_\mathrm{KL}(q_0\,||\,p_0)
+\int_0^T\E_{q_t}\left[
\sum_{z'\ne Z}
\Phi\big(\widetilde R_t(Z,z');R_t(Z,z')\big)
\right]\,\mathrm{d}t,
\label{eq:path-kl-from-components}
\end{equation}
where $\Phi(f;a)=f\log\frac{f}{a}-f+a$.
 
\paragraph{The ELBO objective.}
Finally, we consider the prior path law $\sP_\theta$ and the variational law $\sQ_\phi$. Conditional independence gives the path likelihood
\begin{equation}
    p_\theta(\gY\mid\omega)
=\prod_{k=1}^K p_\theta(y_k\mid Z_{t_k}),
\label{eq:path-likelihood}
\end{equation}
and by Bayes' rule
\begin{align}
\log\frac{\mathrm d\sQ_\phi}
{\mathrm d\sP_\theta(\cdot\mid\gY)}(\omega)
={}&\log\frac{\mathrm d\sQ_\phi}{\mathrm d\sP_\theta}(\omega)
-\sum_{k=1}^K\log p_\theta(y_k\mid Z_{t_k})
+\log p_\theta(\gY).
\end{align}
Taking expectations under $\sQ_\phi$ gives
\begin{align}
D_\mathrm{KL}\!\left(\sQ_\phi\,||\,
\sP_\theta(\cdot\mid\gY)\right) & \coloneq \E_{\sQ_\phi}\left[\log\frac{\mathrm d\sQ_\phi}
{\mathrm d\sP_\theta(\cdot\mid\gY)}(\omega)\right]  \\
&=D_\mathrm{KL}(\sQ_\phi\,||\,\sP_\theta)
-\sum_{k=1}^K\E_{q_{t_k}^\phi}
\left[\log p_\theta(y_k\mid Z_{t_k})\right]
+\log p_\theta(\gY).
\label{eq:nelbo-kl}
\end{align}
Substituting \eqref{eq:path-kl-from-components}, the first two terms on the right-hand side are exactly $\gL(\phi,\theta)$ in \eqref{eq:nelbo}. For fixed $\theta$, the log evidence does not depend on $\phi$, so minimizing the nELBO is equivalent to minimizing the reverse KL divergence to the smoothing posterior.
 
\section{Proofs for CTMC Matching}\label{sec:proofs}
 
This section collects the proofs of all formal results in Section~\ref{sec:ctmc-matching}.
Appendix~\ref{app:matching} characterizes the freedom left by fixed marginals;
Appendix~\ref{app:matching-rates} establishes feasibility, primal and dual
attainment, the exponential tilt, and uniqueness; Appendix~\ref{app:gradients}
justifies the stop-gradient estimator; Appendix~\ref{app:exact} proves exact
posterior recovery; Appendix~\ref{app:geometry} proves the
convergence result of Theorem~\ref{thm:geometry}, together with a bound that
holds for arbitrary marginals; Appendix~\ref{app:local} lifts the construction
to factorized interacting systems and decomposes the path cost;
and Appendix~\ref{app:local-gap} compares the local rates with the globally
optimal ones and extends the results to block marginals.
 
\subsection{Freedom at Fixed Marginals}\label{app:matching}
 
\begin{proof}[Proof of Remark~\ref{remark:freedom}]
If both rate matrices satisfy the master equation, subtraction gives
\begin{equation}
    \widetilde R_t^\top q_t^\phi-(R_t^0)^\top q_t^\phi
    =\dot q_t^\phi-\dot q_t^\phi=0.
\end{equation}
Writing $S_t=\widetilde R_t-R_t^0$, this is $S_t^\top q_t^\phi=0$.
 
Conversely, suppose $S_t^\top q_t^\phi=0$. Then
\begin{equation}
\begin{aligned}
    \widetilde R_t^\top q_t^\phi
    &=(R_t^0+S_t)^\top q_t^\phi \\
    &=(R_t^0)^\top q_t^\phi+S_t^\top q_t^\phi
    =\dot q_t^\phi.
\end{aligned}
\end{equation}
The constructed process and the proposed curve therefore solve the same forward equation from the same initial distribution, and uniqueness implies that their marginals are equal. Notice that $S_t$ itself need not be a generator: its entries may be negative, but the sum $R_t^0+S_t$ must have nonnegative off-diagonal rates and respect the required transition support.
\end{proof}
 
\subsection{KL-Optimal Transition Rates}\label{app:matching-rates}
 
\begin{proof}[Proof of Proposition~\ref{prop:matching}]
Fix a time $t$ and abbreviate $q=q_t^\phi$, $\dot q=\dot q_t^\phi$, and $R=R_t^\theta$. The argument follows the convex-duality proofs of \citet{mielke2014relation} and \citet{patterson2019large}.
\paragraph{Existence of a strictly positive feasible point.}
For an allowed transition $(z,z')\in E$, define its probability flux by
\[
    f(z,z')=q(z)\widetilde R(z,z').
\]
The master equation can then be rewritten as a divergence of this flux on the transition graph \citep{lim2020hodge}:
\begin{equation}
    \dot q(z)
    =
    \sum_{y:(y,z)\in E} f(y,z)
    -
    \sum_{y:(z,y)\in E} f(z,y).
    \label{eq:flux-divergence}
\end{equation}
 
We first construct a nonnegative flow satisfying
\eqref{eq:flux-divergence}. Fix a reference state $z_0$. For every
$z\neq z_0$ with $\dot q(z)>0$, choose a directed path
$P_{z_0\to z}$ and send $\dot q(z)$ units of flow from $z_0$ to $z$.
For every $z\neq z_0$ with $\dot q(z)<0$, choose a directed path
$P_{z\to z_0}$~and send $-\dot q(z)$ units from $z$ to $z_0$. Strong
connectivity guarantees that all these paths exist. Explicitly, for an
allowed edge $e\in E$, define
\begin{align}
f^0(e)
={}&
\sum_{\substack{z\neq z_0\\ \dot q(z)>0}}
\dot q(z)\,\mathbf 1\{e\in P_{z_0\to z}\}
+
\sum_{\substack{z\neq z_0\\ \dot q(z)<0}}
[-\dot q(z)]\,\mathbf 1\{e\in P_{z\to z_0}\}.
\label{eq:feasible-reference-flow}
\end{align}
This flow is nonnegative and along each chosen path the incoming and outgoing
contributions cancel at every intermediate state. At a non-reference state
$z$, the path ending or beginning there therefore contributes exactly
$\dot q(z)$ to its divergence. At the reference state, the divergence is
\[
    -\sum_{z\neq z_0}\dot q(z)=\dot q(z_0),
\]
because $\sum_z\dot q(z)=0$. Hence $f^0$ has divergence $\dot q$ at every
state.
 
We next modify $f^0$ to make it positive without changing its divergence.
For every allowed edge $e=(z,z')$, strong connectivity provides a
directed path from $z'$ back to $z$. Together with $e$, this path forms
a directed cycle. Sending one unit of flow around a directed cycle has
zero divergence, since each visited state receives and emits the same
amount. Let $c$ be the sum of one such unit cycle flow for every
$e\in E$. Then $c(e)>0$ on every allowed edge and $c$ has zero
divergence.
 
Consequently, for any $\alpha>0$ the flow
\[
    f^+=f^0+\alpha c
\]
is strictly positive on every allowed edge, while its divergence remains
$\dot q$. Finally, since $q(z)>0$, define
\[
    \widetilde R^+(z,z')=\frac{f^+(z,z')}{q(z)},
    \qquad (z,z')\in E,
\]
and set the diagonal entries by the row-sum convention. Then
$\widetilde R^+$ is a strictly positive generator on the prescribed
support and satisfies
\[
    (\widetilde R^+)^\top q=\dot q.
\]
 
\paragraph{Why the minimum is attained and unique.}
For each allowed transition,
\begin{equation}
    \frac{\partial^2}{\partial r^2}
    \left[q(z)\Phi\big(r;R(z,z')\big)\right]
    =\frac{q(z)}{r}>0,
    \qquad r>0.
\end{equation}
With the convention $0\log0=0$, the cost extends continuously and strictly convexly to $r=0$, and it tends to infinity when any rate tends to infinity. There are finitely many rates, so every bounded-cost set is bounded. The feasible set is closed and, by the preceding construction, nonempty. A minimum therefore exists and is unique.
 
\paragraph{Deriving the optimal rates.} Attach a multiplier $\lambda(z)$ to the master equation at each state. The resulting Lagrangian is
\begin{equation}
\mathcal A(\widetilde R,\lambda)
=\sum_{(z,z')\in E}q(z)\Phi\big(\widetilde R(z,z');R(z,z')\big)
-\lambda^\top\big(\widetilde R^\top q-\dot q\big).
\label{eq:rate-lagrangian}
\end{equation}
To differentiate it, first expand the multiplier term. Using the diagonal convention,
\begin{align}
\lambda^\top\widetilde R^\top q
&=\sum_zq(z)\sum_{z'}\widetilde R(z,z')\lambda(z')\notag\\
&=\sum_{(z,z')\in E}q(z)\widetilde R(z,z')
\big[\lambda(z')-\lambda(z)\big].
\label{eq:generator-pairing}
\end{align}
Substitution into \eqref{eq:rate-lagrangian} gives
\begin{align}
\mathcal A(\widetilde R,\lambda)
={}&\lambda^\top\dot q\notag\\
&+\sum_{(z,z')\in E}q(z)\left[
\Phi\big(\widetilde R(z,z');R(z,z')\big)
-\widetilde R(z,z')\big(\lambda(z')-\lambda(z)\big)
\right].
\label{eq:expanded-lagrangian}
\end{align}
Using $\partial_r\Phi(r;s)=\log(r/s)$, for an allowed off-diagonal entry we obtain
\begin{equation}
\frac{\partial\mathcal A}{\partial\widetilde R(z,z')}
=q(z)\left[
\log\frac{\widetilde R(z,z')}{R(z,z')}
-\lambda(z')+\lambda(z)
\right].
\end{equation}
For fixed $\lambda$, the corresponding Lagrangian term is strictly convex and has a unique positive minimizer. Setting this derivative to zero gives
\begin{equation}
    \widetilde R(z,z')
    =R(z,z')e^{\lambda(z')-\lambda(z)}.
    \label{eq:optimal-rate-proof}
\end{equation}
At the Lagrange multiplier $\lambda^\star$ associated with $\widetilde R^\star$, this proves the claimed form of the optimal rates.
 
\paragraph{Obtaining the dual.}
For fixed $\lambda$, the Lagrangian separates over the allowed rates and we can hence consider each pair $(z,z')$ separately. Denote by $\Delta=\lambda(z')-\lambda(z)$ the potential difference for that pair. Its minimizing rate is $r=R(z,z')e^\Delta$, and
\begin{align*}
\Phi\big(r;R(z,z')\big)-r\Delta
&=r\log\frac{r}{R(z,z')}-r+R(z,z')-r\Delta\\
&=r\Delta-r+R(z,z')-r\Delta\\
&=R(z,z')\big(1-e^\Delta\big).
\end{align*}
Hence minimizing \eqref{eq:expanded-lagrangian} over all nonnegative allowed rates gives
\begin{align}
\inf_{\widetilde R\in\mathcal G_E}\mathcal A(\widetilde R,\lambda)
&=\lambda^\top\dot q
-\sum_{(z,z')\in E}q(z)R(z,z')
\left[e^{\lambda(z')-\lambda(z)}-1\right]\notag\\
&=\gD(\lambda;q,\dot q,R).
\label{eq:dual-from-lagrangian}
\end{align}
For any compatible $\widetilde R$, the multiplier term in \eqref{eq:rate-lagrangian} vanishes, and therefore every dual value is at most the minimum compatible cost. At $(\widetilde R^\star,\lambda^\star)$, stationarity and \eqref{eq:optimal-rate-proof} show that $\widetilde R^\star$ minimizes the Lagrangian over the rates. Consequently,
\begin{equation}
    \gD(\lambda^\star;q,\dot q,R)
    =\mathcal A(\widetilde R^\star,\lambda^\star)
    =\gM_\theta(q,\dot q).
\end{equation}
Thus the dual maximum is attained and equals the primal minimum.
 
\paragraph{Why only potential differences are determined.}
Define
\begin{equation}
    \widetilde R_\lambda(z,z')
    =R(z,z')e^{\lambda(z')-\lambda(z)}
\end{equation}
on allowed transitions, with its diagonal defined by the row-sum convention. Direct differentiation gives
\begin{align}
\frac{\partial\gD}{\partial\lambda(z)}
&=\dot q(z)-\sum_{y\ne z}q(y)\widetilde R_\lambda(y,z)
+q(z)\sum_{y\ne z}\widetilde R_\lambda(z,y)\notag\\
&=\dot q(z)-(\widetilde R_\lambda^\top q)(z).
\label{eq:dual-gradient}
\end{align}
To study the curvature of the dual, consider an arbitrary direction $a$ in potential space and the one-dimensional perturbation
\begin{equation}
    \lambda_\varepsilon=\lambda+\varepsilon a,
    \qquad
    g(\varepsilon)=\gD(\lambda_\varepsilon;q,\dot q,R).
\end{equation}
The second directional derivative of the dual is the Hessian quadratic form $g''(0)=a^\top\nabla_\lambda^2\gD\,a$. Direct differentiation gives
\begin{equation}
-a^\top\nabla_\lambda^2\gD\,a
=\sum_{(z,z')\in E}q(z)\widetilde R_\lambda(z,z')
\big[a(z')-a(z)\big]^2\ge0.
\label{eq:dual-hessian}
\end{equation}
Thus $g''(0)\leq0$ in every direction, proving that the dual is concave. All weights $q(z)\widetilde R_\lambda(z,z')$ in \eqref{eq:dual-hessian} are positive, so equality requires $a(z')=a(z)$ along every allowed edge and hence, by strong connectivity, requires $a$ to be constant throughout the graph.
 
This constant direction is an invariance, as adding a constant $c$ to every potential changes neither the tilted rates, which depend only on $\lambda(z')-\lambda(z)$, nor the linear term in the dual objective, because
\begin{equation}
    (\lambda+c\mathbf 1)^\top\dot q
    =\lambda^\top\dot q+c\sum_z\dot q(z)
    =\lambda^\top\dot q.
\end{equation}
Accordingly, we may choose any reference state $z_{\mathrm{ref}}$ and solve the gauge-fixed problem
\begin{equation}
    \max_{\lambda:\,\lambda(z_{\mathrm{ref}})=0}
    \gD(\lambda;q,\dot q,R).
\end{equation}
On this constrained space, the only constant perturbation is $a=0$, so every nonzero feasible direction has strictly negative second derivative. The dual is therefore strictly concave after gauge fixing, and its maximizer is unique.
\end{proof}
 
\subsection{Proof of Proposition~\ref{prop:matching-gradients}}
\label{app:gradients}
 
\begin{proof}
We follow a standard envelope-theorem argument \citep{milgrom2002envelope}: applying the chain rule to the optimal value gives
\begin{align}
\frac{\mathrm d}{\mathrm d\eta}\gM_\theta(q_t^\phi,\dot q_t^\phi)
&=\frac{\mathrm d}{\mathrm d\eta}
\gD(\lambda_t^\star(\eta);q_t^\phi,\dot q_t^\phi,R_t^\theta)\notag\\
&=\sum_z\frac{\partial\gD}{\partial\lambda(z)}
\frac{\partial\lambda_t^\star(z)}{\partial\eta}
+\left.\frac{\partial\gD}{\partial\eta}\right|_{\lambda=\lambda_t^\star},
\label{eq:envelope-chain}
\end{align}
where we let $\eta$ denote any scalar component of $\phi$ or $\theta$.
At the exact maximizer, \eqref{eq:dual-gradient} gives
\[
\frac{\partial\gD}{\partial\lambda(z)}
=\dot q_t^\phi(z)-[(\widetilde R_t^\star)^\top q_t^\phi](z)=0.
\]
Therefore, the term involving $\partial\lambda_t^\star/\partial\eta$ vanishes, leaving only the partial derivative of the dual with respect to $\eta$ at the optimal $\lambda^\star_t$ -- which is exactly the derivative obtained by applying \texttt{stopgrad} to $\lambda_t^\star$, proving the proposition.
\end{proof}
Note that, for a solver stopped at finite tolerance, the dual gradient in \eqref{eq:dual-gradient} is not exactly zero, so the detached-potential gradient approximates the exact gradient to the accuracy of the inner solve.
 
\subsection{Proof of Theorem~\ref{thm:exact}}
\label{app:exact}
 
\begin{proof}
Write $\gY_{>t}=\{(t_k,y_k):t_k>t\}$ and
$\gY_{\leq t}=\gY\setminus\gY_{>t}$, so that
$\beta_t(z)=p_\theta(\gY_{>t}\mid Z_t=z)$ and $\beta_t\equiv1$ after the
last observation. We start by stating known results on the backward likelihood \citep{huang2016reconstructing, eichentropic} and the smoothing posterior, which is Doob's $h$-transform of the prior with the backward likelihood as space--time harmonic function \citep{chetrite2015nonequilibrium,corstanje2025guided}, and then proceed to the part specific to CTMC Matching: feasibility and KL optimality, and how this results in a tight ELBO.
 
\paragraph{Backward likelihood.}
Fix $t$ and $h>0$ such that no observation lies in $(t,t+h]$. By the Markov
property,
\[
\beta_t(z)=\sum_{z'}
\sP_\theta(Z_{t+h}=z'\mid Z_t=z)\beta_{t+h}(z').
\]
Using the short-time expansion \eqref{eq:short-time-kernel} and letting
$h\downarrow0$ gives
\begin{equation}
\dot\beta_t(z)=-\sum_{z'}R_t^\theta(z,z')\beta_t(z'),
\qquad t\notin\{t_1,\ldots,t_K\},
\label{eq:backward-message}
\end{equation}
where the sum includes the diagonal entry. At an observation time,
\begin{equation}
\lim_{s\uparrow t_k}\beta_s(z)
=p_\theta(y_k\mid z)\beta_{t_k}(z).
\label{eq:backward-jump}
\end{equation}
See \citet{huang2016reconstructing} for a complete proof. By the assumptions in Appendix~\ref{sec:assumption}, $\beta_t(z)$ is positive, piecewise
absolutely continuous, and has positive one-sided limits, hence the ratios in
\eqref{eq:posterior-rates} are well defined and bounded.
 
\paragraph{The smoothing posterior is a tilted CTMC.}
Denote the right-hand side of \eqref{eq:posterior-rates} by
$R_t^{\mathrm{post}}(z,z')$, with diagonal entries fixed by the row-sum
convention, and let $\sP^{\mathrm{post}}$ be the CTMC with these rates and
initial distribution
\begin{equation}
p_0^\star(z)
=\frac{p_0^\theta(z)\beta_0(z)}{p_\theta(\gY)}.
\label{eq:posterior-initial}
\end{equation}
Equation~\ref{eq:backward-message} and the diagonal convention give
\begin{equation}
R_t^{\mathrm{post}}(z,z)-R_t^\theta(z,z)
=\frac{\mathrm d}{\mathrm dt}\log\beta_t(z)
\label{eq:posterior-diagonal}
\end{equation}
between observation times. Consider a path $\omega$ with jump times
$s_1<\cdots<s_N$ and states $(z_0,\ldots,z_N)$, as in
Appendix~\ref{app:ctmc-elbo}. Integrating \eqref{eq:posterior-diagonal} along
the path and accounting for the state jumps and the discontinuities in
\eqref{eq:backward-jump} yields
\begin{align}
\int_0^T\!\left[
R_t^{\mathrm{post}}(Z_t,Z_t)-R_t^\theta(Z_t,Z_t)
\right]\mathrm dt
={}&-\log\beta_0(z_0)
-\sum_{j=1}^N\log\frac{\beta_{s_j}(z_j)}{\beta_{s_j}(z_{j-1})}
\notag\\
&+\sum_{k=1}^K\log p_\theta(y_k\mid Z_{t_k}),
\label{eq:posterior-telescope}
\end{align}
where $\beta_T\equiv1$. Substituting \eqref{eq:posterior-initial} and
\eqref{eq:posterior-telescope} into the path-density ratio
\eqref{eq:path-ratio} cancels the backward-likelihood terms and gives
\begin{equation}
\frac{\mathrm d\sP^{\mathrm{post}}}{\mathrm d\sP_\theta}(\omega)
=\frac{\prod_{k=1}^Kp_\theta(y_k\mid Z_{t_k})}{p_\theta(\gY)}
=\frac{\mathrm d\sP_\theta(\cdot\mid\gY)}
{\mathrm d\sP_\theta}(\omega),
\label{eq:posterior-radon-nikodym}
\end{equation}
where the last equality follows from Bayes' rule and
\eqref{eq:path-likelihood}. Therefore
$\sP^{\mathrm{post}}=\sP_\theta(\cdot\mid\gY)$, and its marginals are
$p_t^\star$.
 
\paragraph{Feasibility and KL optimality.}
For almost every $t>0$, strong connectivity and positive emissions imply
$p_t^\star(z)>0$ for every state. Since $\sP^{\mathrm{post}}$ has marginals
$p_t^\star$, its master equation gives
\begin{equation}
\big(R_t^{\mathrm{post}}\big)^\top p_t^\star=\dot p_t^\star.
\label{eq:posterior-master}
\end{equation}
Thus $R_t^{\mathrm{post}}$ is feasible for \eqref{eq:matching}. It is also the
exponential tilt \eqref{eq:tilt} with $\lambda_t=\log\beta_t$. Indeed,
combining \eqref{eq:dual-gradient} and \eqref{eq:posterior-master} gives
\[
\nabla_\lambda\gD
\big(\log\beta_t;p_t^\star,\dot p_t^\star,R_t^\theta\big)=0.
\]
Concavity of the dual therefore makes $\log\beta_t$ a maximizer, and strict
concavity after gauge fixing makes it unique up to a constant. Proposition
\ref{prop:matching} then gives
$\widetilde R_t^\star=R_t^{\mathrm{post}}$ and
\begin{equation}
\gM_\theta(p_t^\star,\dot p_t^\star)
=\sum_{(z,z')\in E}p_t^\star(z)
\Phi\big(R_t^{\mathrm{post}}(z,z');R_t^\theta(z,z')\big).
\label{eq:matching-at-posterior}
\end{equation}
 
\paragraph{Path-space KL and tightness.}
Applying \eqref{eq:path-kl-from-components} to the posterior CTMC and using
\eqref{eq:matching-at-posterior} yields
\begin{equation}
D_\mathrm{KL}\!\left(
\sP_\theta(\cdot\mid\gY)\Vert\sP_\theta
\right)
=D_\mathrm{KL}(p_0^\star\Vert p_0^\theta)
+\int_0^T\gM_\theta(p_t^\star,\dot p_t^\star)\,\mathrm dt.
\label{eq:posterior-kl}
\end{equation}
Finally, if $q_t^\phi=p_t^\star$ for all $t$, CTMC Matching uses the same
initial distribution and rates as the smoothing posterior. Hence
$\sQ_\phi=\sP_\theta(\cdot\mid\gY)$, and \eqref{eq:nelbo-kl} gives
$\gL(\phi,\theta)=-\log p_\theta(\gY)$.
\end{proof}
 
\newcommand{\res}{\varepsilon}
 
\subsection{Proof of Theorem~\ref{thm:geometry} and Other Results}
\label{app:geometry}
 
\paragraph{Constants.}
Let $R^{\mathrm{post}}_t$ denote the generator of the smoothing posterior,
given by the right-hand side of \eqref{eq:posterior-rates}. We start by
defining the constants of Theorem~\ref{thm:geometry}. For every $t$ that is
not an observation time, let
\begin{equation}
  \kappa_t = \max_{z\in\gZ} \big|R^{\mathrm{post}}_t(z,z)\big| ,
  \qquad
  a_t = \min_{(z,z')\in E} p_t^\star(z)\, R^{\mathrm{post}}_t(z,z') ,
  \qquad
  c_t = \frac{|\gZ|-1}{8\,a_t} .
  \label{eq:kappa-a}
\end{equation}
Here, $\kappa_t$ is the largest exit rate of the smoothing posterior, and
$a_t$ is the smallest amount of probability mass per unit time that the
smoothing posterior moves across an allowed transition.
 
\paragraph{A bound for arbitrary marginals.}
The upper bound of Theorem~\ref{thm:geometry} follows from the next
proposition, which holds for all variational marginals.
 
\begin{proposition}
\label{prop:general-bound}
Under the assumptions of Appendix~\ref{sec:assumption}, for every $\phi$,
\begin{equation}
  D_{\mathrm{KL}}\big(\sQ_\phi \,\|\, \sP_\theta(\cdot\mid\gY)\big)
  \le D_{\mathrm{KL}}\big(q_0^\phi \,\|\, p_0^\star\big)
  + \int_0^T c_t\,\Big\|\frac{p_t^\star}{q_t^\phi}\Big\|_\infty
    \Big(\big\|\dot q_t^\phi - \dot p_t^\star\big\|_1
    + 2\kappa_t\big\|q_t^\phi - p_t^\star\big\|_1\Big)^2 \mathrm{d}t ,
  \label{eq:geometry-bound}
\end{equation}
where $\|p_t^\star/q_t^\phi\|_\infty = \max_z p_t^\star(z)/q_t^\phi(z)$.
\end{proposition}
 
The constant $c_t$ is large when some transition of the smoothing posterior
carries little probability mass: as we will see, correcting an error in the
marginals may require moving probability mass through that transition, which
is expensive in terms of KL divergence. The factor
$\|p_t^\star/q_t^\phi\|_\infty$ is large when the variational marginals
assign to some state a much smaller probability than the smoothing posterior
does: moving probability mass out of a state that has very little of it
requires large rates, which are also expensive.
 
Throughout the proofs we fix $\theta$ and $\gY$, and abbreviate
$q_t = q_t^\phi$ and $\dot q_t = \dot q_t^\phi$. Statements involving
$\dot q_t$ are understood at times where the derivative exists.
 
\begin{proof}[Proof of Proposition~\ref{prop:general-bound}]
The proof has five steps. First, we show that $\sQ_\phi$ is at least as close
to the smoothing posterior as any other CTMC with the same marginals, so it
is enough to bound the KL divergence of one such CTMC of our choice. Second,
we build this CTMC by taking the posterior rates and adding a correction that
makes its marginals equal to $q_t$. Third, we show that the cost of the
correction is at most quadratic in its size. Fourth, we construct the
correction and bound its size by the mismatch between $\dot q_t$ and the
velocity that the posterior rates would produce. Fifth, we bound this
mismatch by the error of the marginals and of their time derivatives.
 
\paragraph{Step 1: any CTMC with the same marginals gives an upper bound.}
Let $\widetilde\sQ$ be a CTMC with initial distribution $q_0$ and rates
$\widetilde R_t$ on $E$, whose marginals are $q_t$ for all $t$, that is,
$\widetilde R_t^\top q_t = \dot q_t$. By \eqref{eq:nelbo-kl}, its KL
divergence to the smoothing posterior equals its objective \eqref{eq:nelbo}
plus the constant $\log p_\theta(\gY)$. In \eqref{eq:nelbo}, the initial term
and the observation term depend only on the marginals, which are the same for
$\widetilde\sQ$ and $\sQ_\phi$. The remaining term is the time integral of
$\sum_{(z,z')\in E} q_t(z)\,\Phi\big(\widetilde R_t(z,z');R^\theta_t(z,z')\big)$,
and by \eqref{eq:matching} the rates of $\sQ_\phi$ minimize this quantity at
every $t$. Therefore,
\begin{equation}
\begin{aligned}
  D_{\mathrm{KL}}\big(\sQ_\phi \,\|\, \sP_\theta(\cdot\mid\gY)\big)
  &\le D_{\mathrm{KL}}\big(\widetilde\sQ \,\|\, \sP_\theta(\cdot\mid\gY)\big) \\
  &= D_{\mathrm{KL}}(q_0 \,\|\, p_0^\star)
  + \int_0^T \sum_{(z,z')\in E} q_t(z)\,
    \Phi\big(\widetilde R_t(z,z');\, R^{\mathrm{post}}_t(z,z')\big)
    \,\mathrm{d}t ,
\end{aligned}
\label{eq:any-feasible}
\end{equation}
where the equality is \eqref{eq:path-kl-from-components}, since by the proof
of Theorem~\ref{thm:exact} the smoothing posterior is a CTMC with generator
$R^{\mathrm{post}}_t$ and initial distribution $p_0^\star$. In the remaining
steps we choose $\widetilde R_t$ and bound the integrand at a fixed time $t$.
 
\paragraph{Step 2: posterior rates plus a correction.}
A first guess for $\widetilde R_t$ is the posterior generator
$R^{\mathrm{post}}_t$ itself, since its cost in \eqref{eq:any-feasible} is
zero. However, applied to $q_t$ it moves the marginals with velocity
$(R^{\mathrm{post}}_t)^\top q_t$, which in general is not $\dot q_t$. We
denote the mismatch between the two by
\begin{equation}
  \res_t(z) = \dot q_t(z) - \sum_{z'\in\gZ} q_t(z')\,R^{\mathrm{post}}_t(z',z) ,
  \qquad z\in\gZ .
  \label{eq:residual}
\end{equation}
In words, $\res_t(z)$ is the probability mass per unit time that state $z$
still has to gain (if positive) or lose (if negative) for the marginals to
follow $q_t$. Notice that $\sum_{z}\res_t(z)=0$, because $\dot q_t$ sums to
zero and so does every row of $R^{\mathrm{post}}_t$.
 
To remove the mismatch, we move additional probability mass between states.
Let $g_t(z,z')\ge 0$ be the additional mass per unit time moved along the
transition $(z,z')\in E$, and define the corrected rates
\begin{equation}
  \widetilde R_t(z,z') = R^{\mathrm{post}}_t(z,z') + \frac{g_t(z,z')}{q_t(z)} ,
  \qquad (z,z')\in E ,
  \label{eq:corrected-rates}
\end{equation}
with $\widetilde R_t(z,z) = -\sum_{z'\neq z}\widetilde R_t(z,z')$. These
rates are positive on $E$, because we only add to the posterior rates. For
every state $z$,
\begin{equation}
  \big(\widetilde R_t^\top q_t\big)(z)
  = \sum_{z'\in\gZ} q_t(z')\,R^{\mathrm{post}}_t(z',z)
  + \sum_{z':(z',z)\in E} g_t(z',z)
  - \sum_{z':(z,z')\in E} g_t(z,z') .
\end{equation}
Comparing with \eqref{eq:residual}, the corrected rates have marginals $q_t$
if and only if, at every state, the additional mass that enters minus the
additional mass that leaves equals the mismatch:
\begin{equation}
  \sum_{z':(z',z)\in E} g_t(z',z) - \sum_{z':(z,z')\in E} g_t(z,z')
  = \res_t(z)
  \qquad\text{for every } z\in\gZ .
  \label{eq:balance}
\end{equation}
We construct such a $g_t$ in Step 4. For now, we assume it is given.
 
\paragraph{Step 3: the cost of the correction is quadratic.}
For fixed $a>0$, the function $x\mapsto \Phi(a+x;a)$ vanishes at $x=0$
together with its derivative $\log\big((a+x)/a\big)$, and its second
derivative is $1/(a+x)\le 1/a$ for $x\ge 0$. Hence
$\Phi(a+x;a)\le x^2/(2a)$ for all $x\ge 0$. Applying this to
\eqref{eq:corrected-rates} with $a = R^{\mathrm{post}}_t(z,z')$ and
$x = g_t(z,z')/q_t(z)$,
\begin{equation}
  q_t(z)\,\Phi\big(\widetilde R_t(z,z');\, R^{\mathrm{post}}_t(z,z')\big)
  \le \frac{g_t(z,z')^2}{2\,q_t(z)\,R^{\mathrm{post}}_t(z,z')} .
\end{equation}
The denominator is bounded below using the definition of $a_t$ in
\eqref{eq:kappa-a}:
\begin{equation}
  q_t(z)\,R^{\mathrm{post}}_t(z,z')
  = \frac{q_t(z)}{p_t^\star(z)}\; p_t^\star(z)\,R^{\mathrm{post}}_t(z,z')
  \ge \frac{a_t}{\|p_t^\star/q_t\|_\infty} .
\end{equation}
Summing over the transitions, the integrand in \eqref{eq:any-feasible}
satisfies
\begin{equation}
  \sum_{(z,z')\in E} q_t(z)\,
  \Phi\big(\widetilde R_t(z,z');\, R^{\mathrm{post}}_t(z,z')\big)
  \le \frac{1}{2a_t}\,\Big\|\frac{p_t^\star}{q_t}\Big\|_\infty
      \sum_{(z,z')\in E} g_t(z,z')^2 .
  \label{eq:correction-cost}
\end{equation}
 
\paragraph{Step 4: constructing the correction.}
It remains to find $g_t\ge 0$ that satisfies \eqref{eq:balance}, and to
bound the sum of its squares. If $\res_t=0$ we take $g_t=0$. Otherwise, the
states with $\res_t(x)<0$ have mass to give, and the states with
$\res_t(x')>0$ have mass to receive. Since $\sum_z\res_t(z)=0$, the total
mass to give equals the total mass to receive, and both are equal to
$m_t = \|\res_t\|_1/2$. For every pair of states $x,x'$ with $\res_t(x)<0$
and $\res_t(x')>0$, we fix a directed path in $E$ from $x$ to $x'$ that
visits no state twice, which exists by strong connectivity, and we send along
it the amount
\begin{equation}
  w_t(x,x') = \frac{|\res_t(x)|\;\res_t(x')}{m_t} .
\end{equation}
We define $g_t(z,z')$ as the total amount sent through the transition
$(z,z')$, that is, the sum of $w_t(x,x')$ over the pairs whose path contains
$(z,z')$.
 
We now check \eqref{eq:balance}. A path adds the same amount to the mass that
enters and to the mass that leaves each of its intermediate states, so only
its endpoints matter. A state $x$ with $\res_t(x)<0$ sends
$\sum_{x'} w_t(x,x') = |\res_t(x)|$ in total, and a state $x'$ with
$\res_t(x')>0$ receives $\sum_{x} w_t(x,x') = \res_t(x')$. Hence
\eqref{eq:balance} holds.
 
Finally, we bound the size of $g_t$. The total amount sent is
$\sum_{x,x'} w_t(x,x') = m_t$. Each path contains a given transition at most
once, so $g_t(z,z')\le m_t$ for every $(z,z')\in E$. Each path contains at
most $|\gZ|-1$ transitions, so
$\sum_{(z,z')\in E} g_t(z,z') \le (|\gZ|-1)\,m_t$. Therefore
\begin{equation}
  \sum_{(z,z')\in E} g_t(z,z')^2
  \le \Big(\max_{(z,z')\in E} g_t(z,z')\Big) \sum_{(z,z')\in E} g_t(z,z')
  \le (|\gZ|-1)\,m_t^2
  = \frac{|\gZ|-1}{4}\,\|\res_t\|_1^2 .
\end{equation}
Inserting this into \eqref{eq:correction-cost} and recalling that
$c_t = (|\gZ|-1)/(8a_t)$,
\begin{equation}
  \sum_{(z,z')\in E} q_t(z)\,
  \Phi\big(\widetilde R_t(z,z');\, R^{\mathrm{post}}_t(z,z')\big)
  \le c_t\,\Big\|\frac{p_t^\star}{q_t}\Big\|_\infty \|\res_t\|_1^2 .
  \label{eq:mismatch-bound}
\end{equation}
 
\paragraph{Step 5: from the mismatch to the error of the marginals.}
The exact marginals satisfy the master equation of the smoothing posterior,
$\dot p_t^\star(z) = \sum_{z'} p_t^\star(z')\,R^{\mathrm{post}}_t(z',z)$,
see \eqref{eq:posterior-master}. Subtracting it from \eqref{eq:residual},
\begin{equation}
  \res_t(z) = \big(\dot q_t(z) - \dot p_t^\star(z)\big)
  - \sum_{z'\in\gZ} \big(q_t(z') - p_t^\star(z')\big)\,
    R^{\mathrm{post}}_t(z',z) .
\end{equation}
In particular, the mismatch vanishes when $q_t = p_t^\star$. Taking absolute
values and summing over $z$,
\begin{equation}
  \|\res_t\|_1
  \le \|\dot q_t - \dot p_t^\star\|_1
  + \sum_{z'\in\gZ} \big|q_t(z') - p_t^\star(z')\big|
    \sum_{z\in\gZ} \big|R^{\mathrm{post}}_t(z',z)\big|
  \le \|\dot q_t - \dot p_t^\star\|_1 + 2\kappa_t\,\|q_t - p_t^\star\|_1 ,
\end{equation}
where we used that the off-diagonal entries of each row of
$R^{\mathrm{post}}_t$ sum to the absolute value of its diagonal entry, which
is at most $\kappa_t$. Inserting this into \eqref{eq:mismatch-bound}, and the
result into \eqref{eq:any-feasible}, gives \eqref{eq:geometry-bound}.
\end{proof}
 
Over the whole time interval, we define
\begin{equation}
  \kappa = \sup_{t} \kappa_t ,
  \qquad
  a = \inf_{t} a_t ,
  \qquad
  p_{\min} = \inf_{t}\, \min_{z\in\gZ}\, p_t^\star(z) .
  \label{eq:uniform-constants}
\end{equation}
We assume that $\kappa<\infty$ and $a>0$. This naturally follows when the initial
distribution $p_0^\theta$ and the likelihoods $p_\theta(y_k\mid z)$ are
positive, and the prior rates on $E$ are bounded above and below by positive
constants on $[0,T]$. Notice that $p_{\min}$ is then positive as well: every
state $z$ has at least one allowed transition $(z,z')$, hence
$a_t \le p_t^\star(z)\,R^{\mathrm{post}}_t(z,z') \le p_t^\star(z)\,\kappa_t$,
and $p_{\min}\ge a/\kappa$. The constant $K$ of Theorem~\ref{thm:geometry},
and the threshold $\delta_0$ below which its upper bound holds, are
\begin{equation}
  K = \frac{T+1/T}{2\,p_{\min}} + \frac{(|\gZ|-1)\,(1+4\kappa^2)}{4\,a} ,
  \qquad
  \delta_0 = \frac{p_{\min}}{\sqrt{T+1/T}} .
  \label{eq:K-delta0}
\end{equation}
 
The threshold $\delta_0$ is proportional to the smallest probability that the
smoothing posterior assigns to a state. As we show below, an error
$\delta_\phi\le\delta_0$ cannot change the probability of any state by more
than $p_{\min}/2$ at any time, so the variational marginals keep at least
half of the posterior probability of every state.
 
\begin{proof}[Proof of Theorem~\ref{thm:geometry}]
We first prove the claim on the optimum. We then prove two bounds for a fixed
$\phi$: a lower bound that holds for every $\phi$, and an upper bound that
holds when $\delta_\phi\le\delta_0$. Finally, we deduce the two convergence
claims.
 
\paragraph{Optimum.}
With the rates of Proposition~\ref{prop:matching}, the objective in
\eqref{eq:nelbo} is a function of the marginal curve alone:
\begin{equation}
  \gL(\phi,\theta)
  = D_{\mathrm{KL}}(q_0 \,\|\, p_0^\theta)
  - \sum_{k=1}^K \E_{q_{t_k}}\big[\log p_\theta(y_k\mid Z_{t_k})\big]
  + \int_0^T \gM_\theta(q_t,\dot q_t)\,\mathrm{d}t .
  \label{eq:nelbo-curve}
\end{equation}
For a fixed potential $\lambda$, the dual in \eqref{eq:dual} is linear in the
pair $(q_t,\dot q_t)$. By Proposition~\ref{prop:matching}, $\gM_\theta$ is its
maximum over $\lambda$, and a maximum of linear functions is convex. The
initial term is convex in $q_0$ and the observation term is linear in the
curve, hence $\gL(\phi,\theta)$ is a convex function of the marginal curve.
 
By \eqref{eq:nelbo-kl} and the non-negativity of the KL divergence,
$\gL(\phi,\theta)\ge -\log p_\theta(\gY)$, with equality if and only if
$\sQ_\phi = \sP_\theta(\cdot\mid\gY)$. If the two path laws coincide, so do
their time marginals, hence $q_t = p_t^\star$ for all $t$. Conversely, if
$q_t = p_t^\star$ for all $t$, Theorem~\ref{thm:exact} gives
$\sQ_\phi = \sP_\theta(\cdot\mid\gY)$.
 
\paragraph{Lower bound.}
The lower bound follows from standard arguments, and does not depend on how
the rates are constructed. By Pinsker's inequality,
$2\,\|\sQ_\phi - \sP_\theta(\cdot\mid\gY)\|_{\mathrm{TV}}^2
\le D_{\mathrm{KL}}(\sQ_\phi\,\|\,\sP_\theta(\cdot\mid\gY))$.
For any $t$, the marginals $q_t$ and $p_t^\star$ are the images of the two
path laws under the map that evaluates a trajectory at time $t$, and total
variation cannot increase under a measurable map. Since the total variation
between two distributions on $\gZ$ is half their $\ell^1$ distance,
\begin{equation}
  \tfrac12\,\|q_t - p_t^\star\|_1^2
  \le D_{\mathrm{KL}}\big(\sQ_\phi \,\|\, \sP_\theta(\cdot\mid\gY)\big)
  \qquad\text{for every } t\in[0,T] ,
\end{equation}
and taking the supremum over $t$ gives the lower bound.
 
\paragraph{Upper bound.}
Let $\delta=\delta_\phi\le\delta_0$, and let $v_t = q_t - p_t^\star$, which
is continuous in $t$. We start from Proposition~\ref{prop:general-bound}, and
show that for such a $\delta$ each term of \eqref{eq:geometry-bound} is at
most a constant times $\delta^2$.
 
First, a small $\delta$ implies a small error at every time. For any two
times $s$ and $t$, we have
$\|v_t\|_1 \le \|v_s\|_1 + \int_0^T \|\dot v_u\|_1\,\mathrm{d}u$. Averaging
over $s\in[0,T]$, and applying the Cauchy--Schwarz inequality to both
integrals,
\begin{equation}
\begin{aligned}
  \|v_t\|_1
  &\le \frac1T\int_0^T \|v_s\|_1\,\mathrm{d}s
    + \int_0^T \|\dot v_u\|_1\,\mathrm{d}u \\
  &\le \frac{1}{\sqrt T}\Big(\int_0^T \|v_s\|_1^2\,\mathrm{d}s\Big)^{1/2}
    + \sqrt T\,\Big(\int_0^T \|\dot v_u\|_1^2\,\mathrm{d}u\Big)^{1/2}
  \;\le\; \sqrt{T+1/T}\;\delta ,
\end{aligned}
\label{eq:sup-from-delta}
\end{equation}
where the last step is again the Cauchy--Schwarz inequality, together with
the definition of $\delta$ in \eqref{eq:delta}.
 
Second, the variational marginals keep at least half of the posterior
probability of every state. The entries of $v_t$ sum to zero, so its positive
entries and its negative entries each have total absolute value
$\|v_t\|_1/2$, and $|v_t(z)|\le\|v_t\|_1/2$ for every $z$. By
\eqref{eq:sup-from-delta} and the definition of $\delta_0$ in
\eqref{eq:K-delta0},
$|v_t(z)| \le \tfrac12\sqrt{T+1/T}\;\delta_0 = p_{\min}/2$. Hence
$q_t(z) \ge p_t^\star(z) - p_{\min}/2 \ge p_t^\star(z)/2$ for every $z$ and
$t$, that is, $\|p_t^\star/q_t\|_\infty\le 2$.
 
Third, we bound the integral in \eqref{eq:geometry-bound}. By
\eqref{eq:uniform-constants}, $c_t \le (|\gZ|-1)/(8a)$ and
$\kappa_t\le\kappa$. By the Cauchy--Schwarz inequality,
$(x + 2\kappa y)^2 \le (1+4\kappa^2)(x^2+y^2)$ for all $x,y\ge 0$. Together
with the previous step, the integrand is at most
$\frac{(|\gZ|-1)(1+4\kappa^2)}{4a}
\big(\|\dot v_t\|_1^2 + \|v_t\|_1^2\big)$, and by \eqref{eq:delta} the
integral is at most $\frac{(|\gZ|-1)(1+4\kappa^2)}{4a}\,\delta^2$.
 
Finally, we bound the initial term. Since $\log u \le u-1$,
\begin{equation}
  D_{\mathrm{KL}}(q_0\,\|\,p_0^\star)
  \le \sum_{z\in\gZ} q_0(z)\Big(\frac{q_0(z)}{p_0^\star(z)} - 1\Big)
  = \sum_{z\in\gZ} \frac{v_0(z)^2}{p_0^\star(z)}
  \le \frac{1}{p_{\min}} \sum_{z\in\gZ} v_0(z)^2 .
\end{equation}
A sum of squares of non-negative numbers is at most the square of their sum.
Applying this separately to the positive and to the negative entries of
$v_0$, we get $\sum_z v_0(z)^2 \le 2\,(\|v_0\|_1/2)^2 = \|v_0\|_1^2/2$. By
\eqref{eq:sup-from-delta},
$D_{\mathrm{KL}}(q_0\,\|\,p_0^\star) \le (T+1/T)\,\delta^2/(2\,p_{\min})$.
Adding the bounds on the two terms of \eqref{eq:geometry-bound} gives
$D_{\mathrm{KL}}(\sQ_\phi\,\|\,\sP_\theta(\cdot\mid\gY)) \le K\,\delta^2$,
with $K$ as in \eqref{eq:K-delta0}.
 
\paragraph{Convergence.}
If $\delta_{\phi_n}\to 0$, then $\delta_{\phi_n}\le\delta_0$ for all $n$
large enough, and the upper bound gives \eqref{eq:quadratic}. Conversely, by
the lower bound,
$\sup_{t}\|q_t^{\phi_n}-p_t^\star\|_1^2
\le 2\,D_{\mathrm{KL}}(\sQ_{\phi_n}\,\|\,\sP_\theta(\cdot\mid\gY))$, which
goes to zero whenever the KL divergence does.
\end{proof}
 
\begin{remark}[Optimization error]
\label{rem:opt-error}
In practice, the optimization may stop before reaching its optimum, in which
case we have an optimization error of the variational parameters $\hat\phi$,
denoted
$\varepsilon_{\mathrm{opt}}(\hat\phi)
= \gL(\hat\phi,\theta) - \inf_{\phi}\gL(\phi,\theta)$. Since the objective
and the KL divergence to the smoothing posterior differ by a constant, the
log marginal likelihood in \eqref{eq:nelbo-kl}, we have
\begin{equation}
  D_{\mathrm{KL}}\big(\sQ_{\hat\phi}\,\|\,\sP_\theta(\cdot\mid\gY)\big)
  = \varepsilon_{\mathrm{opt}}(\hat\phi)
  + \inf_{\phi}
    D_{\mathrm{KL}}\big(\sQ_{\phi}\,\|\,\sP_\theta(\cdot\mid\gY)\big) .
  \label{eq:opt-plus-family}
\end{equation}
The KL divergence of the learned posterior is therefore the sum of two
errors: the first is due to the optimization, and the second to the
variational family. By Theorem~\ref{thm:geometry}, the second one vanishes
whenever the family can approximate the exact marginals and their time
derivatives arbitrarily well, that is, whenever it contains a sequence
$(\phi_n)$ with $\delta_{\phi_n}\to 0$.
\end{remark}
 
\subsection{Proof of Proposition~\ref{prop:local-global}}
\label{app:local}
 
\begin{proof}
Suppress time to simplify the notation, and assemble $\widetilde R$ from the posterior local rates $\widetilde r_i$ as in \eqref{eq:global-local-generator}.
 
For a fixed joint configuration $z$, an incoming transition that changes site $i$ must start at $z^{i\to v}$ for some $v\ne z_i$. The probability at that origin is then
\[
q(z^{i\to v})=\pi_i(v)\prod_{j\ne i}\pi_j(z_j)
=\pi_i(v)q^{-i}(z^{-i}).
\]
The outgoing probability has the same factorization,
$q(z)=\pi_i(z_i)q^{-i}(z^{-i})$.
The site-$i$ contribution to the global derivative is therefore
\begin{align}
&\sum_{v\ne z_i}q(z^{i\to v})\widetilde r_i(v,z_i\mid z_{N(i)})
-q(z)\sum_{v'\ne z_i}\widetilde r_i(z_i,v'\mid z_{N(i)})\notag\\
&\quad=q^{-i}(z^{-i})\left[
\sum_{v\ne z_i}\pi_i(v)\widetilde r_i(v,z_i\mid z_{N(i)})
-\pi_i(z_i)\sum_{v'\ne z_i}\widetilde r_i(z_i,v'\mid z_{N(i)})
\right]\notag\\
&\quad=q^{-i}(z^{-i})
[\widetilde R_i(z_{N(i)})^\top\pi_i](z_i)
=q^{-i}(z^{-i})\dot\pi_i(z_i).
\label{eq:weighted-local-master}
\end{align}
Each local equation contributes exactly its term in the derivative of the product, and summing over all sites gives
\[
(\widetilde R^\top q)(z)
=\sum_i q^{-i}(z^{-i})\dot\pi_i(z_i)
=\frac{\mathrm d}{\mathrm dt}\prod_i\pi_i(z_i)
=\dot q(z).
\]
 
\paragraph{Proof of the cost decomposition.}
Every global transition changes exactly one site. The instantaneous path cost is thus
\[
C_{\theta,\phi}(t)
=\sum_i\sum_zq_t(z)\sum_{v'\ne z_i}
\Phi\big(\widetilde r_{i,t}(z_i,v'\mid z_{N(i)});
 r_{i,t}^\theta(z_i,v'\mid z_{N(i)})\big).
\]
For a fixed site $i$, we use the fact that the rate term depends only on $z_i$ and $z_{N(i)}$. Summing over all other coordinates removes their probabilities, since
\[
\prod_{j\notin\{i\}\cup N(i)}\left[\sum_{z_j\in\gV}\pi_{j,t}(z_j)\right]=1.
\]
The site contribution therefore reduces to
\[
\sum_{c\in\gV^{N(i)}}
q_{N(i),t}^\phi(c)
\sum_v\pi_{i,t}(v)\sum_{v'\ne v}
\Phi\big(\widetilde r_{i,t}(v,v'\mid c);r_{i,t}^\theta(v,v'\mid c)\big).
\]
For the optimal local rates, the inner two sums equal
$\gM_{i,\theta}(\pi_{i,t},\dot\pi_{i,t};c)$. Thus the site contribution is
\[
\E_{c\sim q_{N(i),t}^\phi}
\left[\gM_{i,\theta}(\pi_{i,t},\dot\pi_{i,t};c)\right].
\]
Summing over sites and integrating over time proves \eqref{eq:local-cost}.
\end{proof}
 
\subsection{Proofs of Propositions~\ref{prop:local-gap} and~\ref{prop:blocks}}
\label{app:local-gap}
 
\paragraph{Notation.}
Throughout this section we fix $\theta$ and $\gY$, and write
$q_t = q_t^\phi$ and $\pi_{i,t} = \pi^\phi_{i,t}$. We denote by
$\widetilde r^\star_{i,t}(v,v'\mid c)$ the rates that minimize
\eqref{eq:local-matching}, and by $\widetilde R^{\mathrm{loc}}_t$ the
generator obtained by replacing $r^\theta_{i,t}$ with
$\widetilde r^\star_{i,t}$ in \eqref{eq:global-local-generator}. We denote by
$\widetilde R^\star_t$ the solution of the global problem
\eqref{eq:matching} with the same marginals. Finally,
$\sQ^{\mathrm{loc}}_\phi$ and $\sQ_\phi$ are the CTMCs with initial
distribution $q_0$ and generators $\widetilde R^{\mathrm{loc}}_t$ and
$\widetilde R^\star_t$, respectively.
 
We start with an identity that holds for any rates with marginals $q_t$. It
says that the cost of such rates relative to the prior is the optimal cost,
plus their cost relative to the optimal rates.
 
\begin{lemma}
\label{lem:pythagoras}
Fix a time $t$. For every generator $\widetilde R\in\mathcal{G}_E$ with
$\widetilde R^\top q_t = \dot q_t$,
\begin{equation}
\begin{aligned}
  \sum_{(z,z')\in E} q_t(z)\,
    \Phi\big(\widetilde R(z,z');\,R^\theta_t(z,z')\big)
  = \; &\gM_\theta(q_t,\dot q_t) \\
  &+ \sum_{(z,z')\in E} q_t(z)\,
    \Phi\big(\widetilde R(z,z');\,\widetilde R^\star_t(z,z')\big) .
\end{aligned}
\label{eq:pythagoras}
\end{equation}
\end{lemma}
 
\begin{proof}
We suppress $t$ from the notation. By Proposition~\ref{prop:matching}, the
optimal rates are $\widetilde R^\star(z,z')
= R^\theta(z,z')\,e^{\lambda^\star(z')-\lambda^\star(z)}$, where
$\lambda^\star$ maximizes the dual \eqref{eq:dual}. Since
$\Phi(f;a) = f\log(f/a) - f + a$, for every allowed transition we have
\begin{equation}
  \Phi\big(\widetilde R;\,R^\theta\big)
  - \Phi\big(\widetilde R;\,\widetilde R^\star\big)
  = \widetilde R(z,z')\,\big(\lambda^\star(z')-\lambda^\star(z)\big)
  - R^\theta(z,z')\,\big(e^{\lambda^\star(z')-\lambda^\star(z)} - 1\big) .
\end{equation}
We multiply by $q(z)$ and sum over the allowed transitions. In the first
term, each state $z$ collects $\lambda^\star(z)$ times the probability mass
that enters $z$ minus the mass that leaves it, which is
$(\widetilde R^\top q)(z) = \dot q(z)$. Therefore
\begin{equation}
\begin{aligned}
  &\sum_{(z,z')\in E} q(z)\,
  \Big[\Phi\big(\widetilde R;\,R^\theta\big)
     - \Phi\big(\widetilde R;\,\widetilde R^\star\big)\Big] \\
  &\qquad = \sum_{z} \lambda^\star(z)\,\dot q(z)
  - \sum_{(z,z')\in E} q(z)\,R^\theta(z,z')\,
    \big(e^{\lambda^\star(z')-\lambda^\star(z)} - 1\big) .
\end{aligned}
\end{equation}
The right-hand side is the dual \eqref{eq:dual} evaluated at its maximizer,
which equals $\gM_\theta(q,\dot q)$ by Proposition~\ref{prop:matching}.
\end{proof}
 
\begin{proof}[Proof of Proposition~\ref{prop:local-gap}]
Recall that by Proposition~\ref{prop:local-global},
$(\widetilde R^{\mathrm{loc}}_t)^\top q_t = \dot q_t$, and
$\widetilde R^\star_t$ satisfies the same equation because it is the
constraint of \eqref{eq:matching}. Since both CTMCs start from $q_0$, both
have marginals $q_t$.
 
\paragraph{Decomposition.}
By \eqref{eq:nelbo-kl}, the KL divergence of a CTMC to the smoothing
posterior equals its objective \eqref{eq:nelbo} plus the constant
$\log p_\theta(\gY)$. In \eqref{eq:nelbo}, the initial term and the
observation term depend only on the marginals, which are the same for the two
CTMCs. The remaining term is the time integral of the cost of the rates
relative to the prior, hence
\begin{equation}
\begin{aligned}
  &D_{\mathrm{KL}}\big(\sQ^{\mathrm{loc}}_\phi \,\|\, \sP_\theta(\cdot\mid\gY)\big)
  - D_{\mathrm{KL}}\big(\sQ_\phi \,\|\, \sP_\theta(\cdot\mid\gY)\big) \\
  &\qquad = \int_0^T \Big[\sum_{(z,z')\in E} q_t(z)\,
    \Phi\big(\widetilde R^{\mathrm{loc}}_t;\,R^\theta_t\big)
    - \gM_\theta(q_t,\dot q_t)\Big]\,\mathrm{d}t .
\end{aligned}
\end{equation}
By Lemma~\ref{lem:pythagoras} with
$\widetilde R = \widetilde R^{\mathrm{loc}}_t$, the integrand is
$\sum_{(z,z')\in E} q_t(z)\,
\Phi\big(\widetilde R^{\mathrm{loc}}_t;\widetilde R^\star_t\big)$. Finally,
$\sQ^{\mathrm{loc}}_\phi$ has marginals $q_t$ and the same initial
distribution as $\sQ_\phi$, so by \eqref{eq:path-kl-from-components} the time
integral of this quantity is
$D_{\mathrm{KL}}(\sQ^{\mathrm{loc}}_\phi\,\|\,\sQ_\phi)$.
\end{proof}
 
Since the KL divergence is non-negative, $\sQ_\phi$ has the smallest KL
divergence to the smoothing posterior among all CTMCs with initial distribution $q_0$ and marginals $q_t$, and the last term
of \eqref{eq:local-gap} is what Local CTMC Matching loses with respect to
it.
 
\subsubsection{When is the last term zero?}
 
In the main text we stated that the last term of \eqref{eq:local-gap} is
zero when the sites do not interact, and
we now give the exact condition. By Proposition~\ref{prop:matching} applied to
\eqref{eq:local-matching}, the optimal local rates are
\begin{equation}
  \widetilde r^\star_{i,t}(v,v'\mid c)
  = r^\theta_{i,t}(v,v'\mid c)\,e^{\lambda_{i,t,c}(v')-\lambda_{i,t,c}(v)} ,
  \label{eq:local-potential}
\end{equation}
for a local potential $\lambda_{i,t,c}$ on the states of site $i$, which
depends on the state $c$ of its neighbors.
 
\begin{proposition}[Exact condition]
\label{prop:exact-condition}
Under the assumptions of Proposition~\ref{prop:local-global}, the last term
of \eqref{eq:local-gap} is zero if and only if, for almost every $t$, the
differences of the local potentials are the differences of a single
potential on the whole state space: there is $\lambda_t:\gZ\to\mathbb{R}$
such that, for every allowed transition from $z$ to $z^{i\to v'}$,
\begin{equation}
  \lambda_t(z^{i\to v'}) - \lambda_t(z)
  = \lambda_{i,t,c}(v') - \lambda_{i,t,c}(z_i) ,
  \qquad c = z_{N(i)} .
  \label{eq:potential-condition}
\end{equation}
In particular, this is the case when the sites do not interact, that is,
when the prior local rates $r^\theta_{i,t}(v,v'\mid c)$ do not depend on $c$.
\end{proposition}
 
\begin{proof}
By the proof of Proposition~\ref{prop:local-gap}, the last term of
\eqref{eq:local-gap} is the time integral of
$\sum_{(z,z')\in E} q_t(z)\,
\Phi\big(\widetilde R^{\mathrm{loc}}_t;\widetilde R^\star_t\big)$. Since
$q_t>0$, and $\Phi(f;a)\ge 0$ with equality if and only if $f=a$, this
integral is zero if and only if
$\widetilde R^{\mathrm{loc}}_t = \widetilde R^\star_t$ for almost every
$t$. It is therefore enough to show that, at a fixed time, the two
generators coincide if and only if \eqref{eq:potential-condition} holds.
 
If such a potential exists, then by \eqref{eq:local-potential} we have
$\widetilde R^{\mathrm{loc}}_t(z,z')
= R^\theta_t(z,z')\,e^{\lambda_t(z')-\lambda_t(z)}$. Since
$(\widetilde R^{\mathrm{loc}}_t)^\top q_t = \dot q_t$, the gradient of the
dual \eqref{eq:dual-gradient} vanishes at $\lambda_t$. The dual is concave,
so $\lambda_t$ is a maximizer, and
$\widetilde R^{\mathrm{loc}}_t = \widetilde R^\star_t$ by
Proposition~\ref{prop:matching}.
 
If the two generators coincide, then by Proposition~\ref{prop:matching} and
\eqref{eq:local-potential} they are both equal to
$R^\theta_t(z,z')\,e^{\lambda^\star_t(z')-\lambda^\star_t(z)}$ and to
$R^\theta_t(z,z')\,e^{\lambda_{i,t,c}(v')-\lambda_{i,t,c}(z_i)}$ on every
allowed transition from $z$ to $z^{i\to v'}$. Taking the logarithm shows
that \eqref{eq:potential-condition} holds with $\lambda_t = \lambda^\star_t$.
 
If the prior local rates do not depend on $c$, neither do the local problems
\eqref{eq:local-matching} and their potentials, which we denote by
$\lambda_{i,t}$. Then \eqref{eq:potential-condition} holds with
$\lambda_t(z) = \sum_i \lambda_{i,t}(z_i)$.
\end{proof}
 
\subsubsection{In which sense the local rates are optimal}
 
The local rates do not solve the global problem in general, but they solve it
under an additional requirement: every site has to produce the change of its
own marginal, without compensation from the transitions of the other sites.
We state this in the next lemma, which we use in the proof of
Proposition~\ref{prop:blocks}.
 
\begin{lemma}
\label{lem:site-optimal}
Fix a time $t$, and consider the generators $\widetilde R\in\mathcal{G}_E$
such that, for every site $i$ and every configuration $z$,
\begin{equation}
  \sum_{v\neq z_i}\Big[ q_t(z^{i\to v})\,\widetilde R(z^{i\to v}, z)
  - q_t(z)\,\widetilde R(z, z^{i\to v}) \Big]
  = q_t^{-i}(z^{-i})\,\dot\pi_{i,t}(z_i) .
  \label{eq:site-constraint}
\end{equation}
Every such generator satisfies $\widetilde R^\top q_t = \dot q_t$, and among
them $\widetilde R^{\mathrm{loc}}_t$ minimizes the cost of the rates relative
to the prior,
$\sum_{(z,z')\in E} q_t(z)\,\Phi\big(\widetilde R(z,z');R^\theta_t(z,z')\big)$.
\end{lemma}
 
The left-hand side of \eqref{eq:site-constraint} is the probability mass that
enters $z$ minus the mass that leaves it, counting only the transitions that
change site $i$. The right-hand side is the $i$-th term of the sum in
\eqref{eq:product-derivative}. Notice that we do not restrict how the rates
depend on the configuration: the rate of a transition at site $i$ is allowed
to depend on all the coordinates of $z$, and not only on $z_i$ and
$z_{N(i)}$.
 
\begin{proof}
We suppress $t$ from the notation. Summing \eqref{eq:site-constraint} over
the sites gives $\widetilde R^\top q = \dot q$ by
\eqref{eq:product-derivative}, which proves the first claim. Moreover, by the
proof of Proposition~\ref{prop:local-global} in Appendix~\ref{app:local},
$\widetilde R^{\mathrm{loc}}$ satisfies \eqref{eq:site-constraint}. It
remains to show that it has the smallest cost.
 
Every transition changes one site $i$ and leaves the other coordinates
$z^{-i}$ unchanged. The cost is a sum over the transitions, and for a given
pair $(i,z^{-i})$ the constraint \eqref{eq:site-constraint} only involves the
rates between configurations that share $z^{-i}$. Hence the minimization
splits into independent problems, one for each pair $(i,z^{-i})$. In the
problem of the pair $(i,z^{-i})$, the unknowns are the rates
$\rho(v,v') = \widetilde R\big((v,z^{-i}),(v',z^{-i})\big)$ for $v\neq v'$.
Since $q(v,z^{-i}) = q^{-i}(z^{-i})\,\pi_i(v)$, after dividing the cost and
the constraint by $q^{-i}(z^{-i})>0$ this problem reads
\begin{equation}
  \min_{\rho}\; \sum_{v\neq v'} \pi_i(v)\,
    \Phi\big(\rho(v,v');\, r^\theta_i(v,v'\mid c)\big)
  \qquad\text{subject to}\qquad \rho^\top\pi_i = \dot\pi_i ,
  \label{eq:one-site-problem}
\end{equation}
with $c = z_{N(i)}$. This is the local problem \eqref{eq:local-matching},
whose minimizer is $\widetilde r^\star_i(\cdot,\cdot\mid c)$. Therefore the
minimizer of the cost is the generator assembled from the optimal local
rates, that is, $\widetilde R^{\mathrm{loc}}$.
\end{proof}
 
In particular, even though we allowed the rates to depend on the whole
configuration, the best rates of a site only depend on its own state and on
the state of its neighbors.
 
\subsubsection{Block marginals}
 
\begin{proof}[Proof of Proposition~\ref{prop:blocks}]
We first explain why the results for sites extend to blocks, and then prove
the claim on merging.
 
\paragraph{From sites to blocks.}
The proofs of Proposition~\ref{prop:local-global},
Proposition~\ref{prop:local-gap} and Lemma~\ref{lem:site-optimal} use only
two properties of the sites: every transition changes exactly one site and
leaves the others unchanged, and the marginals factorize over the sites.
Both properties hold for blocks: a transition changes one coordinate, which
belongs to exactly one block, and the marginals factorize over the blocks by
assumption. Hence the three proofs apply with $z_i$ replaced by $z_{B_k}$,
and with \eqref{eq:site-constraint} counting the transitions that change a
site of block $k$.
 
\paragraph{Merging two blocks.}
Consider marginals that factorize over the blocks, and merge $B_k$ and $B_l$
into a single block. The marginals also factorize over the new partition,
with factor $\pi_{k,t}\,\pi_{l,t}$ for the merged block. The transitions that
change the merged block are those that change $B_k$ or $B_l$, and by the
product rule the term of the merged block in \eqref{eq:product-derivative}
is the sum of the terms of $B_k$ and $B_l$. Therefore, adding the constraints
\eqref{eq:site-constraint} of $B_k$ and $B_l$ gives the constraint of the
merged block: every generator that satisfies the constraints of the original
partition also satisfies those of the new one. By
Lemma~\ref{lem:site-optimal}, the rates of the new partition minimize the
cost over this larger set, so their cost is at most that of the rates of the
original partition. Since the marginals are the same, the KL divergences to
the smoothing posterior differ only through this cost, as in the proof of
Proposition~\ref{prop:local-gap}. Hence merging does not increase the KL
divergence.
\end{proof}
 
\section{Local CTMC Matching: Details and Algorithm}
\label{app:local-details}
 
\subsection{Illustration on a stochastic Ising model}
\label{app:ising}
 
\begin{figure}
    \centering
    \includegraphics[width=1.\linewidth]{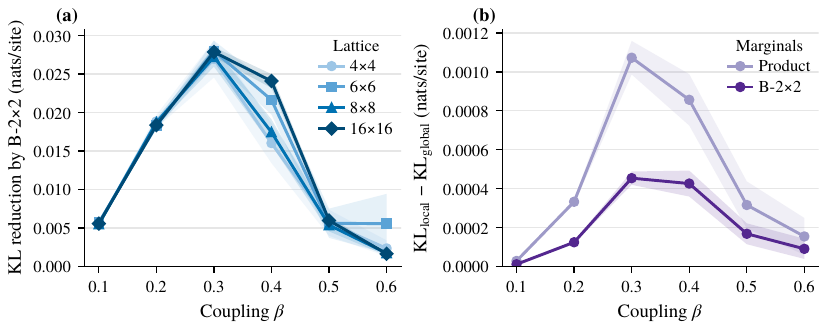}
\caption{Stochastic Ising model. (a) Reduction of the KL divergence per
site obtained by replacing product marginals with blocks of $2\times2$
sites, on periodic lattices from $4\times4$ to $16\times16$.
(b) Price of the local rates on the $4\times4$ lattice: difference per
site between the KL divergence with the rates of Local CTMC Matching and
with the rates that solve the global problem \eqref{eq:matching} at the
same marginals, that is, the last term of \eqref{eq:local-gap} divided by
the number of sites. Lines are means over 20 observation sequences, and
bands show $\pm1$ standard error.}
\label{fig:ising-scaling}
\end{figure}
 
\begin{table}[t]
\centering
\footnotesize
\setlength{\tabcolsep}{3.5pt}
\caption{Stochastic Ising model on a $4\times4$ periodic lattice:
KL divergence to the exact smoothing posterior, in nats, for each coupling
strength $\beta$. Mean $\pm1$ SE over 20 observation sequences. The last
column is in units of $10^{-3}$ nats. Ratio-to-product (R2P) represents the
ratio to the KL divergence of product marginals, averaged over the 220
sequences.}
\label{tab:ising-kl}
\begin{tabular}{lcccccc}
\toprule
$\beta$ & Mean-field & Product & Blocks $2\times1$ & Blocks $2\times2$ & Blocks $4\times2$ & CTMC M. ($\times 10^{-3}$) \\
\midrule
0.1 & $0.181 \pm 0.00$ & $0.179 \pm 0.00$ & $0.135 \pm 0.00$ & $0.091 \pm 0.00$ & $0.047 \pm 0.00$ & $3.76 \pm 0.10$ \\
0.15 & $0.391 \pm 0.02$ & $0.380 \pm 0.02$ & $0.287 \pm 0.01$ & $0.193 \pm 0.01$ & $0.099 \pm 0.01$ & $3.58 \pm 0.17$ \\
0.2 & $0.643 \pm 0.03$ & $0.617 \pm 0.03$ & $0.468 \pm 0.02$ & $0.315 \pm 0.02$ & $0.161 \pm 0.01$ & $2.96 \pm 0.11$ \\
0.25 & $0.882 \pm 0.04$ & $0.825 \pm 0.04$ & $0.631 \pm 0.03$ & $0.427 \pm 0.02$ & $0.222 \pm 0.01$ & $2.65 \pm 0.14$ \\
0.3 & $1.008 \pm 0.09$ & $0.922 \pm 0.08$ & $0.716 \pm 0.06$ & $0.491 \pm 0.04$ & $0.257 \pm 0.02$ & $2.00 \pm 0.17$ \\
0.35 & $0.789 \pm 0.11$ & $0.699 \pm 0.10$ & $0.550 \pm 0.08$ & $0.387 \pm 0.06$ & $0.203 \pm 0.03$ & $1.09 \pm 0.13$ \\
0.4 & $0.688 \pm 0.11$ & $0.606 \pm 0.10$ & $0.489 \pm 0.08$ & $0.350 \pm 0.06$ & $0.186 \pm 0.03$ & $0.82 \pm 0.13$ \\
0.45 & $0.307 \pm 0.06$ & $0.266 \pm 0.05$ & $0.218 \pm 0.04$ & $0.158 \pm 0.03$ & $0.090 \pm 0.02$ & $0.32 \pm 0.05$ \\
0.5 & $0.264 \pm 0.08$ & $0.234 \pm 0.07$ & $0.191 \pm 0.06$ & $0.143 \pm 0.05$ & $0.080 \pm 0.03$ & $0.25 \pm 0.07$ \\
0.55 & $0.087 \pm 0.01$ & $0.075 \pm 0.01$ & $0.060 \pm 0.01$ & $0.044 \pm 0.00$ & $0.027 \pm 0.00$ & $0.08 \pm 0.01$ \\
0.6 & $0.113 \pm 0.06$ & $0.099 \pm 0.05$ & $0.081 \pm 0.04$ & $0.062 \pm 0.03$ & $0.041 \pm 0.02$ & $0.08 \pm 0.03$ \\
\midrule
R2P & $1.107$ & $1.000$ & $0.786$ & $0.551$ & $0.301$ & $0.004$ \\
\bottomrule
\end{tabular}
\end{table}
 
We use a stochastic Ising model to measure the error of product-form
marginals against the exact smoothing posterior, and to test the block
marginals of Proposition~\ref{prop:blocks}. We chose this model for two
reasons: a single parameter controls how strongly the sites interact, and on
small lattices the exact smoothing posterior can be computed.
 
\paragraph{Model.}
The state is a configuration of spins $s_i\in\{-1,+1\}$ on an $L\times L$
lattice with periodic boundary conditions, so that every site $i$ has four
neighbors $N(i)$. The spins evolve according to Glauber dynamics: one spin
flips at a time, and spin $i$ flips at rate
\begin{equation}
  r^\theta_i\big(s_i, -s_i \mid s_{N(i)}\big)
  = \frac{1}{1 + \exp(2\beta\, s_i h_i)} ,
  \qquad h_i = \sum_{j\in N(i)} s_j ,
  \label{eq:glauber}
\end{equation}
where $\beta\ge 0$ is the coupling strength. This is an interacting particle
system as in \eqref{eq:global-local-generator}, with two states per site. For
$\beta=0$ the spins flip independently at rate $1/2$. As $\beta$ grows, a
spin that agrees with its neighbors flips more and more rarely, and the
spins become strongly correlated. The initial distribution is the stationary
distribution of the dynamics,
\begin{equation}
  p_0^\theta(s) \propto \exp\Big(\beta \sum_{\{i,j\}} s_i s_j\Big) ,
  \label{eq:ising-stationary}
\end{equation}
where the sum is over the pairs of neighboring sites, and the time horizon is
$T=1.5$.
 
\paragraph{Observations.}
At the times $t=0.5$, $1$ and $1.5$ we observe every spin, and each observed
spin is flipped independently with probability $0.25$. For every value of
$\beta$ we simulate 20 observation sequences from the model. On the $4\times4$
lattice the initial configuration is drawn exactly from
\eqref{eq:ising-stationary}. On the larger lattices we start from uniformly
random spins and run the dynamics for 500 time units before $t=0$, so that
the initial configuration is approximately stationary.
 
\paragraph{Variational families.}
We fix the model parameters to their true values, and optimize the
variational posterior separately for each observation sequence. The
marginals are piecewise linear in time on a grid of 24 intervals of equal
length, which contains the observation times, and their values at the grid
points are free parameters. We compare two families: with \emph{product}
marginals, every site has its own distribution over its two states, as in
Local CTMC Matching; with \emph{block} marginals, we partition the lattice
into blocks of $2\times1$, $2\times2$ or $4\times2$ sites, and every block
has its own distribution over its $4$, $16$ or $256$ joint states, as in
Proposition~\ref{prop:blocks}. The curve labelled CTMC Matching treats the whole $4\times4$ lattice as a single block, so that the rates solve the global problem
\eqref{eq:matching} over all $2^{16}$ configurations. We solve the local
problems \eqref{eq:local-matching}, one for each site or block and each state
of its neighbors outside it. A single site has $16$ such states, a block of
$2\times1$ sites has $64$, and a block of $2\times2$ sites has $256$. We
compute the expectation over these states in
Proposition~\ref{prop:local-global} exactly, by enumeration, and the time
integral with a Gauss rule with two points per interval -- the objective is
therefore evaluated without sampling. We minimize the objective with L-BFGS, stopping when the objective has
improved by less than $10^{-5}$ nats per site over the last 200 iterations, and with a maximum of
$10{,}000$ iterations.
 
\paragraph{Exact posterior and reported quantities.}
On the $4\times4$ lattice the state space has $2^{16}=65{,}536$
configurations, and we compute the marginal likelihood
$\log p_\theta(\gY)$ exactly with the forward recursion on the full state
space, using the matrix exponential between grid points. Since
the model parameters are fixed, by \eqref{eq:nelbo-kl} the KL divergence to
the exact smoothing posterior is equal to the objective plus $\log p_\theta(\gY)$.
On the $6\times6$, $8\times8$ and $16\times16$ lattices the exact posterior
is not available. However, $\log p_\theta(\gY)$ is constant for the two
families, so the difference between the objectives is the difference
between the KL divergences to the smoothing posterior.
Figure~\ref{fig:ising-scaling} reports this difference per site, between
product marginals and blocks of $2\times2$ sites, for
$\beta\in\{0.1, 0.2, 0.3, 0.4, 0.5, 0.6\}$.
 
\paragraph{Results.}
One might expect the gap of product marginals to grow with the coupling
$\beta$, since the spins become more correlated under the prior. However,
the gap is measured against the smoothing posterior, not the prior. For
large $\beta$ the dynamics slow down: by \eqref{eq:glauber}, a spin that
agrees with its four neighbors flips at rate $1/(1+e^{8\beta})$, which is
$0.008$ at $\beta=0.6$, so the configuration barely changes over the time
horizon. The observations then identify this configuration, and the
posterior concentrates on it. A distribution that is concentrated on a
single configuration is close to a product, as is a distribution over nearly
independent sites, which is the case for small $\beta$. We report exact results and gains over the product posterior in Table \ref{tab:ising-kl}.
 
\paragraph{Locally vs globally optimized rates.}
On the $4\times4$ lattice, for
$\beta\in\{0.1, 0.2, 0.3, 0.4, 0.5, 0.6\}$, we also solve the global
problem \eqref{eq:matching} at the optimized product marginals. By
\eqref{eq:local-gap}, the difference between the two objectives is the price
of the local rates: $D_{\mathrm{KL}}\big(\sQ^{\mathrm{loc}}_\phi \,\|\, \sQ_\phi\big)$. On average over the observation sequences, it accounts
for between $0.25\%$ and $2.3\%$ of the KL divergence to the exact
posterior, depending on $\beta$.
 
\subsection{Algorithm}
 
\paragraph{Monte Carlo and envelope gradients.}
The expectation in \eqref{eq:local-cost} can be estimated by sampling a neighborhood context for each site, or by drawing one joint state $Z_t\sim q_t^\phi$ and setting $c_i=Z_{N(i),t}$ for every site simultaneously. The envelope argument from Proposition~\ref{prop:matching-gradients} applies independently to each local problem: conditional on a fixed context $c$,
\begin{equation}
\nabla_\eta \gM_{i,\theta}(\pi_i,\dot\pi_i;c)
=
\nabla_\eta
\mathcal D_{i,c}\!\left(
    \texttt{stopgrad}(\lambda_{i,c}^\star);
    \pi_i,\dot\pi_i,R_i^\theta(c)
\right),
\qquad
\eta\in\{\phi,\theta\}.
\label{eq:local-envelope}
\end{equation}
Thus the local potential is detached, while gradients of the nELBO still pass through the explicit dependence of the dual on the site marginals, their time derivatives, and the prior rates.
 
Sampling the context introduces an additional dependence on $\phi$ through $q_{N(i),t}^\phi$. Define
\begin{equation}
\mathcal D_{i,c}^\star(t)
\coloneq
\mathcal D_{i,c}\!\left(
    \texttt{stopgrad}(\lambda_{i,c}^\star);
    \pi_{i,t}^\phi,\dot\pi_{i,t}^\phi,R_i^\theta(c)
\right).
\end{equation}
The path-term gradient is then
\begin{equation}
\nabla_\phi \gL_\mathrm{path}(\phi,\theta)
= \int_0^T\sum_i\E_{c\sim q_{N(i),t}^\phi}
\left[
\nabla_\phi\mathcal D_{i,c}^\star(t)
+\mathcal D_{i,c}^\star(t)
\nabla_\phi\log q_{N(i),t}^\phi(c)
\right]\mathrm{d}t.
\label{eq:local-score-gradient}
\end{equation}
The first term differentiates the local dual at a fixed sampled context; the second is the score-function correction for sampling that context.
 
More generally, for $Z\sim q_\phi$ and a possibly parameter-dependent integrand $f_\phi(Z)$, we can define the score-gradient surrogate objective
\begin{equation}
    \mathsf{SF}(f_\phi,q_\phi,Z)
    \coloneq
    f_\phi(Z)
    +\texttt{stopgrad}\!\big(f_\phi(Z)\big)\log q_\phi(Z),
    \label{eq:score-surrogate}
\end{equation}
which satisfies
\begin{equation}
    \E_{Z\sim q_\phi}
    \left[\nabla_\phi\mathsf{SF}(f_\phi,q_\phi,Z)\right]
    =\nabla_\phi\E_{Z\sim q_\phi}[f_\phi(Z)].
\end{equation}
Standard baselines may be subtracted inside the stopped score term to reduce variance \citep{williams1992simple}, such as leave-one-out \citep{kool2019buy}. Relaxed categorical reparameterizations provide an alternative \citep{jang2017categorical}, at the cost of biasing the gradient estimates.
 
In Algorithm~\ref{algo:local_ctmc_matching}, we present this construction when applied to all three nELBO contributions, for product-form marginals and one joint sample at the initial, observation, and path times. In practice, each term may be evaluated exactly whenever their structure permits.
 
\begin{algorithm}[t]
\caption{Local CTMC Matching with score-function gradients}
\label{algo:local_ctmc_matching}
\small
\begin{algorithmic}[1]
\REQUIRE Dataset $\mathcal D$; sitewise inference logits $\ell_{\phi,i}$; generative model $(p_0^\theta,r_{i,t}^\theta,p_\theta)$
\ENSURE Learned inference and generative-model parameters $(\phi,\theta)$
\WHILE{not converged}
    \STATE Sample a minibatch $\mathcal B\subset\mathcal D$
    \STATE $\widehat{\mathcal J}_{\mathrm{sur}}\gets0$
    \FOR{each $\gY^{(n)}=\{(t_k^{(n)},y_k^{(n)})\}_{k=1}^{K_n}$ in $\mathcal B$}
        \STATE Sample $k_n\sim\gU(\{1,\dots,K_n\})$ and $t_n\sim\gU([0,T_n])$
        \STATE $\pi_{i,s}^{\phi,n}\gets\mathrm{softmax}(\ell_{\phi,i}(s,\gY^{(n)}))$ for all $i$ and $s\in\{0,t_n,t_{k_n}^{(n)}\}$
        \STATE $q_s^{\phi,n}(z)\gets\prod_i\pi_{i,s}^{\phi,n}(z_i)$ for $s\in\{0,t_n,t_{k_n}^{(n)}\}$
        \STATE $\dot\pi_{i,t_n}^{\phi,n}\gets\operatorname{JVP}_t[\pi_{i,t}^{\phi,n}](t_n;1)$ for all $i$
        \STATE Sample independently $z_0\sim q_0^{\phi,n}$, $z_k\sim q_{t_{k_n}^{(n)}}^{\phi,n}$, and $z_t\sim q_{t_n}^{\phi,n}$
        \STATE $f_{0,n}\gets\log q_0^{\phi,n}(z_0)-\log p_0^\theta(z_0)$
        \STATE $f_{y,n}\gets-K_n\log p_\theta(y_{k_n}^{(n)}\mid z_k)$
        \STATE $\widehat{\mathcal S}_n\gets
        \mathsf{SF}(f_{0,n},q_0^{\phi,n},z_0)
        +\mathsf{SF}(f_{y,n},q_{t_{k_n}^{(n)}}^{\phi,n},z_k)$
        \FOR{$i=1,\dots,d$}
            \STATE $c_{i,n}\gets(z_t)_{N(i)}$
            \STATE $\displaystyle \lambda_{i,n}^\star\gets
            \operatorname*{arg\,max}_{\lambda:\,\lambda(v_{\mathrm{ref}})=0}
            \mathcal D_{i,c_{i,n}}(\lambda;\pi_{i,t_n}^{\phi,n},\dot\pi_{i,t_n}^{\phi,n},R_i^\theta(c_{i,n}))$
            \STATE $\displaystyle d_{i,n}\gets
            \mathcal D_{i,c_{i,n}}(\texttt{stopgrad}(\lambda_{i,n}^\star);
            \pi_{i,t_n}^{\phi,n},\dot\pi_{i,t_n}^{\phi,n},R_i^\theta(c_{i,n}))$
            \STATE $\widehat{\mathcal S}_n\gets\widehat{\mathcal S}_n
            +T_n\mathsf{SF}(d_{i,n},q_{N(i),t_n}^{\phi,n},c_{i,n})$
        \ENDFOR
        \STATE $\widehat{\mathcal J}_{\mathrm{sur}}\gets
        \widehat{\mathcal J}_{\mathrm{sur}}+\widehat{\mathcal S}_n/|\mathcal B|$
    \ENDFOR
    \STATE $(\phi,\theta)\gets\operatorname{OptimizerStep}
    ((\phi,\theta),\nabla_{\phi,\theta}\widehat{\mathcal J}_{\mathrm{sur}})$
\ENDWHILE
\RETURN $(\phi,\theta)$
\end{algorithmic}
\end{algorithm}
 
\section{Solving the Inner Optimization Problem}\label{app:numerics}
 
Each evaluation of the simulation-free objective requires solving the concave dual in equation~\eqref{eq:dual}. For the remainder of this section, we fix a time $t\in[0,T]$ and abbreviate $q=q_t^\phi$, $\dot q=\dot q_t^\phi$, and $R=R_t^\theta$. We write
\begin{equation}
\widetilde R_\lambda(z,z')
=R(z,z')\exp\!\big(\lambda(z')-\lambda(z)\big),
\qquad
g(\lambda)
:=\nabla_\lambda\gD(\lambda;q,\dot q,R)
=\dot q-\widetilde R_\lambda^\top q.
\label{eq:inner-residual}
\end{equation}
Note that the dual gradient is exactly the master-equation residual, and vanishes when the tilted rates realize $(q,\dot q)$. Since the rates are invariant to additive constants in $\lambda$, we fix one reference potential, $\lambda(z_{\mathrm{ref}})=0$, throughout. Below, $n=|\gZ|$ and $m=|E|$ denote the numbers of states and supported directed transitions in the matching problem. In the local construction of Section~\ref{sec:beyond-enumeration}, $n$ is the number of states of a single component rather than the size of the joint state space.
 
Note that, in the batched training strategies of Algorithms \ref{algo:ctmc_matching} and \ref{algo:local_ctmc_matching}, the optimization problems generated by different trajectories, sampled times, sites, and sampled neighborhood configurations are independent. All of the solvers below therefore can be batched and parallelized at every gradient step.
 
\subsection{Binary Closed Form}\label{app:binary-solver}
For starters, we show a simple case where the optimum is available in closed form.
For $q=(1-p,p)$, let $\alpha=R(0,1)$ and $\beta=R(1,0)$. Writing $\dot p$ for the derivative of the marginal of state $1$, the matched rates satisfy
\[
(1-p)\widetilde\alpha-p\widetilde\beta=\dot p,
\qquad
\widetilde\alpha\widetilde\beta=\alpha\beta,
\]
where the second identity follows from
$\widetilde\alpha=\alpha e^{\lambda(1)-\lambda(0)}$ and
$\widetilde\beta=\beta e^{\lambda(0)-\lambda(1)}$. Solving the resulting quadratic gives
\begin{equation}
\widetilde\alpha^\star
=\frac{d+\dot p}{2(1-p)},
\qquad
\widetilde\beta^\star
=\frac{d-\dot p}{2p},
\qquad
d=\sqrt{\dot p^{2}+4p(1-p)\alpha\beta}.
\label{eq:binary-rates}
\end{equation}
The potential difference can then be recovered as
$\lambda^\star(1)-\lambda^\star(0)=\log(\widetilde\alpha^\star/\alpha)$.
 
\subsection{Damped Newton and Newton--CG}\label{app:newton-solver}
 
For larger state spaces, we resort to numerical methods for optimization. We use Newton's method \citep{nocedal2006numerical,Boyd_Vandenberghe_2004} to jointly update all free potentials. As shown in equation~\eqref{eq:dual-hessian}, the negative dual Hessian is the weighted graph Laplacian
\begin{equation}
H(\lambda):=-\nabla_\lambda^2\gD(\lambda)
=\sum_{(z,z')\in E}
q(z)\widetilde R_\lambda(z,z')
(e_z-e_{z'})(e_z-e_{z'})^\top,
\label{eq:inner-hessian}
\end{equation}
where $e_z$ is the coordinate vector associated with state $z$. Let $U=\gZ\setminus\{z_{\mathrm{ref}}\}$ index the free coordinates. Under the assumptions of Appendix~\ref{sec:assumption}, $H_{UU}$ is positive definite, and the Newton direction solves
\begin{equation}
H_{UU}s_U=g_U,
\qquad s(z_{\mathrm{ref}})=0.
\label{eq:inner-newton-system}
\end{equation}
We can use backtracking \citep{armijo1966minimization}: starting from $a=1$, $a$ is reduced until
\begin{equation}
\gD(\lambda+a s)
\geq \gD(\lambda)+c_{\mathrm{ls}}a\,g_U^\top s_U,
\qquad 0<c_{\mathrm{ls}}<\tfrac12,
\label{eq:inner-armijo}
\end{equation}
followed by $\lambda\leftarrow\lambda+a s$. For small state spaces, \eqref{eq:inner-newton-system} can be solved by a dense Cholesky factorization, costing $O(n^3)$ time and $O(n^2)$ storage per nonlinear iteration.
 
For larger sparse graphs, Newton--CG \citep{dembo1982inexact} avoids forming or factoring the Hessian. Its matrix--vector product is
\begin{equation}
Hv
=\sum_{(z,z')\in E}
q(z)\widetilde R_\lambda(z,z')
\big(v(z)-v(z')\big)(e_z-e_{z'}),
\label{eq:inner-hessian-vector}
\end{equation}
which costs $O(m)$. Conjugate gradients is applied to the reduced system in \eqref{eq:inner-newton-system}, and the resulting direction uses the same line search. With $J$ conjugate-gradient iterations, the direction costs $O(Jm)$ time and $O(n+m)$ storage.
 
\subsection{Coordinate Ascent}\label{app:node-balancing}
 
An alternative is to optimize one potential exactly while holding the others fixed. For the current tilted rates, define the incoming and outgoing marginal fluxes at state $z$ by
\begin{equation}
I_z=\sum_{y\ne z}q(y)\widetilde R_\lambda(y,z),
\qquad
O_z=q(z)\sum_{y\ne z}\widetilde R_\lambda(z,y).
\label{eq:inner-fluxes}
\end{equation}
Changing only a single state's $\lambda(z)$ by adding $\delta$ multiplies the incoming rates by $e^\delta$ and the outgoing rates by $e^{-\delta}$. Up to terms independent of $\delta$, the dual becomes
\[
\gD(\lambda+\delta e_z)
=\delta\dot q(z)-I_ze^\delta-O_ze^{-\delta}+\text{constant}.
\]
This strictly concave scalar problem has the unique maximizer
\begin{equation}
\delta^\star
=\operatorname{asinh}\!\left(
\frac{\dot q(z)}{2\sqrt{I_zO_z}}
\right)
+\frac12\log\frac{O_z}{I_z}.
\label{eq:inner-coordinate-update}
\end{equation}
Cycling through the non-reference states and applying \eqref{eq:inner-coordinate-update} gives an exact coordinate-ascent solver. Each update increases the dual without a line search, although a later update at an adjacent state can disturb an equation balanced earlier in the sweep. With adjacency lists and cached rates, one sweep costs $O(m)$ time and $O(n+m)$ storage.
 
\subsection{Solver Comparison and Acceptance Checks}\label{app:inner-practice}
 
\begin{table}[b]
\centering
\small
\setlength{\tabcolsep}{4pt}
\begin{tabular}{@{}llll@{}}
\toprule
Method & Unit of work & Arithmetic cost & Storage \\
\midrule
Binary formula & Complete solve & $O(1)$ & $O(1)$ \\
Dense Newton & Newton iteration & $O(n^3+(B+1)m)$ & $O(n^2)$ \\
Newton--CG & Newton iteration & $O((J+B+1)m)$ & $O(n+m)$ \\
Coordinate ascent & Coordinate sweep & $O(m)$ & $O(n+m)$ \\
\bottomrule
\end{tabular}
\caption{Costs for $n$ states and $m$ supported directed transitions. $B$ is the number of line-search evaluations, and $J$ the number of conjugate-gradient iterations.}
\label{tab:inner-solvers}
\end{table}
 
Table~\ref{tab:inner-solvers} summarizes the cost of a single iteration for each method. However, note that the total cost also depends on the number of iterations required for convergence. A key choice in this algorithm is \textit{when} to stop the inner solve. In our experiments, we use the following approach.
 
For each supported transition $(z,z')\in E$, let the prior and candidate posterior fluxes be
\begin{equation}
A(z,z')=q(z)R(z,z'),
\qquad
F_\lambda(z,z')
=A(z,z')e^{\lambda(z')-\lambda(z)}.
\label{eq:acceptance-fluxes}
\end{equation}
 
The first check compares the primal rate cost with the dual value. Writing
\begin{align}
C(F_\lambda)
&=\sum_{(z,z')\in E}
\Phi\big(F_\lambda(z,z');A(z,z')\big),\notag\\
D(\lambda)
&=\lambda^\top\dot q
-\sum_{(z,z')\in E}A(z,z')
\left[e^{\lambda(z')-\lambda(z)}-1\right],
\label{eq:acceptance-costs}
\end{align}
where $\Phi(f;a)=f\log(f/a)-f+a$, we require
\begin{equation}
\Delta_C
:=\left|C(F_\lambda)-D(\lambda)\right|
\leq \varepsilon\max\!\left\{1,|D(\lambda)|\right\}.
\label{eq:acceptance-cost-check}
\end{equation}
The homogeneity of $\Phi$ gives
$\Phi(F_\lambda(z,z');A(z,z'))
=q(z)\Phi(\widetilde R_\lambda(z,z');R(z,z'))$,
so $C(F_\lambda)$ is exactly the primal rate cost. Moreover, if the candidate flux satisfies the master equation, then
$\lambda^\top\dot q
=\sum_{(z,z')\in E}F_\lambda(z,z')[\lambda(z')-\lambda(z)]$,
which implies $C(F_\lambda)=D(\lambda)$ at an exact solution.
 
The second check directly tests compatibility with the prescribed derivative. Let
\[
F_{\mathrm{in}}(z)=\sum_{y\ne z}F_\lambda(y,z),
\qquad
F_{\mathrm{out}}(z)=\sum_{y\ne z}F_\lambda(z,y).
\]
We accept the master-equation residual when
\begin{equation}
r_{\mathrm{ME}}
:=\sum_z q(z)
\frac{\left|\dot q(z)-F_{\mathrm{in}}(z)+F_{\mathrm{out}}(z)\right|}
{q(z)+F_{\mathrm{in}}(z)+F_{\mathrm{out}}(z)}
\leq \varepsilon.
\label{eq:acceptance-master-check}
\end{equation}
We accept a solution only when both statistics are finite and both inequalities hold.
 
Both checks are necessary: at $\lambda=0$, the candidate and prior fluxes coincide, so $C(F_\lambda)=D(\lambda)=0$ even if the prior flux violates the requested master equation. Conversely, the second check verifies the constraint but not optimality.
 
\section{Experimental Details}\label{app:exp-details}
\subsection{Discrete Flashing Ratchet}\label{app:exp-details-dfr}
 
\paragraph{Data and likelihood.}
We generate 5{,}000 trajectories using the irregular-grid protocol of \citet{seifner2023neural}, with $(V,r,b)=(1,1,1)$ and horizon $T=2.5$. Initial states are drawn from the stationary distribution of this generator. For each trajectory, 50 uniform observation times are sampled and we discard the final one, matching the data loader from \cite{seifner2023neural} \footnote{\texttt{https://github.com/pseifner/NeuralMJP}} and leaving 49 observations. A fixed split assigns 4{,}480 trajectories to training and 520 to held-out evaluation.
 
Both state coordinates are observed without added noise. To keep the expected log likelihood finite for a nondegenerate categorical posterior, we use
\[
p(y\mid z)=
\begin{cases}
0.999, & y=z,\\
0.001/5, & y\neq z.
\end{cases}
\]
The prior initial distribution is held fixed at the data-generating stationary law as $(V,r,b)$ are learned.
 
\paragraph{Recognition model and training.}
A shared bidirectional transformer \citep{vaswani2017attention} maps the complete observation sequence to a categorical marginal at any query time. For an observation $y_k=(a_k,b_k)$, with position $a_k\in\{0,1,2\}$ and potential state $b_k\in\{0,1\}$, we use sinusoidal embeddings to encode observations and normalized time $t/T$ as follows:
\[
e(y_k)=\left(\cos\frac{2\pi a_k}{3},
\sin\frac{2\pi a_k}{3},E_{b_k}\right)\in\mathbb R^{18}.
\]
\[
\tau(t)=\left(\frac tT,\sin\frac{2\pi t}{T},\cos\frac{2\pi t}{T},
\sin\frac{4\pi t}{T},\cos\frac{4\pi t}{T}\right).
\]
Here $E_{b_k}\in\mathbb R^{16}$ is learned. We prepend a learned boundary token at time zero, concatenate each token's state embedding, time features, and boundary flag, and project the resulting 24 features to width 256. Four pre-normalized self-attention blocks encode the 50 tokens. Each block has eight heads and a $256\to512\to256$ GELU feed-forward network. Attention uses rotary embeddings evaluated at the continuous observation times, a learned two-sided relative-time bias that distinguishes past and future observations, and one learned register key/value. Encoder dropout is $0.1$ during training.
 
At a query time $t$, a $5\to512\to256$ GELU MLP embeds $\tau(t)$. Two cross-attention blocks use this single query token to attend to the encoded observations. Concatenating the result with $\tau(t)$ gives a 261-dimensional vector, which a $261\to512\to6$ GELU decoder maps to direct state logits $h_\phi(t,\gY)$.
 
We noticed that the logits had a hard time representing the ``kinks'' that the smoother naturally has at each observation time \citep{huang2016reconstructing}. Therefore, to represent the sharp posterior at each nearly exact observation, we add a likelihood readout ``bias'' to the logits
\[
\rho_t(x)=\gamma\sum_{k=0}^{K}\bar w_k(t)r_k(x),
\qquad
\bar w_k(t)\propto e^{-\nu|t-t_k|},
\]
where $\gamma$ and $\nu$ are learned, $r_0=0$, and each $r_k$ is the centered version of the normalized observation log-likelihood row, clipped below at $-8$. The final marginal is bounded with a $\tanh$ to ensure additional stability
\begin{equation}
q_t^\phi
=\operatorname{softmax}\!\left[
8\tanh\!\left(\frac{h_\phi(t,\gY)+\rho_t}{8}\right)
\right].
\label{eq:dfr-recognition}
\end{equation}
The encoder is evaluated once per trajectory and is independent of the query time. We obtain the temporal score
$s_t=\partial_t\log q_t^\phi$ by a forward-mode Jacobian--vector product through the query network, continuous-time attention, and likelihood readout, and set
$\dot q_t^\phi=q_t^\phi\odot[s_t-\sum_xq_t^\phi(x)s_t(x)]$.
 
We optimize the stochastic nELBO using batches of 64 trajectories. Every observation term is evaluated at each update, while the path integral uses four stratified uniform times per trajectory, resampled at every update. The recognition network and log rates use separate Adam optimizers with a linear warm-up to learning rate $10^{-3}$, followed by a constant phase and a cosine decay to $10^{-5}$ over the final 2{,}000 updates. The rates are initialized at $(0.4,0.4,0.4)$, frozen for the first 490 updates, and then learned jointly with the network. The parameter-recovery experiment uses 5{,}000 updates and five independent training seeds.
 
\paragraph{Inner optimization.}
Each trajectory--time pair is solved from $\lambda=0$ by an adaptive capped-Newton method. At every iteration, we form the weighted graph Laplacian from the current tilted fluxes and solve the resulting dense $6\times6$ Newton system. We cap the Newton direction at $\|\delta\|_\infty\leq5$, and update $\lambda\leftarrow\lambda+\delta$. The cap prevents exponential overflow from a cold start while leaving the local quadratic convergence of Newton's method unchanged near the optimum.
 
The solver stops when both the cost discrepancy and mass-weighted master-equation residual of Appendix~\ref{app:inner-practice} are at most $10^{-10}$, or after 100 iterations. The 256 cells in a training batch---64 trajectories and four quadrature times---are solved together; cells that converge early are frozen while the remaining cells continue. The returned solutions are checked again at the training acceptance tolerance $10^{-3}$, together with the zero-mass condition on the supplied derivative. Failed cells contribute a fixed penalty of $10^3$~and no path gradient. For accepted cells, the potential is detached before evaluating the dual and its outer gradients.
 
We compared our custom solver with three Optimistix solvers\footnote{\url{https://docs.kidger.site/optimistix/}}~\citep{optimistix2024} on 256-cell batches from both trained and randomly initialized DFR checkpoints, using tolerance $10^{-10}$.
\begin{table}[t]
\centering
\scriptsize
\setlength{\tabcolsep}{3.5pt}
\begin{tabular}{@{}lccc@{\qquad}ccc@{}}
\toprule
& \multicolumn{3}{c}{Trained checkpoint} & \multicolumn{3}{c}{Untrained checkpoint} \\
\cmidrule(lr){2-4}\cmidrule(lr){5-7}
Solver & Accepted & Steps & ms & Accepted & Steps & ms \\
& & (med./max.) & & & (med./max.) & \\
\midrule
Capped Newton (ours) & $100\%$ & $7/12$ & $2.1$ & $100\%$ & $5/11$ & $1.95$ \\
\texttt{optimistix.Newton} & $97.3\%$ (7 NaNs) & $8/100$ & $9.0$ & $97.7\%$ (6 NaNs) & $6/72$ & $6.4$ \\
\texttt{optimistix.LevenbergMarquardt} & $99.6\%^{\dagger}$ & $63/100$ & $13.3$ & $100\%$ & $19/43$ & $5.7$ \\
\texttt{optimistix.Dogleg} & $100\%$ & $10/40$ & $5.3$ & $100\%$ & $7/23$ & $3.2$ \\
\bottomrule
\end{tabular}
\caption{DFR inner-solver comparison on 256-cell batches. Runtime is in milliseconds per batch and excludes the outer training step. $^{\dagger}$Although accepted, the largest dual-value error was $3.4\times10^{-2}$.}
\label{tab:dfr-inner-solvers}
\end{table}
The step cap is the main practical difference from undamped Newton, which encounters nonfinite iterates at both checkpoints. \texttt{optimistix.Dogleg} is equally accurate. In our pure-JAX implementation, the $2.1$ ms inner solve is negligible compared with a full training step, dominated by the transformer's forward and backward passes, which takes $845$ ms on average.
 
\begin{figure}
    \centering
    \includegraphics[width=\textwidth]{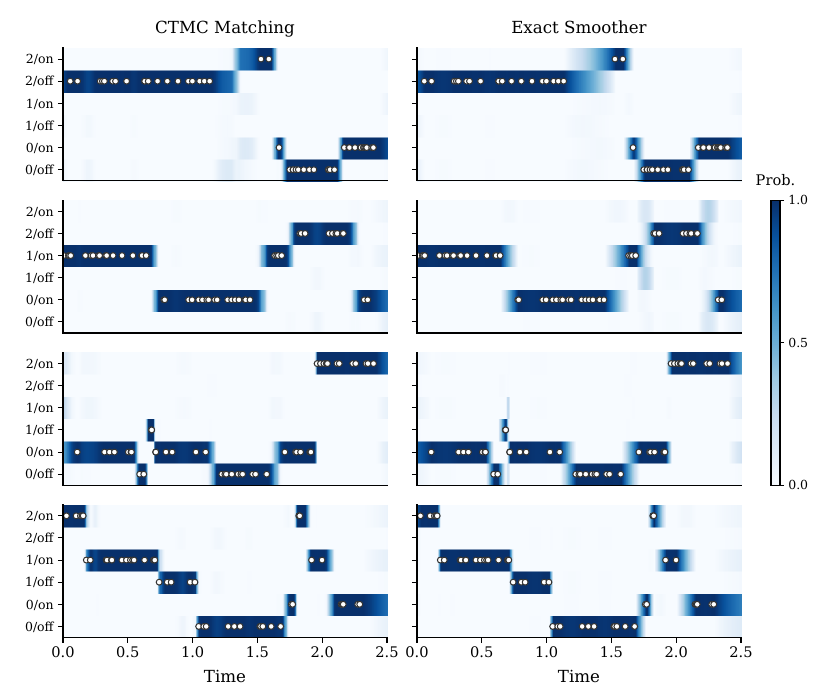}
    \caption{Comparison on held-out trajectories of the posterior marginals obtained via CTMC Matching with an exact smoother, for the discrete flashing ratchet experiment.}
    \label{fig:dfr_smoother}
\end{figure}
 
\subsection{Chemical Reaction Networks}\label{app:exp-details-crns}
 
A chemical reaction network (CRN) is a CTMC on a space of integer-valued molecule counts
$z\in\gZ\subseteq\mathbb N_0^d$ \citep{wilkinson2018stochastic}. A reaction $\rho$ changes the state by a stoichiometric increment $\nu_\rho$ and occurs with propensity
$a_\rho^\theta(z)$, giving
\begin{equation}
R^\theta(z,z')
=\sum_{\rho:z+\nu_\rho=z'}a_\rho^\theta(z),
\qquad z'\ne z.
\label{eq:crn-generator-appendix}
\end{equation}
Although the number of reaction types is often small, the count state space
can be very large or unbounded. To keep CTMC Matching tractable in this class of models, we use two approaches: when the count of each species can be bounded, so that the joint state space remains enumerable, we define a CTMC on the truncated state space. When this is not possible, one must find an ad hoc solution tailored to the problem at hand. In the remainder of this section, we present the first approach and its application to three of the synthetic benchmark systems considered in \cite{eichentropic}, and a special case applicable to promoter cascade CRNs \citep{mikelson2020likelihood} fit to experimental data from \citet{rullan2018optogenetic}.
 
\subsubsection{Synthetic benchmarks}\label{app:synthetic-crns}
 
We regenerate the gene-expression, enzyme-kinetics, and Lotka--Volterra datasets using the released scripts of \citet{eichentropic}. Each dataset contains 100 trajectories from a common deterministic initial state, observed at ten independently sampled and sorted uniform times with Gaussian measurement noise. The same saved observation times and values are used by CTMC Matching and all baselines, which we reproduce by re-running the public code from \citet{eichentropic}\footnote{\texttt{https://github.com/yannickeich/ep4crns}}. We fit two models independently for each system: one with the rates fixed at truth for posterior evaluation, and one with selected rates learned for parameter recovery.
 
The reaction schemes below use mass-action kinetics: $c_\rho$ denotes a rate constant and $z_A$ the molecule count of species $A$.
 
\paragraph{Gene expression.}
The species $\mathsf G$, $\mathsf M$, and $\mathsf P$ represent the gene, mRNA, and protein, respectively. Transcription and translation produce mRNA and protein, which also undergo degradation:
\begin{equation}\label{eq:gene-reactions}
\begin{aligned}
    \mathsf G &\xrightarrow{c_1} \mathsf G+\mathsf M,
    &\qquad \mathsf M &\xrightarrow{c_2} \mathsf M+\mathsf P,\qquad
    \mathsf M &\xrightarrow{c_3} \emptyset,
    &\qquad \mathsf P &\xrightarrow{c_4} \emptyset.
\end{aligned}
\end{equation}
The propensities, in reaction order, are $(c_1z_G,c_2z_M,c_3z_M,c_4z_P)$. We use $(c_1,c_2,c_3,c_4)=(200,10,25,1)$, initial state $(z_G,z_M,z_P)=(1,5,20)$, and horizon $T=8$. The gene count remains fixed at $z_G=1$. Only protein is observed, through $Y\mid z\sim\mathcal N(z_P,10)$, so the mRNA trajectory must be inferred indirectly.
 
\paragraph{Enzyme kinetics.}
A substrate $\mathsf S$ binds reversibly to a free enzyme $\mathsf E$, forming a complex $\mathsf{SE}$. The complex can dissociate or produce a product $\mathsf P$ while releasing the enzyme:
\begin{equation}\label{eq:enzyme-reactions}
    \mathsf S+\mathsf E \xrightarrow{c_1} \mathsf{SE},
    \qquad \mathsf{SE} \xrightarrow{c_2} \mathsf S+\mathsf E,
    \qquad \mathsf{SE} \xrightarrow{c_3} \mathsf P+\mathsf E.
\end{equation}
The propensities are $(c_1z_Sz_E,c_2z_{\mathsf{SE}},c_3z_{\mathsf{SE}})$. We use $(c_1,c_2,c_3)=(0.05,0.5,0.5)$, initial state $(z_S,z_E,z_{\mathsf{SE}},z_P)=(25,5,1,1)$, and horizon $T=20$. We observe substrate and product through $\mathcal N((z_S,z_P)^\top,10I_2)$; free enzyme and complex counts are latent. The reactions conserve $z_E+z_{\mathsf{SE}}=6$ and $z_S+z_{\mathsf{SE}}+z_P=27$.
 
\paragraph{Lotka--Volterra.}
The prey species $\mathsf X_1$ reproduces, while predation converts one prey into an additional predator $\mathsf X_2$, which can subsequently die:
\begin{equation}\label{eq:lv-reactions}
    \mathsf X_1 \xrightarrow{c_1} 2\mathsf X_1,
    \qquad \mathsf X_1+\mathsf X_2 \xrightarrow{c_2} 2\mathsf X_2,
    \qquad \mathsf X_2 \xrightarrow{c_3} \emptyset.
\end{equation}
The propensities are $(c_1z_{X_1},c_2z_{X_1}z_{X_2},c_3z_{X_2})$. We use $(c_1,c_2,c_3)=(0.005,0.001,0.005)$, initial state $(z_{X_1},z_{X_2})=(20,5)$, and horizon $T=300$. Both populations are observed through $\mathcal N((z_{X_1},z_{X_2})^\top,I_2)$. In particular, each predation event changes both populations simultaneously.
 
\paragraph{Finite inference graphs.}We enable enumeration of the state space in each experiment by truncating the integer counts. Gene expression uses $0\leq z_M\leq30$ and $0\leq z_P\leq120$, giving 3{,}751 states. Enzyme kinetics retains the 174 states satisfying the two conservation laws within componentwise bounds $(26,6,6,27)$. Lotka--Volterra uses $0\leq z_{X_1},z_{X_2}\leq100$, giving 10{,}201 states. Boundary transitions follow the truncated smoother considered in \cite{eichentropic}. To obtain strongly connected inference graphs, missing reverse transitions in the enzyme and Lotka--Volterra systems receive a fixed rate of $10^{-6}$, and the exact smoother uses the same modified generator.
 
The deterministic initial state is slightly smoothed for CTMC Matching and the common reference:
\begin{equation}
p_0(z)=(1-\varepsilon_0)\mathbf 1\{z=z_0\}
       +\frac{\varepsilon_0}{|\gZ|},
\qquad \varepsilon_0=10^{-12}.
\label{eq:crn-initial-law}
\end{equation}
This makes the initial KL finite while leaving the initial distribution effectively deterministic.
 
\paragraph{Posterior model and observation encoding.}
The recognition architecture follows the DFR model, with observation features adapted to continuous measurements. Each observed component is standardized using its training-set mean and standard deviation, and augmented with Fourier features:
\begin{equation}
\begin{aligned}
z_{k,j}&=\frac{y_{k,j}-\mu_j}{\sigma_j+10^{-9}},
& e(z)&=\big[z,\sin z,\cos z,\sin(2z),\cos(2z)\big],\\
e_y(y_k)&=\operatorname{concat}_{j=1}^{d_y}e(z_{k,j}).
\end{aligned}
\label{eq:crn-observation-features}
\end{equation}
Thus, the gene-expression observations have five features, while enzyme kinetics and Lotka--Volterra have ten. We concatenate these with the five time features used in the DFR experiment and a boundary indicator, then apply a learned projection to width 256. An additional learned boundary token is placed at $t=0$. Four bidirectional transformer blocks encode the sequence, and a query at time $t$ attends to it through two cross-attention blocks.
 
The output is a categorical distribution over the full finite state space, so dependencies between species are retained. Species-level means and intervals are obtained by marginalizing this joint distribution. We do not use the likelihood-readout bias of the DFR experiment, since the CRN smoothing distributions vary smoothly around the observation times.
 
\paragraph{Initial-distribution bias.}
To represent the rapid relaxation from the nearly deterministic initial law in equation~\eqref{eq:crn-initial-law}, we add an exponentially decaying initial-distribution bias outside the bounded neural decoder:
\begin{align}
b_{0}(t,z)
&= \gamma e^{-t/\tau}
  \operatorname{clip}\!\left(\log p_0(z),-C,C\right),
& C&=\max\!\left(8,4\log|\gZ|\right),\notag\\
\ell_\phi(t,z\mid\gY)
&=C\tanh\!\left(\frac{h_\phi(t,\gY)_z}{C}\right)
  +b_{0}(t,z),
& q_t^\phi(z\mid\gY)
&=\operatorname{softmax}_{z}\ell_\phi(t,z\mid\gY).
\label{eq:crn-p0-bias}
\end{align}
The positive amplitude and decay timescale are learned. This soft inductive bias encourages agreement with the known initial law near $t=0$ without enforcing $q_0^\phi=p_0$, and the initial KL term remains in the objective.
 
\paragraph{Training.}
 
All runs use 5{,}000 updates. Gene and enzyme use batches of 50 trajectories and eight stratified path times per trajectory; Lotka--Volterra uses batches of 25 and four path times. The Adam schedule warms up to $10^{-3}$ over 500 updates, remains constant for 2{,}500 updates, and decays to $10^{-5}$ over the final 2{,}000 updates. Inner problems are solved by matrix-free Newton--CG and must pass the acceptance checks of Appendix~\ref{app:inner-practice}. Note that, due to the large state space, a naive implementation of the inner solve takes much longer to converge: 38 ms for enzyme kinetics, 1,692 ms for gene expression, and 7,511 ms for LV. We leave an investigation of possible speedups in this setting, such as the use of mean-field variational families, to future work.
 
For parameter learning, rates are frozen for 500 updates and then optimized jointly with the recognition network. The parameter initializations follow the exact same setup as \cite{eichentropic}: gene expression starts from $(200,5,25,1)$ and learns only $c_2$; enzyme kinetics starts from $(0.05,0.5,0.1)$ and learns only $c_3$; Lotka--Volterra starts from $(0.002,0.002,0.002)$ and learns all three rates. All remaining rates stay fixed at their true values, and the learned rates are shared point estimates across the 100 trajectories.
 
\paragraph{Reference posterior and metrics.}
At the true rates, the reference posterior is computed by forward--backward smoothing on the finite graph using sparse matrix-exponential actions, using the public codebase of \cite{eichentropic}. Posterior means are evaluated at 1{,}000 equally spaced times. For each trajectory $i$, we average squared errors between a method's posterior mean $\widehat\mu_{i,d}(t_j)$ and the reference mean $\mu^\star_{i,d}(t_j)$ over evaluation times and species:
\begin{equation}
e_i=\frac{1}{JD}\sum_{j=1}^{J}\sum_{d=1}^{D}
\left[\widehat\mu_{i,d}(t_j)-\mu^\star_{i,d}(t_j)\right]^2,
\qquad J=1{,}000.
\label{eq:crn-posterior-mse}
\end{equation}
We report the mean and standard error of $e_i$ across 100 trajectories. The relative parameter error is
\[
\mathrm{RPE}
=\frac{100}{|\mathcal I|}
\sum_{j\in\mathcal I}
\left|\frac{\widehat\theta_j-\theta_j^\star}{\theta_j^\star}\right|,
\]
where $\mathcal I$ contains the learned rates. Published EP rate estimates are used for its RPE, whereas the posterior baselines are rerun on the common observation arrays and reference grid.
 
\begin{table}[t]
\centering
\footnotesize
\setlength{\tabcolsep}{3.2pt}
\begin{tabular}{llrrrrrr}
\toprule
Model & Param. & Truth & Initial & Exact MLE ($\pm$ SE) & Ours & EP \citep{eichentropic} & EP (reproduced) \\
\midrule
Gene & $c_{2}$ & $10$ & $5$ & $10.010 \pm 0.08$ & $9.997$ & $9.963$ & $10.000$ \\
\midrule
Enzyme & $c_{3}$ & $0.5$ & $0.1$ & $0.502 \pm 0.02$ & $0.502$ & $0.520$ & $0.536$ \\
\midrule
LV ($\times 10^{-3}$) & $c_{1}$ & $5$ & $2$ & $4.984 \pm 0.21$ & $4.632$ & $7.7$ & $7.732$ \\
 & $c_{2}$ & $1$ & $2$ & $0.994 \pm 0.02$ & $0.970$ & $1.2$ & $1.241$ \\
 & $c_{3}$ & $5$ & $2$ & $5.167 \pm 0.16$ & $4.974$ & $6.4$ & $7.385$ \\
\bottomrule
\end{tabular}
\caption{Synthetic CRN parameter estimates underlying the RPE comparison. Initial values and published EP estimates are transcribed from the original paper, Table~8. Lotka--Volterra rates are in units of $10^{-3}$. Only learned parameters are listed.}
\label{tab:crn-parameters-appendix}
\end{table}
 
\begin{figure}[t]
    \centering
    \begin{subfigure}{0.9\textwidth}
        \centering
        \includegraphics[width=4.6in]{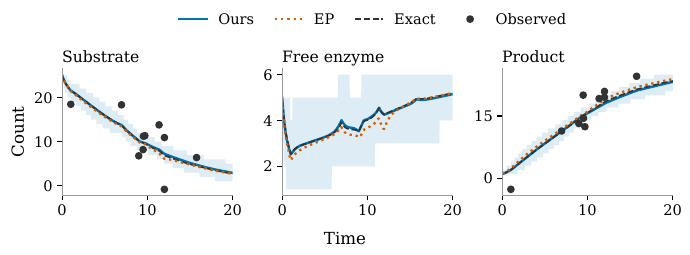}
        \caption{Enzyme kinetics.}
    \end{subfigure}
 
    \begin{subfigure}{0.9\textwidth}
        \centering
        \includegraphics[width=4.1in]{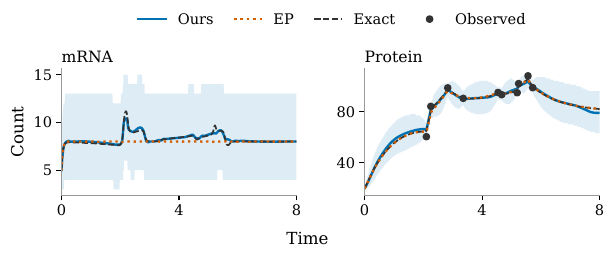}
        \caption{Gene expression.}
    \end{subfigure}
    \caption{Representative posterior reconstructions for enzyme kinetics (top) and gene expression (bottom) on independently simulated trajectories. Lines show posterior means from CTMC Matching, EP, and the exact truncated smoother; shading denotes the central $90\%$ posterior credible interval from CTMC Matching. In the enzyme system, only substrate and product are observed; in the gene-expression system, only protein is observed.}
    \label{fig:crn-reconstructions}
\end{figure}

Figure~\ref{fig:crn-reconstructions} shows representative enzyme-kinetics and gene-expression reconstructions. The large standard error of our posterior MSE on
Lotka--Volterra in Table~\ref{tab:synthetic-crns} is due to a single trajectory, the only one in which the
predator goes extinct, on which our amortized posterior fails (MSE $52.4$,
against $0.17$ for EP). Without it our MSE is $0.096 \pm 0.013$, our median
over all 100 trajectories is $0.050$, against $0.351$ for EP. Overall, our error
is lower than EP's on 98 of the 100 trajectories.
 
\subsubsection{Live-cell transcription model}\label{app:transcription-model}
 
We use the reaction model of \citet{mikelson2020likelihood}. A single promoter switches between inactive and active states; active promoters initiate transcripts that pass through eight stages before leaving the measured nascent-RNA pool:
\begin{equation}\label{eq:lfns-reactions}
\begin{aligned}
    \mathsf G_{\mathrm{off}} &\xrightarrow{a} \mathsf G_{\mathrm{on}},
    &\quad \mathsf G_{\mathrm{on}} &\xrightarrow{b} \mathsf G_{\mathrm{off}},\\
    \mathsf G_{\mathrm{on}} &\xrightarrow{c} \mathsf G_{\mathrm{on}}+\mathsf R_1,
    &\quad \mathsf R_j &\xrightarrow{k} \mathsf R_{j+1}\quad(j=1,\ldots,7),\\
    \mathsf R_8 &\xrightarrow{k} \emptyset.
\end{aligned}
\end{equation}
Writing $G_t\in\{0,1\}$ for promoter activity and $N_{j,t}$ for the count of $\mathsf R_j$, the propensities are $a(1-G_t)$, $bG_t$, $cG_t$, $kN_{j,t}$ for each stage transfer, and $kN_{8,t}$ for exit. The stages represent transcript residence time at the transcription site and are not separately observed. The initial state is $G_0=0$ and $N_{j,0}=0$. The Gaussian measurement model from \citet{mikelson2020likelihood} is
\begin{equation}\label{eq:lfns-emission}
    Y_{t_\ell}\mid S_{t_\ell}
    \sim\mathcal N\!\left(S_{t_\ell},\,16+0.3536^2S_{t_\ell}\right),
    \qquad S_t=\sum_{j=1}^8N_{j,t}.
\end{equation}
Observations therefore constrain the total count but reveal neither individual stage counts nor promoter activity directly. We learn all four rates $(a,b,c,k)$ separately for each illumination condition.
 
\paragraph{Variational family.}
We use a mean-field variational family
\begin{equation}
\label{eq:crn-family}
  q^\phi_t(G,N)=\mathrm{Bern}(G;g_t)\prod_{j=1}^{8}\mathrm{Poi}(N_j;m_{j,t}),
\end{equation}
where the nine scalars $(g_t,m_{1,t},\dots,m_{8,t})$ are the outputs of the
inference network at $(t,\mathcal{Y})$. The recognition head enforces the
known initial state, $g_0=0$ and $m_{j,0}=0$, so that $q^\phi_0=p^\theta_0$
and the initial KL term vanishes. Equation~\ref{eq:crn-family} is an
exponential family with sufficient statistic $(G,N)$, so its time derivative
is available by the same JVP as in Algorithm~\ref{algo:ctmc_matching},
\begin{equation}
\label{eq:crn-qdot}
  \frac{\dot q^\phi_t(G,N)}{q^\phi_t(G,N)}
  =\dot g_t\,\frac{G-g_t}{g_t(1-g_t)}
  +\sum_{j=1}^{8}\dot m_{j,t}\Big(\frac{N_j}{m_{j,t}}-1\Big).
\end{equation}
Under the family, $S_t=\sum_j N_{j,t}$ is Poisson with mean $\sum_j m_{j,t}$,
so the reconstruction term in \eqref{eq:lfns-emission} is a
one-dimensional Poisson expectation. %
 
Given the promoter path, the stage counts form a first-order network:
creation $\emptyset\to\mathsf{R}_1$ at rate $cG_t$, stage transfers
$\mathsf{R}_j\to\mathsf{R}_{j+1}$ and exit $\mathsf{R}_8\to \emptyset$ at
per-capita rate $k$.
We use a classical result from \citet{jahnke2007solving}: first-order (monomolecular) reaction networks map product-Poisson laws to product-Poisson laws, with means that follow the reaction-rate equations, so the
family contains the exact conditional prior of the counts given the promoter. The smoothing posterior
given noisy count observations is not of product form, and
equation~\ref{eq:crn-family} is a mean-field approximation of it. What the
first-order structure buys for CTMC Matching is a compatible generator in
closed form: the only reaction whose propensity couples $G$ and $N$ is
creation, its effect on the balance of a state depends on $N_1$ alone, and
the switching rates are free functions of the state, so a switching
correction indexed by $N_1$ absorbs the coupling exactly. Fix $t$ and write $D_{j,t}=\sum_{i\le j}\dot m_{i,t}$.
 
\begin{lemma}[Compatible completion for the transcription model]
\label{lemma:completion}
Suppose $g_t\in(0,1)$ and $m_{j,t}>0$ for all $j$, and let
$u_t\ge\max\{0,\max_j D_{j,t}\}$. Set
\begin{equation}
\label{eq:crn-rates}
  \widetilde c_t=\frac{u_t}{g_t},\qquad
  \widetilde k_{j,t}=\frac{u_t-D_{j,t}}{m_{j,t}},\quad j=1,\dots,8,
\end{equation}
and let $\widetilde a_t(n_1),\widetilde b_t(n_1)\ge 0$ satisfy, for every
$n_1\in\mathbb{N}_0$,
\begin{equation}
\label{eq:crn-h}
  (1-g_t)\,\widetilde a_t(n_1)-g_t\,\widetilde b_t(n_1)
  =h_t(n_1):=\dot g_t+(1-g_t)\,u_t\Big(1-\frac{n_1}{m_{1,t}}\Big).
\end{equation}
Then the generator with switching rates $\widetilde a_t(N_1)$ (off to on) and
$\widetilde b_t(N_1)$ (on to off), creation rate $\widetilde c_t G$, and
stage-transfer and exit rates $\widetilde k_{j,t}N_j$ satisfies
$\widetilde R_t^\top q^\phi_t=\dot q^\phi_t$ on $\{0,1\}\times\mathbb{N}_0^8$,
and its instantaneous path cost is
\begin{equation}
\label{eq:crn-cost}
  g_t\,\Phi(\widetilde c_t;c)
  +\sum_{j=1}^{8}m_{j,t}\,\Phi(\widetilde k_{j,t};k)
  +\mathbb{E}_{n_1\sim\mathrm{Poi}(m_{1,t})}\Big[
      (1-g_t)\,\Phi\big(\widetilde a_t(n_1);a\big)
      +g_t\,\Phi\big(\widetilde b_t(n_1);b\big)\Big].
\end{equation}
Among admissible switching pairs, the cost is minimized by solving, for each
$n_1$, the two-state problem of Appendix~\ref{app:binary-solver} with
$\dot p$ replaced by $h_t(n_1)$. The remaining freedom is the scalar $u_t$.
\end{lemma}
 
\begin{proof}
Suppress time, and write $\Sigma(N)=\sum_j\dot m_j\,(N_j/m_j-1)$, so that equation~\eqref{eq:crn-qdot} becomes
\begin{equation*}
\frac{\dot q(0,N)}{q(0,N)}=-\frac{\dot g}{1-g}+\Sigma(N),
\qquad
\frac{\dot q(1,N)}{q(1,N)}=\frac{\dot g}{g}+\Sigma(N).
\end{equation*}
Under a product-Poisson law, neighboring states have probability ratios
\begin{equation*}
\frac{q(G,N-e_1)}{q(G,N)}=\frac{N_1}{m_1},\quad
\frac{q(G,N+e_j-e_{j+1})}{q(G,N)}=\frac{m_j}{N_j+1}\,\frac{N_{j+1}}{m_{j+1}},\quad
\frac{q(G,N+e_8)}{q(G,N)}=\frac{m_8}{N_8+1}.
\end{equation*}
Dividing the master equation at $(G,N)$ by $q(G,N)$ and inserting these ratios, the count reactions contribute
\begin{equation*}
C_G(N)=G\,\widetilde c\Big(\frac{N_1}{m_1}-1\Big)
+\sum_{j=1}^{7}\widetilde k_j\Big(\frac{m_j}{m_{j+1}}N_{j+1}-N_j\Big)
+\widetilde k_8\,(m_8-N_8),
\end{equation*}
which is affine in $N$, while the switching reactions contribute $\frac{g}{1-g}\widetilde b(N_1)-\widetilde a(N_1)$ at $G=0$ and $\frac{1-g}{g}\widetilde a(N_1)-\widetilde b(N_1)$ at $G=1$. The master equation therefore reads
\begin{equation}
\frac{g}{1-g}\widetilde b(N_1)-\widetilde a(N_1)+C_0(N)=-\frac{\dot g}{1-g}+\Sigma(N),
\quad
\frac{1-g}{g}\widetilde a(N_1)-\widetilde b(N_1)+C_1(N)=\frac{\dot g}{g}+\Sigma(N).
\label{eq:crn-me}
\end{equation}
 
\paragraph{Count rates.}
Multiplying the first equation by $1-g$, the second by $g$, and adding, the switching terms cancel:
\begin{equation}
(1-g)\,C_0(N)+g\,C_1(N)=\Sigma(N).
\label{eq:crn-me-sum}
\end{equation}
Creation enters here only through the expected flux $g\widetilde c=u$. Both sides are affine in $N$, and comparing the coefficients of $N_1$ and of $N_j$ for $j\ge2$ gives
\begin{equation*}
\widetilde k_1m_1=u-\dot m_1,\qquad
\widetilde k_jm_j=\widetilde k_{j-1}m_{j-1}-\dot m_j,
\end{equation*}
i.e.\ $\widetilde k_jm_j=u-D_j$, which is equation~\eqref{eq:crn-rates}. The constant terms then agree as well, since $-u+\widetilde k_8m_8=-D_8$.
 
\paragraph{Switching rates.}
With equation~\eqref{eq:crn-me-sum} in place, the second equation in \eqref{eq:crn-me}, multiplied by $g$, becomes
\begin{align*}
(1-g)\,\widetilde a(N_1)-g\,\widetilde b(N_1)
&=\dot g+g\,\Sigma(N)-g\,C_1(N) \\
&=\dot g+g(1-g)\big(C_0(N)-C_1(N)\big)\\
&=\dot g+(1-g)\,u\Big(1-\frac{N_1}{m_1}\Big),
\end{align*}
which is constraint~\eqref{eq:crn-h}, and the first equation in \eqref{eq:crn-me} is the difference of \eqref{eq:crn-me-sum} and this one. Hence the rates of the lemma satisfy the master equation at every state.
 
\paragraph{Cost.}
Since $\Phi(\kappa n;kn)=n\,\Phi(\kappa;k)$, each transfer or exit reaction contributes $\sum_{G,N}q(G,N)\,N_j\,\Phi(\widetilde k_j;k)=m_j\,\Phi(\widetilde k_j;k)$, creation contributes $\sum_Nq(1,N)\,\Phi(\widetilde c;c)=g\,\Phi(\widetilde c;c)$, and the switching reactions contribute $\sum_N q(0,N)\,\Phi(\widetilde a(N_1);a)+q(1,N)\,\Phi(\widetilde b(N_1);b)$, which depends on $N$ only through $N_1$. This is \eqref{eq:crn-cost}. Both the constraint in \eqref{eq:crn-h} and the last term separate over the value of $N_1$, so the cost is minimized by taking each pair $(\widetilde a(n_1),\widetilde b(n_1))$ to be the two-state solution of Appendix~\ref{app:binary-solver} with $\dot p=h(n_1)$, which exists because $ab>0$.
\end{proof}
 
 \begin{figure}
     \centering
     \includegraphics[width=\linewidth]{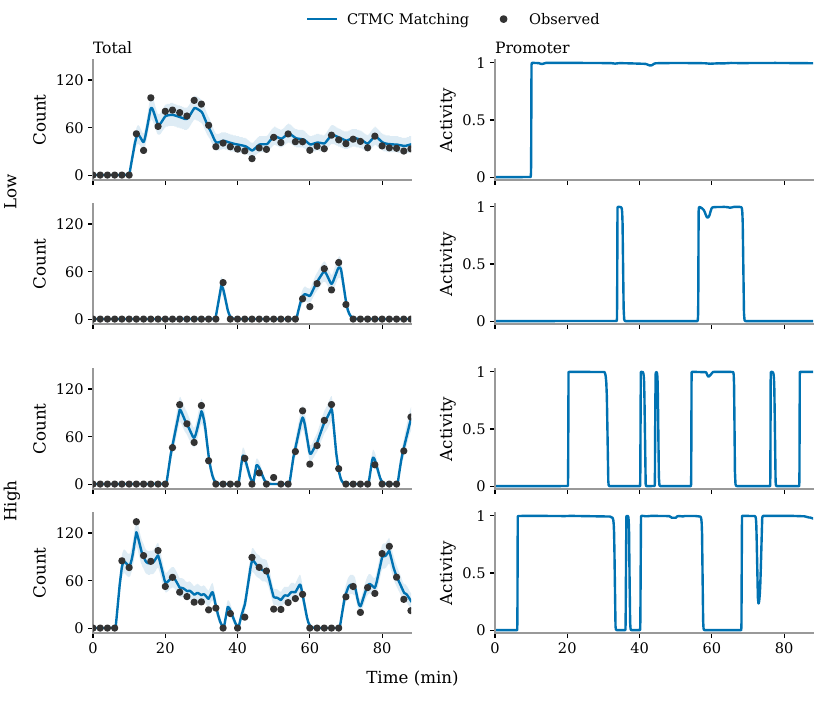}
    \caption{Posterior reconstructions for two held-out trajectories from each
    illumination condition: low (top two rows) and high (bottom two rows).
    The left column shows the inferred mean total nascent-RNA count and the
    observations, shading denotes pointwise $90\%$ posterior credible intervals
    for the latent total count. The right column shows the inferred probability
    that the promoter is active. Each reconstruction conditions on the complete
    observation sequence.}
    \label{fig:lfns-reconstructions-appendix}
 \end{figure}
 
\paragraph{Recognition network.}
We use the same observation features and continuous-time transformer
architecture as in the synthetic experiments, with a smaller configuration.
For each illumination condition, scalar observations are standardized
using the training-set mean and standard deviation,
$z_k=(y_k-\mu_{\mathrm{train}})/\max(s_{\mathrm{train}},1)$.
The five observation features in
\eqref{eq:crn-observation-features} and the five time features
are projected to width 64. Two bidirectional transformer encoder blocks
process the observation sequence, and one cross-attention block computes
the representation at each query time. All attention blocks use four
heads, pre-layer normalization, and GELU feed-forward networks of hidden
width 128. We retain the learned continuous-time rotary embeddings,
relative-time attention biases, and register key/value of the shared architecture.
No likelihood bias term in the logits is used. The 64-dimensional query representation is concatenated with the five
query-time features and passed through a GELU MLP of dimensions
$69\to64\to9$, producing outputs $g_t,m_{1,t},\dots,m_{8,t}$ and their JVPs give
$\dot g_t,\dot m_{1,t},\dots,\dot m_{8,t}$. We parameterize $u_t$ as
$\max\{0,\max_jD_{j,t}\}$ plus a positive slack, so that the constraints of
Lemma~\ref{lemma:completion} hold by construction, and the slack is
optimized numerically.
The switching pairs are the closed-form two-state solutions, the count costs
are the closed-form terms of equation~\ref{eq:crn-cost}, and the switching
cost and the reconstruction term are finite Poisson sums.
We train one network for each of the two
illumination conditions.
 
\paragraph{Data and predictive evaluation.}
We use the processed measurements released by \citet{mikelson2020likelihood},\footnote{\url{https://github.com/Mijan/LFNS_paper}} treating the low- and high-illumination conditions as separate datasets. They contain 218 and 103 trajectories, respectively, each with 45 observations at two-minute intervals. We fit CTMC Matching and FFBS-ent \citep{eichentropic} using 195 low-condition and 92 high-condition training trajectories, whereas the published LFNS estimate from \citet{mikelson2020likelihood} was fitted to only five low-condition trajectories. We assess the learned rates by predicting complete held-out trajectories from the known inactive-promoter, zero-count initial state. Table~\ref{tab:lfns-comparison} reports the continuous ranked probability score of the noisy-observation predictive marginals, averaged over time and held-out trajectories. Note that, as this is real experimental data, latent trajectories and true rates are unavailable.
 
\begin{table}[t]
\centering
\footnotesize
\setlength{\tabcolsep}{8pt}
\begin{tabular}{@{}lrr@{}}
\toprule
 & \multicolumn{2}{c}{CRPS $\downarrow$} \\
\cmidrule(lr){2-3}
Method & Low & High \\
\midrule
CTMC Matching & $14.606 \pm 0.986$ & $\textbf{19.249} \pm 1.238$ \\
FFBS-ent & $14.365 \pm 1.389$ & $24.830 \pm 1.670$ \\
LFNS & $\textbf{14.189} \pm 1.697$ & --- \\
\bottomrule
\end{tabular}
\caption{Transcription predictive CRPS (mean $\pm$ SE across 21 low- and 11 high-condition held-out trajectories). Predictions use the known initial state without conditioning on a trajectory prefix. The LFNS row uses the published posterior-mean parameters of \citet{mikelson2020likelihood}; all scores use the same normalized observation model.}
\label{tab:lfns-comparison}
\end{table}
 
\subsection{Wildfire Experiments}\label{app:exp-details-wildfires}
 
\paragraph{Latent dynamics and covariates.}
The WildFireSpreadTS observations are binary VIIRS fire-detection masks at a resolution of $375\mathrm{m}\times375\mathrm{m}$ per pixel \citep{gerard2023wildfirespreadts}. In both tasks, a task-specific UTAE encoder maps the accompanying covariate sequence $X$ to a 16-dimensional feature field $H_t^\theta=(H_{t,i}^\theta)_i$ (the weekly and daily constructions are given below). Following \citet{migliorini2026efficient}, we model the latent state of each pixel as a value in $\{\mathsf U,\mathsf A,\mathsf B\}$, denoting unburned, actively burning, and burned out, and link it to the detection mask through a Bernoulli emission. The allowed transitions are $\mathsf U\to\mathsf A$, $\mathsf A\to\mathsf B$, and $\mathsf B\to\mathsf A$.
 
We construct our architecture to mirror the dynamics model of a stochastic cellular automaton \citep{clarke1994cellular,xia2025pytorchfire,zhenirovskyy2026neural}: a neural network shared across sites and times maps the neighboring latent states and local covariate features to three unconstrained rate scores:
\begin{equation}
\left(\eta_{i,t}^{\theta,\mathsf{UA}},
      \eta_{i,t}^{\theta,\mathsf{AB}},
      \eta_{i,t}^{\theta,\mathsf{BA}}\right)
=f_\theta\!\left(z_{N(i)},H_{t,N(i)\cup\{i\}}^\theta\right).
\label{eq:fire-rate-scores}
\end{equation}
Writing
\[
m_i(z)=\mathbf 1\{\exists\,j\in\mathcal N(i):z_j=\mathsf A\}
\]
for the indicator that at least one of the eight Moore neighbors of pixel $i$ is actively burning, the local transition rates are then
\begin{align}
R_{i,t}^\theta(\mathsf U,\mathsf A)
&=\varepsilon_{\mathrm{ign}}+m_i(z)\,
\mathrm{softplus}\!\left(\eta_{i,t}^{\theta,\mathsf{UA}}\right),\notag\\
R_{i,t}^\theta(\mathsf A,\mathsf B)
&=\mathrm{softplus}\!\left(\eta_{i,t}^{\theta,\mathsf{AB}}\right),\label{eq:fire-rates}\\
R_{i,t}^\theta(\mathsf B,\mathsf A)
&=m_i(z)\,\mathrm{softplus}\!\left(\eta_{i,t}^{\theta,\mathsf{BA}}\right).\notag
\end{align}
We model $f_\theta$ as a small bidirectional transformer: the model processes the $3\times3$ Moore patch around each pixel as nine tokens, and the token for a neighboring site $j$ is $[e(z_j),P(H_{t,j}^\theta),P(H_{t,j}^\theta)-P(H_{t,i}^\theta)]$, combining a latent-state embedding with projections of the covariate features. The state embedding at the center site $i$ is replaced by a learned mask token, and two pre-normalized transformer blocks of width 64 with four heads produce the scores in \eqref{eq:fire-rate-scores}. To satisfy the connected support assumption in Appendix~\ref{sec:assumption}, we additionally set $R_{i,t}^\theta(\mathsf B,\mathsf U)=\varepsilon_{\mathrm{ret}}$, with $0<\varepsilon_{\mathrm{ign}},\varepsilon_{\mathrm{ret}}\ll1$. We evaluate the network only on the fire frontier (i.e., sites that are active or have an active neighbor) since the remaining rates are known directly from \eqref{eq:fire-rates}.
 
\subsubsection{Weekly benchmark}\label{app:fire-weekly}
\paragraph{Training and evaluation.}
The benchmark from \cite{migliorini2026efficient} provides 130 training and 26 test sequences of seven daily $64\times64$ detection masks, giving a six-day continuous-time horizon.\footnote{Our weekly training implementation builds on code from the LatentIPS repository: \url{https://github.com/giosueio/LatentIPS}.} We hold out 26 of the 130 training trajectories for validation. We use $p(Y=1\mid Z=\mathsf A)=0.99$, $p(Y=1\mid Z\neq\mathsf A)=10^{-3}$, and $\varepsilon_{\mathrm{ign}}=\varepsilon_{\mathrm{ret}}=10^{-3}$. For each trajectory and update, we draw one uniform time and two independent latent fields, using the other field's cost as a leave-one-out score-function baseline \citep{kool2019buy}. The local matching problems use 40 coordinate-ascent sweeps and tolerance $10^{-8}$, batched across sites and datapoints. We train with AdamW for 500 epochs using batch size 32, a peak learning rate of~$3\times10^{-4}$~after 500 warm-up updates, weight decay $10^{-6}$, and gradient clipping at 1. The checkpoint is selected on the validation split. Reconstruction conditions on all seven observations, and due to our architecture can be evaluated in parallel. For prediction, we sample the initial latent field and run the prior forward for six days without further observations, following \citet{migliorini2026efficient}. We use an Euler jump discretization with $\mathrm dt=0.02$ days: transition probabilities are rate times $\mathrm dt$, with the diagonal assigned the residual probability, followed by one categorical draw per pixel \citep{campbellgenerative,sun2023score,migliorini2026efficient}. Active-state probabilities are estimated with 16 particles and averaged over three simulation seeds. We report mean per-pixel binary cross-entropy against the detections over all seven days, with intervals of $\pm2$ standard errors over the 26 test sequences.
\paragraph{Encoders and variational marginals.}
The generative encoder applies a UTAE \citep{garnot2021panoptic} to the three daily VIIRS reflectance channels. To obtain features for day $d$, inputs from later days are zeroed before encoding, so $H_{i,d}^\theta\in\mathbb R^{16}$ depends only on days $0{:}d$. At a continuous time $t$, the rate network uses the feature block for day $\lfloor t\rfloor$. The UTAE has channel widths $(32,32,64)$, model width 64, four attention heads, and group normalization.
 
Following Section~\ref{sec:beyond-enumeration}, the variational posterior factorizes over sites into three-state categorical marginals. Its recognition UTAE has the same architecture as the generative encoder, and its five input channels are the three VIIRS channels, the fire detections, and an observation mask. For each pixel $i$ and observation time $\tau_k$, the UTAE produces a feature $h_{i,k}^\phi\in\mathbb R^{16}$. Before predicting the temporal coefficients, we concatenate
\begin{equation}
u_{i,k}^\phi
=\left[h_{i,k}^\phi;\,g_{i,k};\,o_{i,k};\,\tau_k/T\right]
\in\mathbb R^{21},
\qquad
g_{i,k}(v)=\log p(Y_{i,k}\mid Z_{i,k}=v),
\label{eq:fire-recognition-token}
\end{equation}
where $g_{i,k}\in\mathbb R^3$ gives the emission log-likelihood under each latent state and $o_{i,k}$ indicates whether the observation is included in the conditioning set. These tokens determine time-independent coefficients for the posterior logits:
\begin{equation}
\ell_{i,v}^\phi(t\mid\gY)
=\sum_{r=0}^{11}a_{i,r,v}^\phi(\gY)
  \cos\!\left(\frac{\pi r t}{T}\right)
+\sum_k b_{i,k,v}^\phi(\gY)\,
  \kappa_h(t-\tau_k),
\label{eq:fire-recognition-basis}
\end{equation}
where $\kappa_h(s)=\max(0,1-|s|)$. Thus all observation dependence is contained in $a^\phi(\gY)$ and $b^\phi(\gY)$, which are computed once per sequence, while query-time dependence enters only through the fixed basis. We set $q_{i,t}^\phi(v\mid\gY)=\operatorname{softmax}_v\ell_{i,v}^\phi(t\mid\gY)$ and obtain $\dot q_{i,t}^\phi$ analytically from the basis derivatives and softmax Jacobian.
 
\begin{figure}[t]
    \centering
    \includegraphics[width=\textwidth]{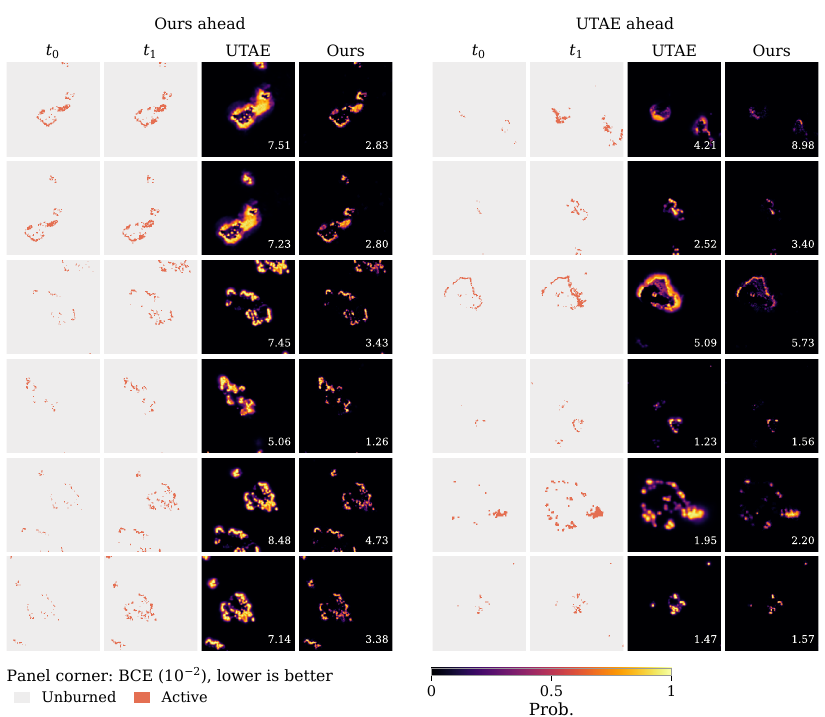}
    \caption{Selected held-out samples display UTAE's predicted probabilities against the predictions obtained from an ensemble of 32 rollouts from our latent IPS model. \textit{Left:} examples where the latent IPS has lower BCE; \textit{Right:} examples where the UTAE has lower BCE.}
    \label{fig:utae_vs_ctmc}
\end{figure}
 
\subsubsection{Daily WildFireSpreadTS forecasting}\label{app:fire-daily}
 
\begin{figure}
    \centering
    \includegraphics[width=\textwidth]{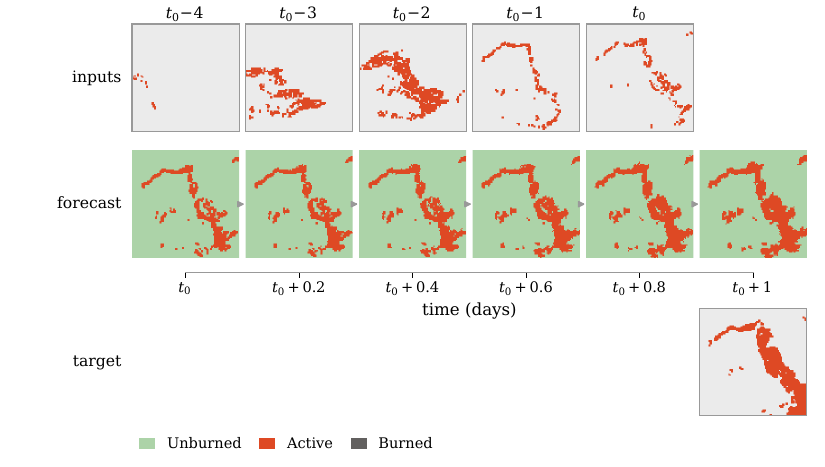}
    \caption{Continuous-time rollout from our latent IPS model for the daily forecasting task, on a held-out sample.}
    \label{fig:cont_time_prediction}
\end{figure}
 
\paragraph{Training and evaluation.}
Each example contains five observed days and the next active-fire mask as its target.\footnote{Our daily training implementation builds on code from the WildfireSpreadTS repository: \url{https://github.com/SebastianGer/WildfireSpreadTS}.} We retain seven channels: VIIRS M11, I2, and I1, NDVI, EVI2, and the raw and binary active-fire channels. The 2018--2020 fires are split by fire identifier into 6{,}084 training and 1{,}151 validation windows, and the 3{,}337 windows from 2021 form the test set. Covariates are standardized using the dataset's fixed training statistics. We reuse the data-loading mechanism from \citet{gerard2023wildfirespreadts}: at training we sample fire-preferring random $128\times128$ crops, whereas evaluation uses each test window at its native spatial extent. The supervised UTAE baseline of \citet{gerard2023wildfirespreadts} uses the same inputs, splits, preprocessing, and validation-AP checkpoint selection. We use the UTAE hyperparameters of \citet{gerard2023wildfirespreadts} for the same task.
 
As in the weekly task, each update uses one uniform time, two independently sampled latent fields, and a leave-one-out baseline. The  batched local solve uses 10 coordinate-ascent sweeps at tolerance $10^{-8}$. The emission probabilities are initialized at $p_{\mathrm{on}}=0.99$ and $p_{\mathrm{off}}=10^{-4}$~and learned jointly with the dynamics. During training, we set $\varepsilon_{\mathrm{ign}}=10^{-3}$~and $\varepsilon_{\mathrm{ret}}=10^{-5}$. We use AdamW with constant learning rate $3\times10^{-4}$, batch size 48, weight decay $10^{-6}$, gradient clipping at 1, and report the checkpoint after 50 epochs of training.
 
At the forecast origin, the latent field is sampled from the learned filtering distribution conditioned on all five observed days, after which the learned prior is rolled forward. Forecasts use 32 ensemble members and the Euler jump scheme above with $\mathrm dt=0.02$. The off-frontier ignition rate $\varepsilon_{\mathrm{ign}}$ is set to zero for daily evaluation.
 
\paragraph{Encoders and variational marginals.}
The generative UTAE encodes the five-day, seven-channel input window $(\gY_{t_0-5:t_0}, X_{t_0-5:t_0})$ into a single feature vector $H_i^\theta\in\mathbb R^{16}$ per pixel. Mirroring the weekly task, this feature is held fixed over the forecast interval $t\in[t_0,t_1]$. The recognition model receives the complete six-day, seven-channel window $(\gY_{t_0-5:t_1}, X_{t_0-5:t_1})$, i.e. it learns a one-day-ahead smoother. For simplicity, let $t_0=0$ and $t_1 = 1$. We found that a modification to the functional form of the output made convergence much faster: the model outputs endpoint logits $l_{0,i}^\phi(\gY)$ and $l_{1,i}^\phi(\gY)$ together with a 32-dimensional spatial feature $h_i^\phi(\gY)$, and the logits interpolate through
\begin{equation}
\ell_i^\phi(t\mid\gY)
=(1-t)l_{0,i}^\phi(\gY)+t l_{1,i}^\phi(\gY)
+t(1-t)c_i^\phi\!\left(t,h_i^\phi(\gY)\right),
\label{eq:fire-recognition-bridge}
\end{equation}
where $c_i^\phi$ is a small local correction network conditioned on a Fourier embedding of $t$. We apply a state-wise softmax to obtain $q_{i,t}^\phi$ and compute its derivative by a forward-mode Jacobian--vector product. The filtering law $p_{t_0}^\theta$ used to initialize a forecast is obtained by applying the same trunk's terminal head to the five observed days, with the target withheld.
\begin{table}[t]
\centering
\small
\setlength{\tabcolsep}{2.6pt}
\begin{tabular}{@{}llr rr rr rr@{}}
\toprule
& & & \multicolumn{2}{c}{Median} & \multicolumn{2}{c}{99th percentile} & \multicolumn{2}{c}{Maximum} \\
\cmidrule(lr){4-5}\cmidrule(lr){6-7}\cmidrule(lr){8-9}
Grid & Model state & Pixels & Sweeps & ms (\%) & Sweeps & ms (\%) & Sweeps & ms (\%) \\
\midrule
$64\times64$   & Random init. & $32{,}768$  & 3 & $2.8\ (0.91)$ & 6 & $5.3\ (1.74)$ & 7 & $6.1\ (1.97)$ \\
$64\times64$   & Converged    & $32{,}768$  & 3 & $2.7\ (0.89)$ & 5 & $4.2\ (1.34)$ & 8 & $6.3\ (2.03)$ \\
$128\times128$ & Random init. & $131{,}072$ & 4 & $4.6\ (0.67)$ & 6 & $6.8\ (0.99)$ & 6 & $6.8\ (0.99)$ \\
$128\times128$ & Converged    & $131{,}072$ & 2 & $2.5\ (0.37)$ & 3 & $3.5\ (0.51)$ & 6 & $6.2\ (0.92)$ \\
\bottomrule
\end{tabular}
\caption{Counts of coordinate-ascent sweeps needed for wildfire training, with batch size 4. Sweep quantiles are aggregated over 100 microbatches. Runtime is the cost of the corresponding sweep budget in milliseconds, with its percentage relative to a full training step in parentheses.}
\label{tab:fire-local-problem-calibration}
\end{table}
 
\paragraph{Coordinate-ascent sweeps.}
We additionally measured how many sweeps individual local matching problems require to pass the $10^{-8}$~acceptance tolerance. Table~\ref{tab:fire-local-problem-calibration} aggregates 100 representative microbatches of four sequences, each using one sampled time and two latent-field samples. Across both resolutions ($64\times 64$, used in the weekly experiment, and $128\times 128$, used in the daily experiment) and both initialization regimes (at initialization and converged), no observed solve requires more than eight sweeps. Under this adaptive regime, the wallclock time of a converged inner solve sits under $2\%$ of the total for a full training step.
 
\begin{figure}
    \centering
    \includegraphics[width=\linewidth]{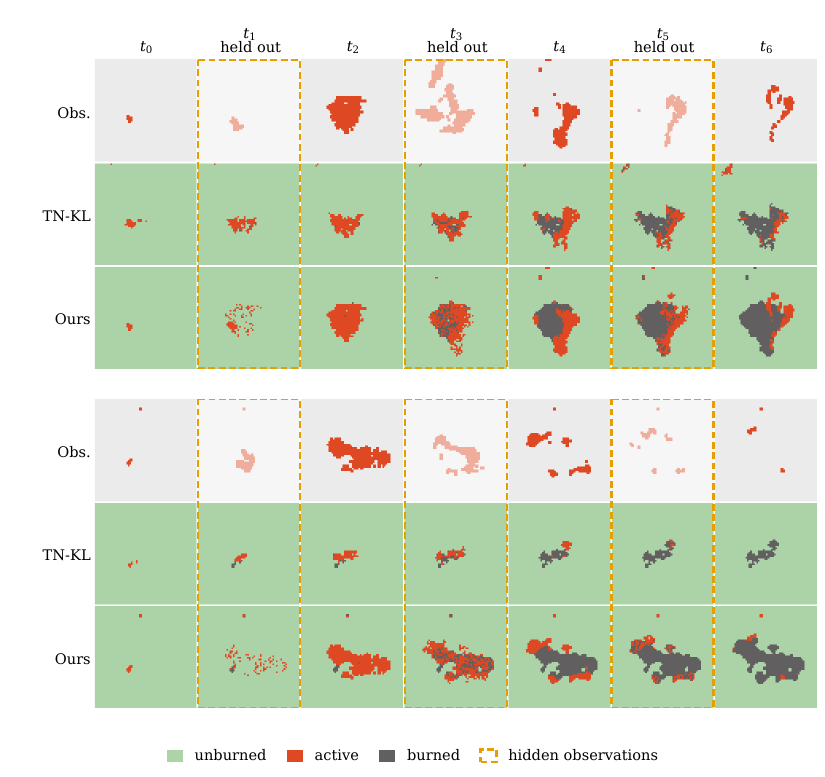}
    \caption{Reconstruction from masked observations for the weekly wildfires experiment. Each group shows the observations and a posterior trajectory from TwistNet--KL and CTMC Matching over seven days.}
    \label{fig:masked_recon}
\end{figure}
 
\paragraph{Reconstruction of held-out days.}
\label{app:fire-heldout}
In order to evaluate whether the recognition network may be useful for \textit{infilling} missing observations, we evaluate reconstruction performance on held-out observations. We fine-tune each trained checkpoint to process sequences where days 0, 2, 4, 6 are shown and days 1, 3 and 5 are hidden from the posterior. In our method we pass an explicit mask channel, while for the baselines we encode ``unobserved'' through the out-of-range value $-1$. For both approaches we leave the parameters $\theta$ fixed, and simply adapt the posterior on the new masking pattern until convergence. To train and fine-tune the baselines we follow the codebase and protocol of \cite{migliorini2026efficient}, thereby doing a grid-search over an inverse temperature parameter $\alpha\in\{0.05, 0.10, 0.25, 0.50, 1.0\}$ and dividing
both the log-twist and the score by $\alpha$, effectively acting as the strength of the guidance signal. This inverse temperature parameter is picked on the validation set and fixed for evaluation on the test set. Table~\ref{tab:heldout} shows that on the hidden days the baselines are
close to predicting no fire, while our method attains about half of
their error. We display reconstructions over two masked trajectories in Figure \ref{fig:masked_recon}.
 
\begin{table}[t]
\centering
\small
\caption{Weekly wildfires with days 1, 3 and 5 hidden from the posterior and
from the training objective. Mean per-pixel binary cross-entropy $\pm2$ SE
over the 26 test sequences, as in Table~\ref{tab:fire-weekly}, and AUPRC on
the hidden days.}
\label{tab:heldout}
\begin{tabular}{lccc}
\toprule
Method & Observed days $\downarrow$ & Hidden days $\downarrow$ & AUPRC $\uparrow$ \\
\midrule
\textit{All unburned}     & $1.65$ & $1.98$          & $0.02$ \\
\midrule
TwistNet -- KL \citep{migliorini2026efficient}  & $1.20 \pm 0.47$ & $1.82 \pm 0.53$ & $0.14$ \\
TwistNet -- DRE \citep{migliorini2026efficient} & $1.49 \pm 0.54$ & $1.99 \pm 0.55$ & $0.03$ \\
NAS-X  \citep{lawson2023x}           & $1.52 \pm 0.54$ & $2.00 \pm 0.55$ & $0.03$ \\
NASMC  \citep{gu2015neural}  & $1.47 \pm 0.55$ & $2.29 \pm 0.76$ & $0.14$ \\
\midrule
Ours            & $\mathbf{<0.01 }\pm 0.00$      & $\mathbf{0.99} \pm 0.34$ & $\mathbf{0.42}$ \\
\bottomrule
\end{tabular}
\end{table}
 
\begin{figure}
    \centering
    \includegraphics[width=\textwidth]{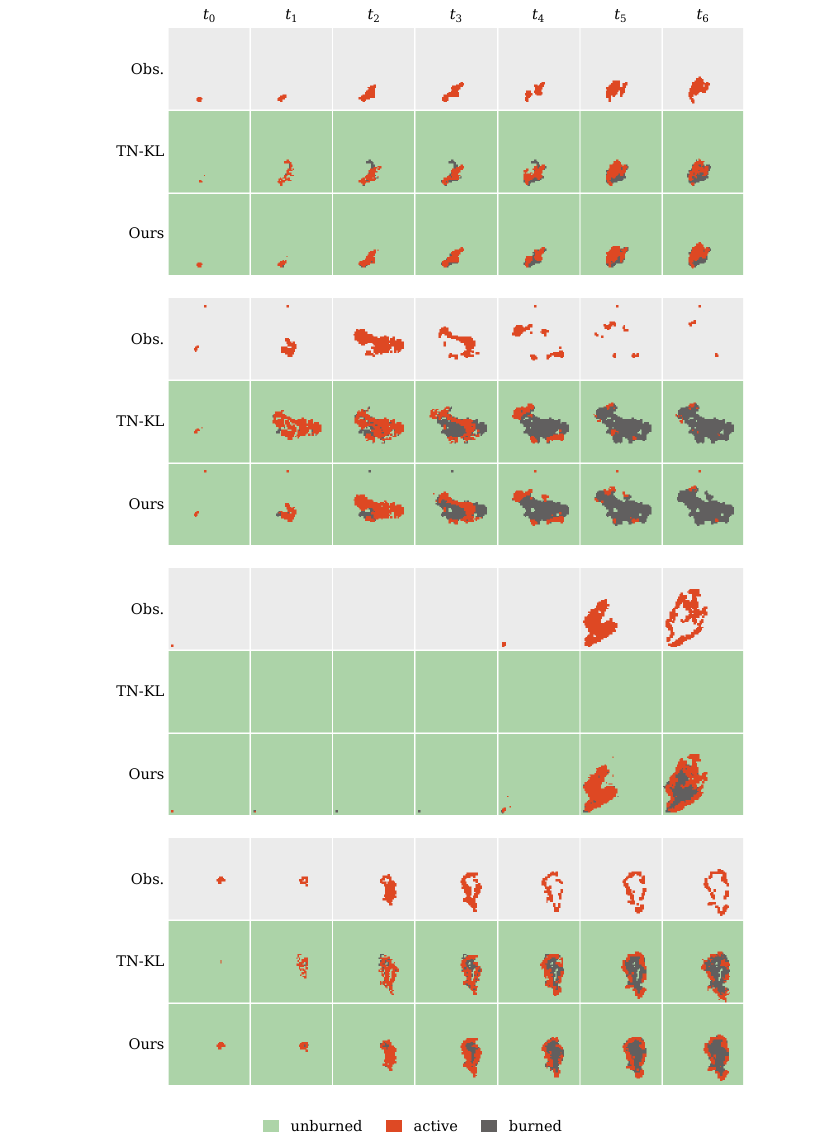}
    \caption{Weekly wildfire reconstructions. Each group shows the observations, TwistNet--KL reconstruction, and CTMC Matching reconstruction over seven days. Green, orange, and gray denote unburned, active, and burned states.}
    \label{fig:fire-recon}
\end{figure}
 
\begin{figure}
    \centering
    \includegraphics[width=\textwidth]{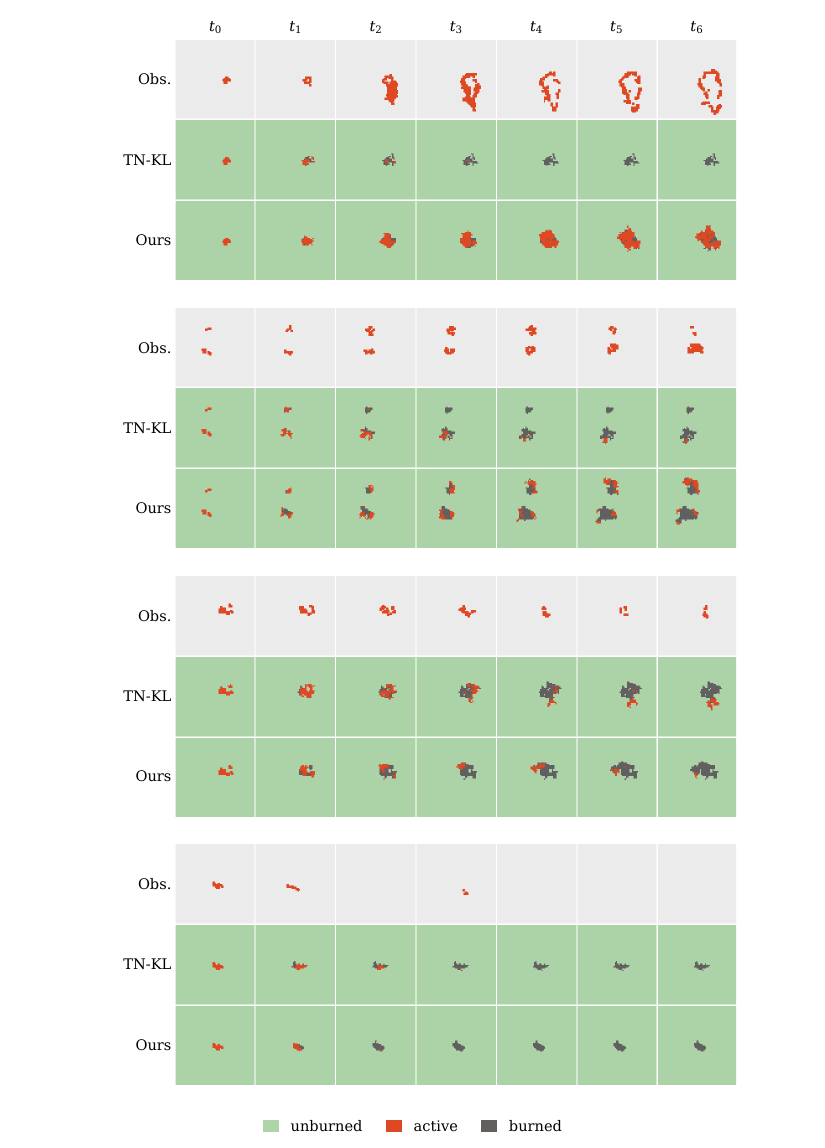}
    \caption{Weekly wildfire forecasts initialized at day 0. Rows compare the observations, TwistNet--KL, and CTMC Matching over the six-day forecast horizon.}
    \label{fig:fire-pred}
\end{figure}
 
\begin{figure}
    \centering
    \includegraphics[width=\textwidth]{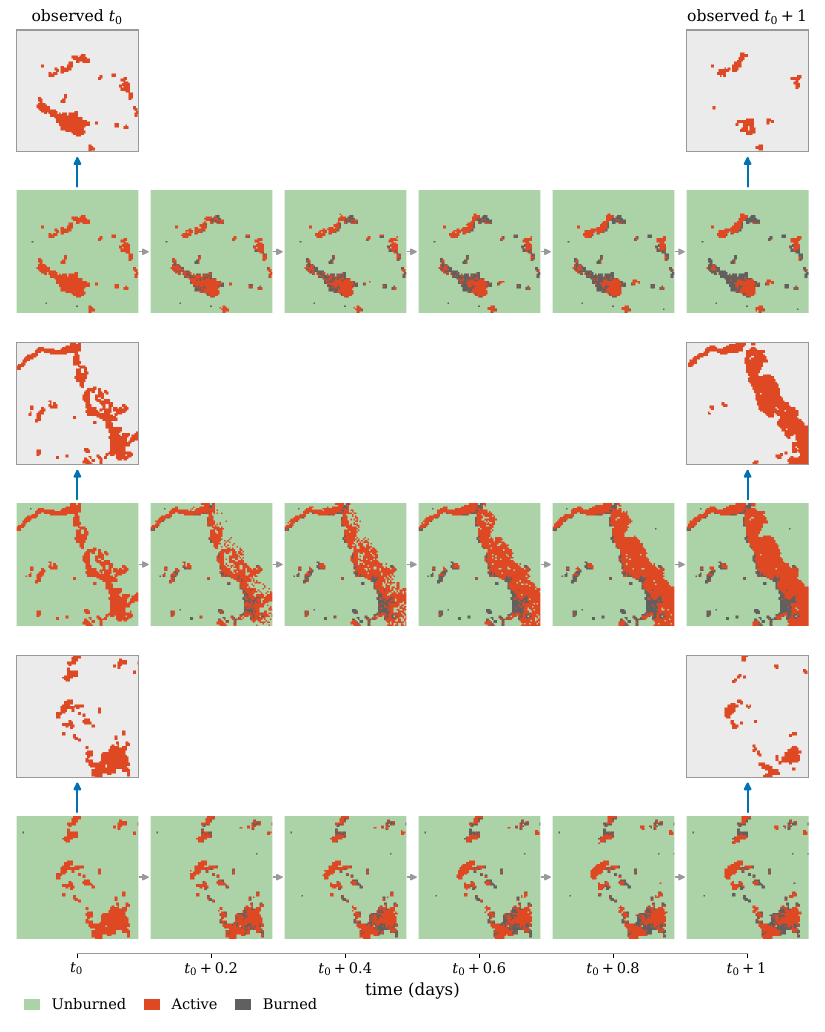}
    \caption{Sub-daily continuous-time trajectories simulated from the variational smoothing posterior CTMC, from the model trained for the weekly forecasting task.}
    \label{fig:ct_weekly}
\end{figure}
 
\section{Computational cost}
\label{app:cost}
 
In this section we report the wall-clock time and the peak memory of CTMC
Matching and of the baselines on each benchmark. We ran each baseline once
with its released code.
 
\subsection{Discrete flashing ratchet}
\label{app:cost-dfr}
We compare with NeuralMJP in a controlled setting: both methods use the same
ODE-RNN encoder \citep{seifner2023neural,rubanova2019latent}, the same initial parameters and the same batch size of
$256$, and every run uses one RTX A5000 with 24\,GB of memory. We measure
the time from the first optimizer step, including the warm-up of each
method. CTMC Matching keeps $(V,r,b)$ fixed for the first $10\%$ of the
epochs, while the encoder trains. Following the original implementation \citep{seifner2023neural} rescaled to our batch size, NeuralMJP trains on the first 10
observations of each sequence for 750 steps, and then lengthens the
sequences back to their full length over 1{,}250 steps.
 
\begin{figure}[t]
  \centering
  \includegraphics[width=0.97\textwidth]{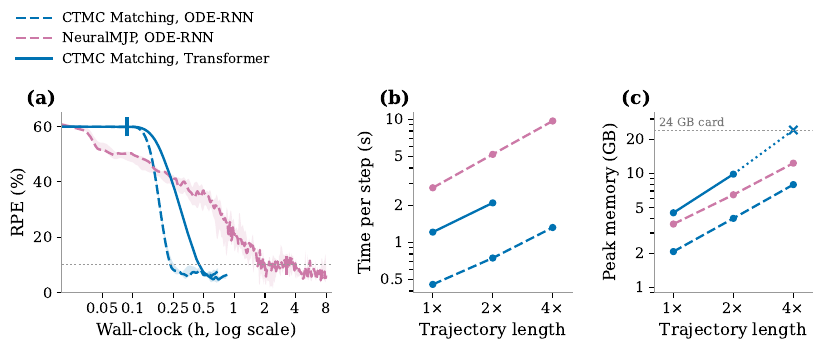}
  \caption{Cost of CTMC Matching and NeuralMJP on the DFR. (a) Relative
  parameter error of $(V,r,b)$ against wall-clock training time. Lines are medians over three runs, bands
  span their range, the dotted line marks $10\%$, and the vertical ticks
  mark the end of the warm-up of each method. The ODE-RNN lines use a batch
  size of $256$, and the Transformer line a batch size of $64$, as in the
  paper. (b) Time per training step and (c) peak GPU memory at batch size
  $256$, for trajectories 1, 2 and 4 times as long as in Table~\ref{tab:dfr}. The
  cross marks a configuration that runs out of memory on the 24\,GB card.}
  \label{fig:dfr-cost}
\end{figure}

Figure~\ref{fig:dfr-cost}a shows the relative parameter error against the
training time, for three runs of each method. We report the earliest time
after which the error stays below $10\%$ until the end of the run, where
the error is computed on the parameters averaged over the last 120 seconds.
For CTMC Matching this time is between $0.23$ and $0.26$ hours in the three
runs. For NeuralMJP it is $5.7$ and $6.1$ hours in two runs, and the third
run does not stay below $10\%$ within the 8 hours of training. With the
Transformer encoder and the batch size of $64$ used in the paper, CTMC
Matching takes between $0.45$ and $0.46$ hours.
 
Figures~\ref{fig:dfr-cost}b and~\ref{fig:dfr-cost}c show the time per
training step and the peak memory, at batch size $256$, for trajectories of
increasing length. With the same encoder, a training step of CTMC Matching
is six to seven times faster than a step of NeuralMJP, and uses between
$35\%$ and $43\%$ less memory. With the Transformer encoder, CTMC Matching
remains faster per step than NeuralMJP but uses more memory, and it exceeds
the memory of the card for trajectories four times as long as in the benchmark.
 
\subsection{Reaction networks}
\label{app:cost-crns}
 
We compare CTMC Matching against the following approaches:
\begin{itemize}
    \item \textbf{EP} \citep{eichentropic}. EP approximates the posterior with a product of Poisson distributions and
one parameter per species, so its cost does not depend on the number of
states. It is cheap to run, as learning the parameters takes
minutes of CPU time for the 100 trajectories. This comes at the cost of error in posterior approximation: while on the gene model its RPE ($0.37\%$) is below the standard error of the exact estimate ($0.75\%$), as is ours, the
parameter error of EP is $4.0\%$ on the enzyme model and $34.0\%$ on
Lotka-Volterra, and its posterior error is higher than ours on all three
models (Table~\ref{tab:synthetic-crns}).
    \item \textbf{Maximum likelihood estimation} (MLE). On the synthetic benchmarks with truncated state space, it is possible to learn the parameters via gradient descent. Therefore, we use these estimates as a reference comparison versus other approximate methods. On the enzyme and gene models, the estimates of CTMC Matching
agree with the MLE within a fraction of their standard error:
$0.5017$ against $0.5016 \pm 0.0150$, and $9.997$ against
$10.010 \pm 0.075$. On Lotka--Volterra, the three estimates of CTMC Matching
are between $1.1$ and $1.7$ standard errors below the exact ones, and its
parameter error is $3.6\%$, against $1.4\%$ for MLE
(Table~\ref{tab:crn-parameters-appendix}).
\end{itemize}
While our method requires a significantly higher upfront cost for training, it delivers the fastest posterior inference, as it can be computed in milliseconds per trajectory versus seconds for EP and the exact smoother.
 
\begin{table}[t]
\centering
\small
\caption{Reaction networks: cost and parameter error. Training is the time
to learn the parameters from the 100 trajectories, whereas inference is the time to
compute the posterior of one trajectory over the same temporal grid of $1{,}000$ evenly spaced times from 0 to $T$. Exact maximum likelihood and CTMC
Matching are run on one RTX 2080 Ti, while EP and the exact smoother run on
CPU.}
\label{tab:cost-fire}
\begin{tabular}{llrrrr}
\toprule
Model & Method & Training & RPE (\%) & Inference (s)  \\
\midrule
  Gene   & MLE           & 3.6\,min & 0.100 & 5.42  \\
         & EP            & 6.5\,min & 0.37  & 9.19  \\
         & CTMC Matching & 3.3\,h   & 0.029 & 0.016 \\
  \addlinespace
  Enzyme & MLE           & 8\,s     & 0.314 & 0.99  \\
         & EP            & 1.8\,min & 4.00  & 4.61  \\
         & CTMC Matching & 1.1\,h   & 0.330 & 0.007 \\
  \addlinespace
  LV     & MLE           & 34\,min  & 1.407 & 6.10  \\
         & EP            & 10\,min  & 34.00 & 4.29  \\
         & CTMC Matching & 6.4\,h   & 3.645 & 0.033 \\
\bottomrule
\end{tabular}
\end{table}
 
\subsection{Weekly wildfires.}
Table~\ref{tab:cost} reports the training time to the reported checkpoint
and the peak GPU memory. The baselines train in two phases, a pretraining
phase followed by alternating updates of the model and of the proposal. CTMC
Matching reaches its reported checkpoint in $1.6$ hours, at least five times
faster than every baseline, with about a third of the memory. The baselines
were run on an RTX A5000.
 
\begin{table}[t]
\centering
\small
\caption{Wall-clock time and peak memory for the weekly wildfires experiment.}
\label{tab:cost}
 \begin{tabular}{lrrrr}
\toprule
Method & Pretraining (h) & Alternating (h) & Total (h) & Memory (GiB) \\
\midrule
TwistNet-KL & 0.7 &  9.9 & 10.6 & 7.2 \\
TwistNet-DRE       & 1.1 & 10.9 & 12.0 & 7.8 \\
NAS-X              & 1.2 &  9.0 & 10.2 & 8.7 \\
NASMC       & 1.2 &  7.4 &  8.6 & 8.7 \\
CTMC Matching      & --  & --   &  1.6 & 2.7 \\
\bottomrule
\end{tabular}
 
\smallskip
 
\end{table}
 
\end{document}